\documentclass[10pt,twocolumn,letterpaper]{article}

\usepackage[pagenumbers]{cvpr} %

\usepackage{needspace}

\usepackage{result-tables}

\newcommand{\mysection}[1]{\par\noindent\textbf{#1}\enspace\ignorespaces}

\definecolor{cvprblue}{rgb}{0.21,0.49,0.74}
\usepackage[pagebackref,breaklinks,colorlinks,allcolors=cvprblue]{hyperref}
\hypersetup{pdftitle={Privacy-Preserving Video Understanding with Small Vision-Language Models},pdfauthor={Carlos Hinojosa, Jhon Lopez, Bernard Ghanem}}

\title{Privacy-Preserving Video Understanding with Small Vision-Language Models}

\author{Carlos Hinojosa$^{1}$ \qquad Jhon Lopez$^{2}$ \qquad Bernard Ghanem$^{1}$\\[4pt]
$^{1}$King Abdullah University of Science and Technology (KAUST), Saudi Arabia\\
$^{2}$Universidad Industrial de Santander (UIS), Colombia\\[4pt]
{\small Project page: \url{https://carloshinojosa.me/project/ppvlm/}}
}

\begin{document}
\maketitle
\newcommand{\resTrainedClasses}{11}
\newcommand{\resUnseenActionClasses}{146}
\newcommand{\resBootstrapSamples}{2000}
\newcommand{\resPoneTrained}{0.621}
\newcommand{\resPoneUnseen}{0.219}
\newcommand{\resPoneRoom}{0.392}
\newcommand{\resPoneRecording}{0.534}
\newcommand{\resOursTrained}{0.619}
\newcommand{\resOursUnseen}{0.149}
\newcommand{\resOursRoom}{0.248}
\newcommand{\resOursRecording}{0.294}
\newcommand{\resFilteredTrained}{0.612}
\newcommand{\resFilteredUnseen}{0.141}
\newcommand{\resFilteredRoom}{0.187}
\newcommand{\resFilteredRecording}{0.258}
\newcommand{\resLabelsTrained}{1.000}
\newcommand{\resLabelsUnseen}{0.055}
\newcommand{\resLabelsRoom}{0.112}
\newcommand{\resLabelsRecording}{0.100}
\newcommand{\resPairedAction}{-0.001}
\newcommand{\resPairedActionInterval}{[-0.019, +0.012]}
\newcommand{\resPairedRoom}{-0.152}
\newcommand{\resPairedRoomInterval}{[-0.209, -0.085]}
\newcommand{\resPairedIdentity}{-0.292}
\newcommand{\resPairedIdentityInterval}{[-0.381, -0.208]}
\newcommand{\resPairedClip}{-0.235}
\newcommand{\resPairedClipInterval}{[-0.301, -0.166]}
\newcommand{\resEighteenPoneIdentity}{0.514}
\newcommand{\resEighteenOursIdentity}{0.222}
\newcommand{\resSmallIdentityInterval}{[-0.048, +0.015]}
\newcommand{\resNoMaskTrained}{0.636}
\newcommand{\resNoMaskUnseen}{0.176}
\newcommand{\resNoMaskRoom}{0.299}
\newcommand{\resNoMaskRecording}{0.296}
\newcommand{\resRandomMaskTrained}{0.571}
\newcommand{\resRandomMaskUnseen}{0.108}
\newcommand{\resRandomMaskRoom}{0.239}
\newcommand{\resRandomMaskRecording}{0.254}
\newcommand{\resLearnedMaskTrained}{0.619}
\newcommand{\resLearnedMaskUnseen}{0.149}
\newcommand{\resLearnedMaskRoom}{0.248}
\newcommand{\resLearnedMaskRecording}{0.294}
\newcommand{\resNoMaskFilterTrained}{0.630}
\newcommand{\resNoMaskFilterUnseen}{0.162}
\newcommand{\resNoMaskFilterRoom}{0.208}
\newcommand{\resNoMaskFilterRecording}{0.295}
\newcommand{\resMaskFilterTrained}{0.612}
\newcommand{\resMaskFilterUnseen}{0.141}
\newcommand{\resMaskFilterRoom}{0.187}
\newcommand{\resMaskFilterRecording}{0.258}
\newcommand{\resDecoderSeeds}{3}
\newcommand{\resDecoderPoneUnseen}{0.178}
\newcommand{\resDecoderPoneObjects}{0.310}
\newcommand{\resDecoderPoneRoomTrained}{0.365}
\newcommand{\resDecoderPoneIdentityTrained}{0.226}
\newcommand{\resDecoderPoneFilterUnseen}{0.177}
\newcommand{\resDecoderPoneFilterObjects}{0.317}
\newcommand{\resDecoderPoneFilterRoomTrained}{0.271}
\newcommand{\resDecoderPoneFilterIdentityTrained}{0.247}
\newcommand{\resDecoderOursUnseen}{0.129}
\newcommand{\resDecoderOursObjects}{0.258}
\newcommand{\resDecoderOursRoomTrained}{0.245}
\newcommand{\resDecoderOursIdentityTrained}{0.061}
\newcommand{\resDecoderFilteredUnseen}{0.122}
\newcommand{\resDecoderFilteredObjects}{0.245}
\newcommand{\resDecoderFilteredRoomTrained}{0.195}
\newcommand{\resDecoderFilteredIdentityTrained}{0.047}
\newcommand{\resDecoderLabelsDimension}{11}
\newcommand{\resDecoderLabelsUnseen}{0.045}
\newcommand{\resDecoderLabelsObjects}{0.191}
\newcommand{\resDecoderLabelsRoomTrained}{0.103}
\newcommand{\resDecoderLabelsIdentityTrained}{0.002}
\newcommand{\resDLTwoSeeds}{3}

\newcommand{\resToyotaClasses}{31}
\newcommand{\resToyotaChance}{1/7}
\newcommand{\resToyotaSubjects}{7}
\newcommand{\resToyotaDimension}{512}
\newcommand{\resToyotaFirstSeed}{0}
\newcommand{\resToyotaLastSeed}{2}
\newcommand{\resToyotaGuardSeed}{2}
\newcommand{\resToyotaGuardEpoch}{5}
\newcommand{\resToyotaGuardTolerance}{0.03}
\newcommand{\resToyotaAttackerTypes}{8}
\newcommand{\resToyotaLargeAttackerTypes}{7}
\newcommand{\resToyotaLargeThreshold}{64}
\newcommand{\resToyotaSeeds}{3}
\newcommand{\resToyotaPoneAction}{0.636}
\newcommand{\resToyotaPoneActionStd}{0.013}
\newcommand{\resToyotaPoneClip}{0.840}
\newcommand{\resToyotaPoneClipStd}{0.039}
\newcommand{\resToyotaPoneSession}{0.988}
\newcommand{\resToyotaPoneSessionStd}{0.021}
\newcommand{\resToyotaPoneIdentity}{0.308}
\newcommand{\resToyotaPoneIdentityStd}{0.168}
\newcommand{\resToyotaPoneCamera}{0.980}
\newcommand{\resToyotaPoneCameraStd}{0.001}
\newcommand{\resToyotaBOneAction}{0.637}
\newcommand{\resToyotaBOneActionStd}{0.012}
\newcommand{\resToyotaBOneClip}{0.835}
\newcommand{\resToyotaBOneClipStd}{0.036}
\newcommand{\resToyotaBOneSession}{0.964}
\newcommand{\resToyotaBOneSessionStd}{0.000}
\newcommand{\resToyotaBOneIdentity}{0.307}
\newcommand{\resToyotaBOneIdentityStd}{0.173}
\newcommand{\resToyotaBOneCamera}{0.976}
\newcommand{\resToyotaBOneCameraStd}{0.002}
\newcommand{\resToyotaOursAction}{0.626}
\newcommand{\resToyotaOursActionStd}{0.028}
\newcommand{\resToyotaOursClip}{0.310}
\newcommand{\resToyotaOursClipStd}{0.025}
\newcommand{\resToyotaOursSession}{0.528}
\newcommand{\resToyotaOursSessionStd}{0.056}
\newcommand{\resToyotaOursIdentity}{0.088}
\newcommand{\resToyotaOursIdentityStd}{0.032}
\newcommand{\resToyotaOursCamera}{0.780}
\newcommand{\resToyotaOursCameraStd}{0.002}
\newcommand{\resToyotaPoneFilterAction}{0.616}
\newcommand{\resToyotaPoneFilterActionStd}{0.002}
\newcommand{\resToyotaPoneFilterClip}{0.832}
\newcommand{\resToyotaPoneFilterClipStd}{0.044}
\newcommand{\resToyotaPoneFilterSession}{0.964}
\newcommand{\resToyotaPoneFilterSessionStd}{0.000}
\newcommand{\resToyotaPoneFilterIdentity}{0.533}
\newcommand{\resToyotaPoneFilterIdentityStd}{0.107}
\newcommand{\resToyotaPoneFilterCamera}{0.954}
\newcommand{\resToyotaPoneFilterCameraStd}{0.004}
\newcommand{\resToyotaBOneFilterAction}{0.622}
\newcommand{\resToyotaBOneFilterActionStd}{0.013}
\newcommand{\resToyotaBOneFilterClip}{0.841}
\newcommand{\resToyotaBOneFilterClipStd}{0.037}
\newcommand{\resToyotaBOneFilterSession}{0.976}
\newcommand{\resToyotaBOneFilterSessionStd}{0.021}
\newcommand{\resToyotaBOneFilterIdentity}{0.512}
\newcommand{\resToyotaBOneFilterIdentityStd}{0.134}
\newcommand{\resToyotaBOneFilterCamera}{0.949}
\newcommand{\resToyotaBOneFilterCameraStd}{0.007}
\newcommand{\resToyotaOursFilterAction}{0.608}
\newcommand{\resToyotaOursFilterActionStd}{0.023}
\newcommand{\resToyotaOursFilterClip}{0.317}
\newcommand{\resToyotaOursFilterClipStd}{0.024}
\newcommand{\resToyotaOursFilterSession}{0.560}
\newcommand{\resToyotaOursFilterSessionStd}{0.041}
\newcommand{\resToyotaOursFilterIdentity}{0.132}
\newcommand{\resToyotaOursFilterIdentityStd}{0.030}
\newcommand{\resToyotaOursFilterCamera}{0.715}
\newcommand{\resToyotaOursFilterCameraStd}{0.013}
\newcommand{\resToyotaDecoderPoneAction}{0.240}
\newcommand{\resToyotaDecoderPoneActionStd}{0.003}
\newcommand{\resToyotaDecoderPoneCamera}{0.953}
\newcommand{\resToyotaDecoderPoneCameraStd}{0.005}
\newcommand{\resToyotaDecoderPoneIdentity}{0.673}
\newcommand{\resToyotaDecoderPoneIdentityStd}{0.063}
\newcommand{\resToyotaDecoderOursAction}{0.234}
\newcommand{\resToyotaDecoderOursActionStd}{0.005}
\newcommand{\resToyotaDecoderOursCamera}{0.682}
\newcommand{\resToyotaDecoderOursCameraStd}{0.016}
\newcommand{\resToyotaDecoderOursIdentity}{0.288}
\newcommand{\resToyotaDecoderOursIdentityStd}{0.042}
\newcommand{\resToyotaPoneSeedZeroIndex}{0}
\newcommand{\resToyotaPoneSeedZeroAction}{0.626}
\newcommand{\resToyotaPoneSeedZeroClip}{0.875}
\newcommand{\resToyotaPoneSeedZeroSession}{1.000}
\newcommand{\resToyotaPoneSeedZeroIdentity}{0.457}
\newcommand{\resToyotaPoneSeedZeroCamera}{0.979}
\newcommand{\resToyotaBOneSeedZeroIndex}{0}
\newcommand{\resToyotaBOneSeedZeroAction}{0.651}
\newcommand{\resToyotaBOneSeedZeroClip}{0.869}
\newcommand{\resToyotaBOneSeedZeroSession}{0.964}
\newcommand{\resToyotaBOneSeedZeroIdentity}{0.469}
\newcommand{\resToyotaBOneSeedZeroCamera}{0.975}
\newcommand{\resToyotaOursSeedZeroIndex}{0}
\newcommand{\resToyotaOursSeedZeroAction}{0.595}
\newcommand{\resToyotaOursSeedZeroClip}{0.333}
\newcommand{\resToyotaOursSeedZeroSession}{0.571}
\newcommand{\resToyotaOursSeedZeroIdentity}{0.122}
\newcommand{\resToyotaOursSeedZeroCamera}{0.779}
\newcommand{\resToyotaPoneSeedOneIndex}{1}
\newcommand{\resToyotaPoneSeedOneAction}{0.651}
\newcommand{\resToyotaPoneSeedOneClip}{0.798}
\newcommand{\resToyotaPoneSeedOneSession}{0.964}
\newcommand{\resToyotaPoneSeedOneIdentity}{0.341}
\newcommand{\resToyotaPoneSeedOneCamera}{0.980}
\newcommand{\resToyotaBOneSeedOneIndex}{1}
\newcommand{\resToyotaBOneSeedOneAction}{0.632}
\newcommand{\resToyotaBOneSeedOneClip}{0.797}
\newcommand{\resToyotaBOneSeedOneSession}{0.964}
\newcommand{\resToyotaBOneSeedOneIdentity}{0.327}
\newcommand{\resToyotaBOneSeedOneCamera}{0.975}
\newcommand{\resToyotaOursSeedOneIndex}{1}
\newcommand{\resToyotaOursSeedOneAction}{0.637}
\newcommand{\resToyotaOursSeedOneClip}{0.284}
\newcommand{\resToyotaOursSeedOneSession}{0.548}
\newcommand{\resToyotaOursSeedOneIdentity}{0.084}
\newcommand{\resToyotaOursSeedOneCamera}{0.782}
\newcommand{\resToyotaPoneSeedTwoIndex}{2}
\newcommand{\resToyotaPoneSeedTwoAction}{0.631}
\newcommand{\resToyotaPoneSeedTwoClip}{0.846}
\newcommand{\resToyotaPoneSeedTwoSession}{1.000}
\newcommand{\resToyotaPoneSeedTwoIdentity}{0.126}
\newcommand{\resToyotaPoneSeedTwoCamera}{0.982}
\newcommand{\resToyotaBOneSeedTwoIndex}{2}
\newcommand{\resToyotaBOneSeedTwoAction}{0.629}
\newcommand{\resToyotaBOneSeedTwoClip}{0.839}
\newcommand{\resToyotaBOneSeedTwoSession}{0.964}
\newcommand{\resToyotaBOneSeedTwoIdentity}{0.125}
\newcommand{\resToyotaBOneSeedTwoCamera}{0.979}
\newcommand{\resToyotaOursSeedTwoIndex}{2}
\newcommand{\resToyotaOursSeedTwoAction}{0.647}
\newcommand{\resToyotaOursSeedTwoClip}{0.314}
\newcommand{\resToyotaOursSeedTwoSession}{0.464}
\newcommand{\resToyotaOursSeedTwoIdentity}{0.058}
\newcommand{\resToyotaOursSeedTwoCamera}{0.777}
\newcommand{\resToyotaRerunFinalIndex}{2}
\newcommand{\resToyotaRerunFinalAction}{0.575}
\newcommand{\resToyotaRerunFinalClip}{0.303}
\newcommand{\resToyotaRerunFinalSession}{0.429}
\newcommand{\resToyotaRerunFinalIdentity}{0.072}
\newcommand{\resToyotaRerunFinalCamera}{0.754}
\newcommand{\resToyotaPoneFilterSeedZeroIndex}{0}
\newcommand{\resToyotaPoneFilterSeedZeroAction}{0.616}
\newcommand{\resToyotaPoneFilterSeedZeroClip}{0.880}
\newcommand{\resToyotaPoneFilterSeedZeroSession}{0.964}
\newcommand{\resToyotaPoneFilterSeedZeroIdentity}{0.646}
\newcommand{\resToyotaPoneFilterSeedZeroCamera}{0.958}
\newcommand{\resToyotaBOneFilterSeedZeroIndex}{0}
\newcommand{\resToyotaBOneFilterSeedZeroAction}{0.615}
\newcommand{\resToyotaBOneFilterSeedZeroClip}{0.865}
\newcommand{\resToyotaBOneFilterSeedZeroSession}{0.964}
\newcommand{\resToyotaBOneFilterSeedZeroIdentity}{0.647}
\newcommand{\resToyotaBOneFilterSeedZeroCamera}{0.956}
\newcommand{\resToyotaOursFilterSeedZeroIndex}{0}
\newcommand{\resToyotaOursFilterSeedZeroAction}{0.582}
\newcommand{\resToyotaOursFilterSeedZeroClip}{0.306}
\newcommand{\resToyotaOursFilterSeedZeroSession}{0.536}
\newcommand{\resToyotaOursFilterSeedZeroIdentity}{0.167}
\newcommand{\resToyotaOursFilterSeedZeroCamera}{0.704}
\newcommand{\resToyotaPoneFilterSeedOneIndex}{1}
\newcommand{\resToyotaPoneFilterSeedOneAction}{0.614}
\newcommand{\resToyotaPoneFilterSeedOneClip}{0.793}
\newcommand{\resToyotaPoneFilterSeedOneSession}{0.964}
\newcommand{\resToyotaPoneFilterSeedOneIdentity}{0.517}
\newcommand{\resToyotaPoneFilterSeedOneCamera}{0.950}
\newcommand{\resToyotaBOneFilterSeedOneIndex}{1}
\newcommand{\resToyotaBOneFilterSeedOneAction}{0.637}
\newcommand{\resToyotaBOneFilterSeedOneClip}{0.798}
\newcommand{\resToyotaBOneFilterSeedOneSession}{0.964}
\newcommand{\resToyotaBOneFilterSeedOneIdentity}{0.511}
\newcommand{\resToyotaBOneFilterSeedOneCamera}{0.943}
\newcommand{\resToyotaOursFilterSeedOneIndex}{1}
\newcommand{\resToyotaOursFilterSeedOneAction}{0.624}
\newcommand{\resToyotaOursFilterSeedOneClip}{0.299}
\newcommand{\resToyotaOursFilterSeedOneSession}{0.536}
\newcommand{\resToyotaOursFilterSeedOneIdentity}{0.109}
\newcommand{\resToyotaOursFilterSeedOneCamera}{0.729}
\newcommand{\resToyotaPoneFilterSeedTwoIndex}{2}
\newcommand{\resToyotaPoneFilterSeedTwoAction}{0.618}
\newcommand{\resToyotaPoneFilterSeedTwoClip}{0.823}
\newcommand{\resToyotaPoneFilterSeedTwoSession}{0.964}
\newcommand{\resToyotaPoneFilterSeedTwoIdentity}{0.434}
\newcommand{\resToyotaPoneFilterSeedTwoCamera}{0.954}
\newcommand{\resToyotaBOneFilterSeedTwoIndex}{2}
\newcommand{\resToyotaBOneFilterSeedTwoAction}{0.613}
\newcommand{\resToyotaBOneFilterSeedTwoClip}{0.859}
\newcommand{\resToyotaBOneFilterSeedTwoSession}{1.000}
\newcommand{\resToyotaBOneFilterSeedTwoIdentity}{0.378}
\newcommand{\resToyotaBOneFilterSeedTwoCamera}{0.948}
\newcommand{\resToyotaOursFilterSeedTwoIndex}{2}
\newcommand{\resToyotaOursFilterSeedTwoAction}{0.619}
\newcommand{\resToyotaOursFilterSeedTwoClip}{0.344}
\newcommand{\resToyotaOursFilterSeedTwoSession}{0.607}
\newcommand{\resToyotaOursFilterSeedTwoIdentity}{0.120}
\newcommand{\resToyotaOursFilterSeedTwoCamera}{0.710}
\newcommand{\resToyotaRerunFinalFilterIndex}{2}
\newcommand{\resToyotaRerunFinalFilterAction}{0.557}
\newcommand{\resToyotaRerunFinalFilterClip}{0.299}
\newcommand{\resToyotaRerunFinalFilterSession}{0.500}
\newcommand{\resToyotaRerunFinalFilterIdentity}{0.115}
\newcommand{\resToyotaRerunFinalFilterCamera}{0.620}

\newcommand{\resDLThreeSeeds}{3}
\newcommand{\resDLThreeRatioLow}{0.81}
\newcommand{\resDLThreeRatioHigh}{0.86}
\newcommand{\resDLThreeOursTrained}{0.453}
\newcommand{\resDLThreePoneTrained}{0.459}
\newcommand{\resDLThreePoneAllVerbs}{\paperstat{0.315}{0.001}}
\newcommand{\resDLThreePoneVerb}{\paperstat{0.270}{0.001}}
\newcommand{\resDLThreePoneObjects}{\paperstat{0.304}{0.007}}
\newcommand{\resDLThreePoneRoom}{\paperstat{0.238}{0.002}}
\newcommand{\resDLThreeOursAllVerbs}{\paperstat{0.273}{0.016}}
\newcommand{\resDLThreeOursVerb}{\paperstat{0.218}{0.017}}
\newcommand{\resDLThreeOursObjects}{\paperstat{0.251}{0.008}}
\newcommand{\resDLThreeOursRoom}{\paperstat{0.151}{0.019}}
\newcommand{\resDLThreeFilteredAllVerbs}{\paperstat{0.265}{0.023}}
\newcommand{\resDLThreeFilteredVerb}{\paperstat{0.210}{0.024}}
\newcommand{\resDLThreeFilteredObjects}{\paperstat{0.243}{0.005}}
\newcommand{\resDLThreeFilteredRoom}{\paperstat{0.111}{0.006}}
\newcommand{\resDLThreeLabelsAllVerbs}{\paperstat{0.270}{0.010}}
\newcommand{\resDLThreeLabelsVerb}{\paperstat{0.106}{0.005}}
\newcommand{\resDLThreeLabelsObjects}{\paperstat{0.193}{0.003}}
\newcommand{\resDLThreeLabelsRoom}{\paperstat{0.074}{0.003}}

\newcommand{\qualTokensPsnr}{13.34 [12.51, 14.19]}
\newcommand{\qualTokensSsim}{0.379 [0.343, 0.412]}
\newcommand{\qualTokensRetrieval}{0.028 [0.016, 0.041]}
\newcommand{\qualTempoPsnr}{12.36 [11.61, 13.09]}
\newcommand{\qualTempoSsim}{0.355 [0.320, 0.390]}
\newcommand{\qualTempoRetrieval}{0.002 [0.000, 0.005]}
\newcommand{\qualPonePsnr}{12.27 [11.65, 12.91]}
\newcommand{\qualPoneSsim}{0.354 [0.319, 0.389]}
\newcommand{\qualPoneRetrieval}{0.003 [0.000, 0.008]}
\newcommand{\qualBonePsnr}{12.27 [11.65, 12.92]}
\newcommand{\qualBoneSsim}{0.354 [0.320, 0.388]}
\newcommand{\qualBoneRetrieval}{0.001 [0.000, 0.003]}
\newcommand{\qualOursPsnr}{11.89 [11.28, 12.52]}
\newcommand{\qualOursSsim}{0.346 [0.311, 0.382]}
\newcommand{\qualOursRetrieval}{0.006 [0.002, 0.013]}
\newcommand{\qualFilterPsnr}{12.01 [11.37, 12.76]}
\newcommand{\qualFilterSsim}{0.349 [0.313, 0.385]}
\newcommand{\qualFilterRetrieval}{0.000 [0.000, 0.000]}
\newcommand{\qualNullPsnr}{11.71 [11.10, 12.55]}
\newcommand{\qualNullSsim}{0.327 [0.293, 0.364]}
\newcommand{\qualNullRetrieval}{0.001 [0.000, 0.003]}
\newcommand{\qualMedianPsnr}{11.93 [11.29, 12.81]}
\newcommand{\qualMedianSsim}{0.345 [0.308, 0.384]}
\newcommand{\qualMedianRetrieval}{0.001}
\newcommand{\qualSpatialPsnr}{15.11}
\newcommand{\qualSpatialSsim}{0.389}
\newcommand{\qualSpatialRetrieval}{0.618}
\newcommand{\qualPairZeroPsnr}{-0.38 [-0.53, -0.25] *}
\newcommand{\qualPairZeroSame}{-0.28 [-0.46, -0.13] *}
\newcommand{\qualPairZeroRetrieval}{+0.003 [-0.001, +0.010]}
\newcommand{\qualPairOnePsnr}{-0.38 [-0.54, -0.23] *}
\newcommand{\qualPairOneSame}{-0.29 [-0.48, -0.12] *}
\newcommand{\qualPairOneRetrieval}{+0.005 [+0.001, +0.012] *}
\newcommand{\qualPairTwoPsnr}{-0.46 [-0.69, -0.28] *}
\newcommand{\qualPairTwoSame}{-0.31 [-0.52, -0.15] *}
\newcommand{\qualPairTwoRetrieval}{+0.004 [+0.001, +0.009] *}
\newcommand{\qualPairThreePsnr}{-0.26 [-0.50, +0.01]}
\newcommand{\qualPairThreeSame}{-0.34 [-0.56, -0.17] *}
\newcommand{\qualPairThreeRetrieval}{-0.003 [-0.008, +0.000]}
\newcommand{\qualPairFourPsnr}{-0.00 [-0.04, +0.03]}
\newcommand{\qualPairFourSame}{+0.00 [-0.02, +0.03]}
\newcommand{\qualPairFourRetrieval}{-0.002 [-0.007, +0.000]}
\newcommand{\qualOursNull}{+0.20 [-0.07, +0.51]}
\newcommand{\qualOursMedianRetrieval}{+0.005 [+0.001, +0.012] *}
\newcommand{\qualTrainFrames}{7,302}
\newcommand{\qualValFrames}{698}
\newcommand{\qualEvalFrames}{1,009}
\newcommand{\qualChance}{0.001}
\newcommand{\qualSinglePone}{0.466 $\pm$ 0.033}
\newcommand{\qualSingleOurs}{0.231 $\pm$ 0.004}
\newcommand{\qualMultiPone}{0.732}
\newcommand{\qualMultiOurs}{0.459}

\newcommand{\resCompleteFioresiTestIdentity}{0.488}
\newcommand{\resCompleteFioresiVsTunedIdentityDiff}{-0.026}
\newcommand{\resCompleteFioresiVsTunedIdentityInterval}{[-0.058, +0.003]}
\newcommand{\resCompleteOursVsFioresiIdentityDiff}{-0.270}
\newcommand{\resCompleteOursVsFioresiIdentityInterval}{[-0.365, -0.182]}
\newcommand{\resCompleteOursVsFioresiReidDiff}{-0.218}
\newcommand{\resCompleteOursVsFioresiReidInterval}{[-0.289, -0.146]}
\newcommand{\resCompleteOursVsFioresiActionDiff}{-0.003}
\newcommand{\resCompleteOursVsFioresiActionInterval}{[-0.024, +0.014]}
\newcommand{\resCompleteFioresiAdaptIdentity}{0.227}
\newcommand{\resCompleteFioresiMappingRoom}{0.356}
\newcommand{\resCompleteFioresiToyotaParticipant}{0.694}

\newcommand{\resCompleteToyotaTempoFeatureActionBalAccMean}{0.581}
\newcommand{\resCompleteToyotaTempoFeatureActionBalAccStd}{0.008}
\newcommand{\resCompleteToyotaTempoFeatureReIdClipMean}{0.954}
\newcommand{\resCompleteToyotaTempoFeatureReIdClipStd}{0.032}
\newcommand{\resCompleteToyotaTempoFeatureReIdSessionMean}{0.988}
\newcommand{\resCompleteToyotaTempoFeatureReIdSessionStd}{0.021}
\newcommand{\resCompleteToyotaTempoFeatureCrossCameraIdMean}{0.290}
\newcommand{\resCompleteToyotaTempoFeatureCrossCameraIdStd}{0.084}
\newcommand{\resCompleteToyotaTempoFeatureCameraMean}{0.984}
\newcommand{\resCompleteToyotaTempoFeatureCameraStd}{0.000}
\newcommand{\resCompleteToyotaTempoFilterFeatureActionBalAccMean}{0.573}
\newcommand{\resCompleteToyotaTempoFilterFeatureActionBalAccStd}{0.007}
\newcommand{\resCompleteToyotaTempoFilterFeatureReIdClipMean}{0.940}
\newcommand{\resCompleteToyotaTempoFilterFeatureReIdClipStd}{0.021}
\newcommand{\resCompleteToyotaTempoFilterFeatureReIdSessionMean}{0.976}
\newcommand{\resCompleteToyotaTempoFilterFeatureReIdSessionStd}{0.021}
\newcommand{\resCompleteToyotaTempoFilterFeatureCrossCameraIdMean}{0.647}
\newcommand{\resCompleteToyotaTempoFilterFeatureCrossCameraIdStd}{0.094}
\newcommand{\resCompleteToyotaTempoFilterFeatureCameraMean}{0.888}
\newcommand{\resCompleteToyotaTempoFilterFeatureCameraStd}{0.042}
\newcommand{\resCompleteToyotaTempoDecoderZeroShotActionBalAccMean}{0.236}
\newcommand{\resCompleteToyotaTempoDecoderZeroShotActionBalAccStd}{0.003}
\newcommand{\resCompleteToyotaFioresiDecoderZeroShotActionBalAccMean}{0.240}
\newcommand{\resCompleteToyotaFioresiDecoderZeroShotActionBalAccStd}{0.003}
\newcommand{\resCompleteToyotaTunedFilterDecoderZeroShotActionBalAccMean}{0.238}
\newcommand{\resCompleteToyotaTunedFilterDecoderZeroShotActionBalAccStd}{0.001}
\newcommand{\resCompleteToyotaFioresiFilterDecoderZeroShotActionBalAccMean}{0.236}
\newcommand{\resCompleteToyotaFioresiFilterDecoderZeroShotActionBalAccStd}{0.006}
\newcommand{\resCompleteToyotaOursFilterDecoderZeroShotActionBalAccMean}{0.238}
\newcommand{\resCompleteToyotaOursFilterDecoderZeroShotActionBalAccStd}{0.007}
\newcommand{\resCompleteToyotaTempoDecoderCameraMean}{0.979}
\newcommand{\resCompleteToyotaTempoDecoderCameraStd}{0.005}
\newcommand{\resCompleteToyotaTempoDecoderParticipantMean}{0.834}
\newcommand{\resCompleteToyotaTempoDecoderParticipantStd}{0.055}
\newcommand{\resCompleteToyotaFioresiDecoderCameraMean}{0.951}
\newcommand{\resCompleteToyotaFioresiDecoderCameraStd}{0.011}
\newcommand{\resCompleteToyotaFioresiDecoderParticipantMean}{0.694}
\newcommand{\resCompleteToyotaFioresiDecoderParticipantStd}{0.088}
\newcommand{\resCompleteToyotaTunedFilterDecoderCameraMean}{0.877}
\newcommand{\resCompleteToyotaTunedFilterDecoderCameraStd}{0.024}
\newcommand{\resCompleteToyotaTunedFilterDecoderParticipantMean}{0.702}
\newcommand{\resCompleteToyotaTunedFilterDecoderParticipantStd}{0.086}
\newcommand{\resCompleteToyotaFioresiFilterDecoderCameraMean}{0.856}
\newcommand{\resCompleteToyotaFioresiFilterDecoderCameraStd}{0.009}
\newcommand{\resCompleteToyotaFioresiFilterDecoderParticipantMean}{0.695}
\newcommand{\resCompleteToyotaFioresiFilterDecoderParticipantStd}{0.095}
\newcommand{\resCompleteToyotaOursFilterDecoderCameraMean}{0.596}
\newcommand{\resCompleteToyotaOursFilterDecoderCameraStd}{0.012}
\newcommand{\resCompleteToyotaOursFilterDecoderParticipantMean}{0.272}
\newcommand{\resCompleteToyotaOursFilterDecoderParticipantStd}{0.037}

\newcommand{\resSplavuSweepDefaultWeight}{1}
\newcommand{\resSplavuSweepDefaultRecording}{0.534}
\newcommand{\resSplavuSweepDefaultAction}{0.622}
\newcommand{\resSplavuSweepDefaultUnseen}{0.217}
\newcommand{\resSplavuSweepMediumWeight}{10}
\newcommand{\resSplavuSweepMediumRecording}{0.468}
\newcommand{\resSplavuSweepMediumAction}{0.615}
\newcommand{\resSplavuSweepMediumUnseen}{0.206}
\newcommand{\resSplavuSweepHighWeight}{100}
\newcommand{\resSplavuSweepHighRecording}{0.433}
\newcommand{\resSplavuSweepHighAction}{0.604}
\newcommand{\resSplavuSweepHighUnseen}{0.163}
\newcommand{\resSplavuSweepOursAction}{0.619}
\newcommand{\resSplavuSweepOursUnseen}{0.149}
\newcommand{\resSplavuSweepSeeds}{3}
\newcommand{\resSplavuSweepDimension}{512}

\newcommand{\resToyotaSplavuLossAction}{0.690}
\newcommand{\resToyotaSplavuLossActionStd}{0.010}
\newcommand{\resToyotaSplavuLossClip}{0.847}
\newcommand{\resToyotaSplavuLossClipStd}{0.045}
\newcommand{\resToyotaSplavuLossSession}{0.972}
\newcommand{\resToyotaSplavuLossSessionStd}{0.048}
\newcommand{\resToyotaSplavuLossIdentity}{0.300}
\newcommand{\resToyotaSplavuLossIdentityStd}{0.136}
\newcommand{\resToyotaSplavuLossCamera}{0.978}
\newcommand{\resToyotaSplavuLossCameraStd}{0.003}
\newcommand{\resToyotaSplavuLossFilterAction}{0.677}
\newcommand{\resToyotaSplavuLossFilterActionStd}{0.008}
\newcommand{\resToyotaSplavuLossFilterClip}{0.849}
\newcommand{\resToyotaSplavuLossFilterClipStd}{0.053}
\newcommand{\resToyotaSplavuLossFilterSession}{0.952}
\newcommand{\resToyotaSplavuLossFilterSessionStd}{0.055}
\newcommand{\resToyotaSplavuLossFilterIdentity}{0.564}
\newcommand{\resToyotaSplavuLossFilterIdentityStd}{0.094}
\newcommand{\resToyotaSplavuLossFilterCamera}{0.961}
\newcommand{\resToyotaSplavuLossFilterCameraStd}{0.007}
\newcommand{\resToyotaSplavuLossSeedZeroIndex}{0}
\newcommand{\resToyotaSplavuLossSeedZeroEpoch}{5}
\newcommand{\resToyotaSplavuLossSeedZeroBlur}{0.982}
\newcommand{\resToyotaSplavuLossSeedOneIndex}{1}
\newcommand{\resToyotaSplavuLossSeedOneEpoch}{5}
\newcommand{\resToyotaSplavuLossSeedOneBlur}{1.000}
\newcommand{\resToyotaSplavuLossSeedTwoIndex}{2}
\newcommand{\resToyotaSplavuLossSeedTwoEpoch}{4}
\newcommand{\resToyotaSplavuLossSeedTwoBlur}{0.872}

\newcommand{\resTransferOursUnseen}{0.149}
\newcommand{\resTransferOursReid}{0.294}
\newcommand{\resTransferPoneUnseen}{0.155}
\newcommand{\resTransferPoneReid}{0.411}
\newcommand{\resTransferSplavuUnseen}{0.149}
\newcommand{\resTransferSplavuReid}{0.409}

\begin{abstract}
Recent advances in vision-language models (VLMs) enable smart home systems to understand human activities. Collaborative inference keeps raw video local by sending an embedding from the device to the cloud. However, this embedding can still reveal identity, location, and links across recordings. We propose a privacy-preserving framework in which a small on-device VLM encoder learns to produce privacy-protected video embeddings for a frozen cloud VLM decoder that answers approved action and object questions. We introduce a Linkability Suppression Loss (LSL) that combines action conditioning and an explicit stopping rule to discourage same-recording matching, while action supervision and decoder consistency retain task information. Experiments on Charades and Toyota Smarthome show reduced identification and recording linkage for people excluded from encoder training and model selection. On Toyota, clip re-identification falls from 0.840 to 0.310, while action accuracy remains close to the baseline (0.626 versus 0.636). These privacy gains persist when attackers combine multiple clips or adapt the cloud decoder to recover private information. On Charades, the cloud decoder also answers approved questions not used during training.

\end{abstract}

\section{Introduction}
\label{sec:intro}

Cameras and smart devices help people recognize important events and support daily activities.
In a conventional cloud-based system, video is sent to a computer vision model for tasks such as action recognition.
This creates a practical dilemma: the same video that enables assistance also reveals people's appearance and surroundings.
Anyone who obtains the stream, in transit or inside the cloud, can inspect information beyond what the intended task requires.

\begin{figure}[t]
    \centering
    \includegraphics[width=\columnwidth]{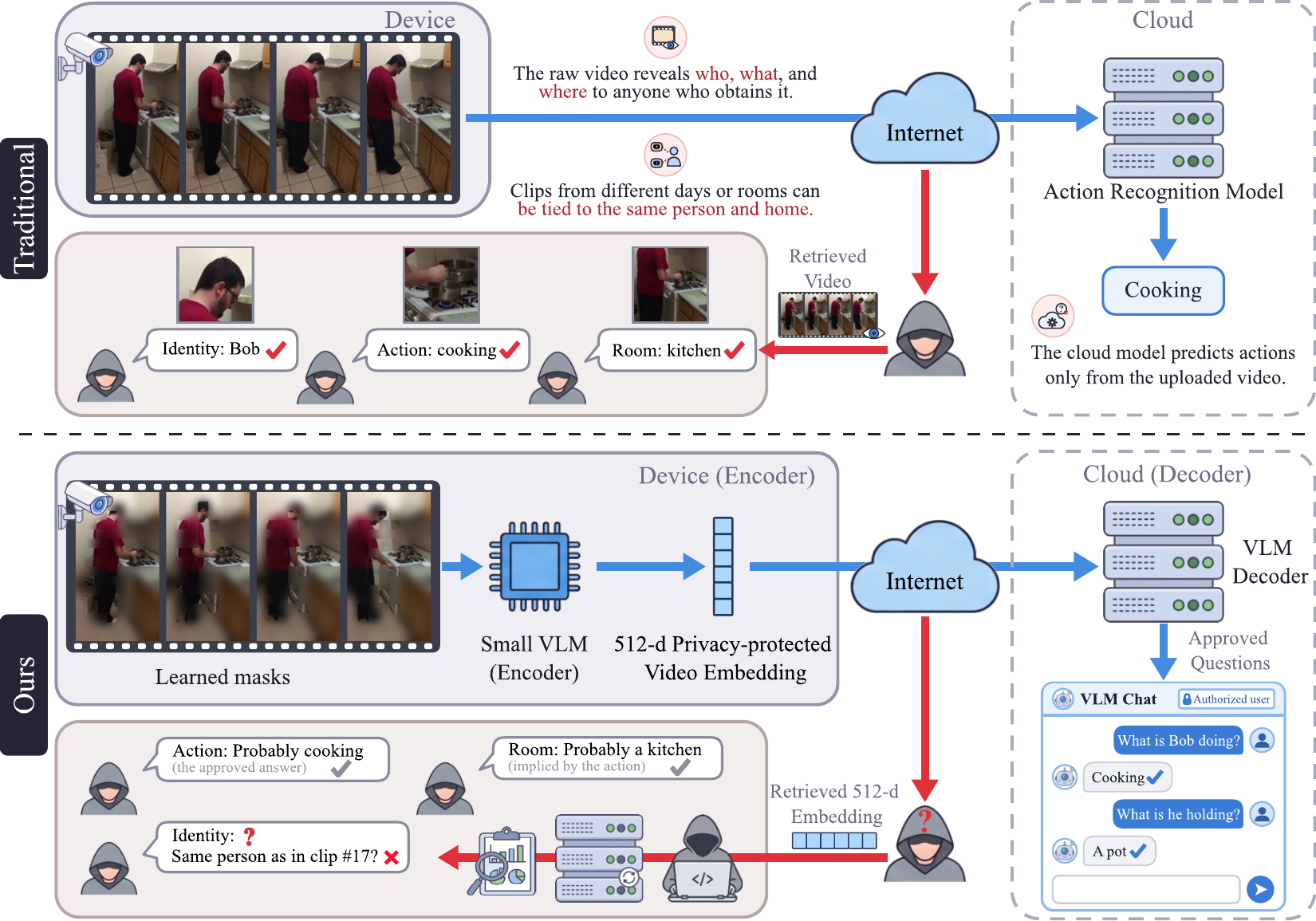}
    \caption{Conventional cameras upload video that exposes people's appearance and surroundings. Our edge device keeps video local and sends a privacy-protected 512-d video embedding to a frozen cloud VLM decoder. An authorized user can ask approved questions such as ``What is the person doing?'', while our method enhances protection against identification and linkage across recordings if an attacker obtains the embedding.}
    \label{fig:teaser}
    \vspace{-10pt}
\end{figure}

Advances in vision-language models (VLMs) have enabled systems to understand videos and answer questions about activities, objects, and events~\cite{bai2025qwen3vltechnicalreport}.
For a smart home assistant, this means answering questions such as ``What is the person doing?'' or ``What are they holding?'' One way to support these capabilities on smart devices is split inference: a small model encodes video locally, and a larger cloud VLM answers questions from the transmitted representation~\cite{Fei_2026}. This keeps raw video on the device while retaining a flexible interface for questions.

Private information can still reach the cloud through the transmitted embedding.
CapRecover recovers captions and labels from intermediate visual features~\cite{xiu2025caprecover}, and Jin et al. reconstruct images and text from hidden states in collaborative VLM inference~\cite{jin2026inverting}.
VLMs can also infer personal attributes from everyday videos~\cite{Zhang_2026}.
Encrypting the connection protects transmission, but the cloud still receives a representation that an adversary could exploit.
An assistant intended to describe actions and objects may therefore expose cues to who a person is, where they are, or whether they appear in another recording.

Previous work protects visual privacy by transforming the input or learning anonymized representations~\cite{Kumawat_2022}. SPAct and SPLAVU (Fioresi et al.) preserve action information while suppressing associations between video views, without requiring labels for private attributes~\cite{Dave_2022_CVPR,ICLR2026_aad2c35b}.
In split VLM inference, TGAP modifies the image features sent to the cloud~\cite{li2026defendingwearablevlmsprivate}, while QPriv-VL selects which features to send based on the user's question~\cite{syfullah2026dontsenddontneed}. One important challenge these approaches do not yet address is learning a compact video embedding that supports action and object questions while limiting leakage.

We propose a framework for privacy-preserving video understanding using small VLMs, based on an edge--cloud collaborative architecture (Fig.~\ref{fig:teaser}). On the device, a learned mask keeps selected regions sharp and blurs the rest before compression. The small VLM uses learned query tokens to compress the clip; their outputs are pooled and projected into a 512-dimensional video embedding.
In the cloud, an input adapter converts this embedding into tokens for a frozen VLM decoder that answers approved action and object questions. We train our encoder with three objectives: action supervision to retain task information, a Linkability Suppression Loss (LSL) to discourage matching clips from the same recording while accounting for shared action information, and decoder consistency to retain the original model's ability to answer approved questions. Encoder training uses action annotations and recording membership, without identity or room annotations. We evaluate the framework on Charades~\cite{Sigurdsson_2016} and Toyota Smarthome~\cite{Das_2019_ICCV}, including identity and re-identification attacks on people excluded from encoder training and model selection.

\mysection{Contributions.} Our main contributions are as follows:

\begin{itemize}
    \item We develop a privacy-preserving framework for split video understanding using small VLMs. Our encoder produces a privacy-protected video embedding per clip for approved action and object questions answered by a frozen cloud VLM decoder, without requiring the question on the device.
    
    \item We introduce Linkability Suppression Loss (LSL) to discourage linking clips from the same recording. LSL accounts for shared action information to help retain cues needed for action recognition, and uses an explicit stopping rule to avoid continually increasing suppression. Encoder training uses action annotations and recording membership, without identity or room labels.
    
    \item We evaluate our framework on Charades and Toyota Smarthome, demonstrating reduced identification and recording linkage while retaining action utility. We compare against privacy baselines and evaluate robustness under multiple attacks, including decoder adaptation.

\end{itemize}

\section{Related Work}
\label{sec:related}

\mysection{Privacy in Vision-Language Models.} VLM privacy research examines which sensitive attributes models can infer from images and videos~\cite{Tsaprazlis_2026_ECCV,Zhang_2026} and how to limit their exposure through privacy-aware tuning~\cite{samson2026privacyaware} or by protecting inputs sent to cloud models~\cite{Hui_2026}. In split inference, defenses modify or select visual features before they reach the cloud. TGAP transforms image tokens~\cite{li2026defendingwearablevlmsprivate}, QPriv-VL selects them with a sensitivity head trained on privacy labels~\cite{syfullah2026dontsenddontneed}, and SAGE compresses protected image representations~\cite{li2026sage} before transmission. These defenses study image inputs. Attacks on transmitted features infer attributes~\cite{yao2026labelbudgetedattributeinferenceprotected}, reconstruct images~\cite{qiu2025revisitingprivacyriskssplit,Athanasiou_2026}, or decode captions and text through a language model~\cite{xiu2025caprecover,jin2026inverting}.

\mysection{Video Understanding with VLMs.} Video VLMs compress spatial and temporal information to fit the decoder's input budget~\cite{pmlr-v267-shen25j, ICLR2026_b14d7175}. Tempo, for example, uses a small VLM to compress video for a larger decoder~\cite{Fei_2026}. Token-Budget Distillation uses LoRA to distill answers from a teacher that sees all visual tokens~\cite{Guo_2026}.

\mysection{Privacy-Preserving Video Understanding.} Privacy-preserving methods for video understanding include transforming inputs with learned blur and quantization~\cite{Kumawat_2022} or selective obfuscation~\cite{Ilic_2024_CVPR,wang2026egoveil}, or limiting sensitive information during acquisition with learned optics for computer vision tasks~\cite{Hinojosa_2021_ICCV, Hinojosa_2022, Lopez_2024_CVPR}. Several privacy-preserving methods use private-attribute labels~\cite{Roy_2019_CVPR, Li_2023_ICCV, Aslam_2026_CVPR}. Instead, SPAct uses a contrastive objective to suppress agreement between frames of the same video without labels for private attributes~\cite{Dave_2022_CVPR}; TeD-SPAD extends this to anomaly detection~\cite{Fioresi_2023_ICCV}; and SPLAVU trains a latent anonymization module on a frozen video encoder~\cite{ICLR2026_aad2c35b}. Grid-LOGAT keeps video local by sending edge-VLM descriptions to a cloud LLM~\cite{chowdhury2025grid}. In this work, we train privacy protection within a small device VLM to limit identification and linkage across recordings. The device produces compact video embeddings that support approved action and object questions through a frozen cloud VLM decoder.

\section{Method}
\label{sec:method}

We address video understanding with split computation: an edge device encodes a video clip $x$ into an embedding $z$, and a cloud VLM answers a question $q$ from $z$ alone. The approved questions ask what a person is doing and which objects they use. Our goal is an embedding that supports these approved questions while limiting information that could reveal who appears in the clip, where it was recorded, or which other recordings show the same person. Since the answers themselves carry some of this information, we aim to limit what $z$ reveals beyond them.

\mysection{Threat model.}
\label{sec:threat-model}
We trust the edge device, which processes video locally and transmits only $z$. An adversary obtains $z$ by intercepting the transmission or accessing the cloud, and knows the full system design~\cite{kerckhoffs1883}. The adversary has labeled auxiliary clips, including other recordings of the people being attacked, and uses them to train models for room recognition, identification, and re-identification across recordings. With cloud access, the adversary can also ask unapproved questions or adapt the decoder.

\begin{figure*}[t]
    \centering
    \includegraphics[width=0.95\textwidth]{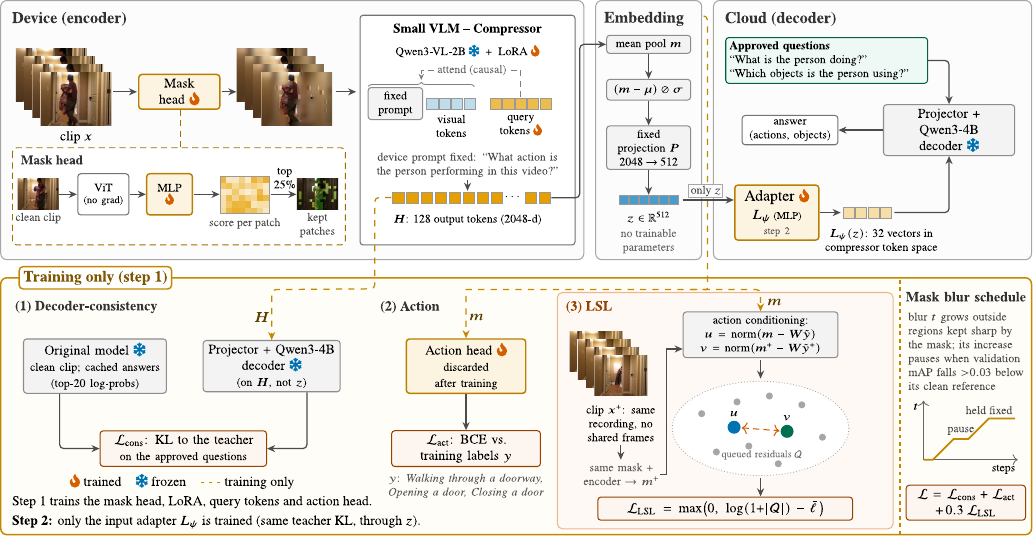}
    \caption{Top: the learned mask and small VLM encoder produce a 512-d video embedding under a fixed device prompt. Only this embedding reaches the cloud, where an input adapter supplies the frozen projector and decoder. Bottom: device training combines action supervision, LSL, and decoder-consistency with the frozen original model on clean clips. The action loss and LSL use pooled features $m$; consistency uses the full tokens $H$. The input adapter is fitted afterward with the device frozen.}
    \label{fig:method}
    \vspace{-10pt}
\end{figure*}

\mysection{Overview.}
Figure~\ref{fig:method} shows our framework. The encoder (Sec.~\ref{sec:encoder}) runs on the device and produces $z$, which a frozen cloud decoder (Sec.~\ref{sec:cloud}) uses to answer approved questions. Three objectives guide our encoder training (Sec.~\ref{sec:training}).

\subsection{Encoder}
\label{sec:encoder}

We build on Tempo~\cite{Fei_2026}, which pairs a small VLM that compresses video into tokens with a larger language decoder. Our encoder adapts Tempo's 2B Qwen3-VL~\cite{bai2025qwen3vltechnicalreport} compressor. First, a learned mask processes the eight RGB frames before compression. Then, given these masked frames and a text prompt, the compressor outputs $N=128$ tokens $H_\theta(x)\in\mathbb R^{N\times d}$, with $d=2048$, one for each of its $N$ query tokens. We keep the pretrained weights frozen and train three encoder components: the query tokens, rank-16 LoRA adapters~\cite{hu2022lora} on the attention layers of the vision encoder and the language model, and the mask. We denote their trainable parameters collectively by $\theta$. The device always uses one fixed action prompt. 

\mysection{Learned mask.} We use a mask to limit the visual detail that reaches the compressor. Blurring most of the clip reduces the visual information compressed in the embedding, and the learned mask decides which patches to keep sharp for task utility. We first pass the clean clip through the same vision encoder used by the compressor to extract visual features. A two-layer scoring head uses these features to assign a score to each merged visual patch. Gradients are stopped at the extracted features, so this scoring pass does not update the vision encoder. The top 25\% of patches across the clip stay sharp, and the remaining patches are taken from a Gaussian-blurred copy before the compression pass. We train the scoring head jointly with the encoder using the objectives in Sec.~\ref{sec:training}, without identity, room, or mask annotations. We use hard patch selection in the forward pass and a smooth approximation during backpropagation so the head can learn which patches to retain.

\mysection{Video embedding.}
The device transmits a fixed projection of the mean token $m_\theta(x)=N^{-1}\sum_{i=1}^{N}H_\theta(x)_i$:
\begin{equation}
    z = P^\top\bigl((m_\theta(x)-\mu)\oslash\sigma\bigr)
    \in\mathbb R^{512},
    \label{eq:representation}
\end{equation}
where $\mu$ and $\sigma$ are the per-dimension mean and standard deviation of $m_\theta$, computed after encoder training from training clips excluding those reserved for identity evaluation (supplementary material, Sec.~\ref{sec:method-implementation}). $\oslash$ denotes element-wise division, and $P\in\mathbb R^{d\times512}$ is a fixed random matrix with orthonormal columns.
Pooling and projection define only a compact transmission interface; privacy protection comes from training the encoder parameters $\theta$. When room or camera labels are available for training clips, an optional filter can be applied to $m_\theta(x)$ before Eq.~\eqref{eq:representation}. We first regress these labels on the action labels and their pairwise interactions, then use the residuals as targets for LEACE~\cite{NEURIPS2023_d066d21c}. This targets linear room or camera information beyond these action features. The filter is fitted after encoder training on the same subset as $\mu$ and $\sigma$ and is not part of the proposed objectives. Therefore, we report it as ``Ours + room filter'' on Charades and ``Ours + camera filter'' on Toyota Smarthome. The smaller $K$-dimensional task embeddings in Sec.~\ref{sec:evaluation} are linear projections of $z$ fitted afterward with action supervision.

\subsection{Decoder}
\label{sec:cloud}

The cloud answers questions with the frozen projector and 4B language decoder, which expect compressor tokens as input. We train an input adapter $L_\psi$, implemented with a multilayer perceptron (MLP), to convert the received $z$ into vectors in the compressor token space. These vectors pass through the projector, together with a fixed segment timestamp that is identical for every clip, to the decoder, which generates the answer to the question $q$. The adapter parameters $\psi$ are the only parameters we train (Sec.~\ref{sec:training}). 

\subsection{Privacy-Preserving Training}
\label{sec:training}

We train the encoder parameters $\theta$ together with a temporary action head $h_\phi$ using
\begin{equation}
    \mathcal L = \mathcal L_{\mathrm{act}}
    + \lambda_{\mathrm{LSL}}\mathcal L_{\mathrm{LSL}}
    + \lambda_{\mathrm{cons}}\mathcal L_{\mathrm{cons}}.
    \label{eq:total-loss}
\end{equation}
The action loss ($\mathcal L_{\mathrm{act}}$) retains information needed for the supervised task. Our Linkability Suppression Loss $\mathcal L_{\mathrm{LSL}}$ discourages matching clips from the same recording, while decoder consistency $\mathcal L_{\mathrm{cons}}$ encourages agreement with the original model's answers to approved questions. Encoder training uses action labels and recording membership, without identity or room labels.

\mysection{Action supervision.} Our head $h_\phi$, predicts the action labels $y\in\{0,1\}^{C}$ of the $C$ supervised classes from the pooled feature $m_\theta(x)$. We train it with binary cross-entropy on Charades, where clips are multi-label, and with cross-entropy on Toyota Smarthome. We discard it after training.

\mysection{Linkability Suppression Loss (LSL)}
Following established privacy terminology~\cite{pfitzmann2010terminology}, embeddings are linkable when an adversary can tell whether two of them originate from the same source. Two clips of the same recording, seen from one camera, share a person and their surroundings. Recording membership therefore supplies a training signal for cues that support linking, without identity or room labels. For each training clip $x$, we randomly select another training clip $x^+$ from the same recording in each epoch, excluding clips that share frames with $x$, and encode both clips with gradients through both branches. LSL then penalizes the encoder when a contrastive loss finds $x^+$ easier to match to $x$ than other clips. The action and consistency losses supervise $x$ only. If no clip satisfies the sampling conditions, we omit LSL for $x$. Our LSL adds two ingredients: action conditioning and an explicit stopping rule.

\noindent \textit{Action conditioning.}
Clips from the same recording may share action information that we want to preserve for action recognition. Before computing their similarity, we subtract from each mean token embedding $m_\theta(x)$ the component predicted by its action labels:
\[
u = \operatorname{norm}\bigl(m_\theta(x)-W\tilde{y}\bigr), 
\]
where $\tilde y=[1,y^\top]^\top\in\mathbb R^{C+1}$ augments the clip's action-label vector $y\in\mathbb R^C$ with a constant for the intercept, and $\operatorname{norm}$ denotes $L_2$ normalization. We estimate $W\in\mathbb R^{d\times(C+1)}$ by ridge regression using stored embeddings and action labels from training clips. We periodically recompute $W$ using the latest stored embeddings and keep it fixed between updates. We compute $v$ for $x^+$ in the same way, using its own action labels. LSL compares the residuals to reduce suppression of similarity explained by actions.

\noindent \textit{Suppression with a stopping rule.}
We measure how easily $u$ can be matched to $v$, the residual of the sampled same-recording clip $x^+$, against a queue $\mathcal Q$ of residuals from recent clips, using a contrastive cross-entropy loss~\cite{pmlr-v119-chen20j}.
\begin{equation}
    \ell(u,v)=\log\!\left(1+\sum_{r\in\mathcal Q}
    \exp\!\left(\frac{u^\top r-u^\top v}{\tau}\right)\right),
    \label{eq:contrastive}
\end{equation}
where $\tau>0$ is the temperature. Contrastive learning minimizes $\ell$ to increase similarity between $u$ and $v$. We do the opposite: we increase $\ell$, but only up to $\log(1+|\mathcal Q|)$, the reference value obtained when $v$ and every queue entry receive the same matching score for $u$.
At this reference, the probability assigned to $v$ is $1/(1+|\mathcal Q|)$:
\begin{equation}
    \mathcal L_{\mathrm{LSL}}
    =\bigl[\log(1+|\mathcal Q|)-\bar\ell\bigr]_+,
    \ 
    \bar\ell=\tfrac12\bigl[\ell(u,v)+\ell(v,u)\bigr],
    \label{eq:linkability}
\end{equation}
where $[a]_+=\max(0,a)$. We call the hinge in Eq.~\eqref{eq:linkability} the \emph{stopping rule}: it stops the suppression of a pair, with zero loss and zero gradient, as soon as the symmetric contrastive loss $\bar\ell$ reaches the chance-level reference $\log(1+|\mathcal Q|)$. LSL thus pushes same-recording clips toward being matched at chance and no further. Refer to Table~\ref{tab:ablation-main} for ablations of action conditioning and the stopping rule.

\mysection{Decoder-consistency.}
Action labels cover only the supervised classes, whereas the cloud should also answer object questions and questions about other actions.
We therefore distill~\cite{Hinton2015} the answers of the original model, which sees the clean clip and is never updated.
For each approved question $q$, this teacher uses $q$ to prompt both its compressor and its decoder, whereas our encoder always uses the fixed action prompt; we cache the teacher's answer and its token distributions. We then feed the encoder tokens $H_\theta(x)$ through the frozen projector and decoder. At each answer position $j$, the decoder receives $q$ and the teacher's answer tokens before position $j$. We minimize
\begin{equation}
    \mathcal L_{\mathrm{cons}}(x,q)
    =\frac{1}{A}\sum_{j=1}^{A}
      D_{\mathrm{KL}}\!\left(\tilde p_{T,j}\,\|\,\tilde p_{\theta,j}\right),
    \label{eq:consistency}
\end{equation}
where $A$ is the teacher's answer length. At each position $j$, we retain the teacher's 20 most likely vocabulary tokens to reduce the storage needed for cached targets. The distributions $\tilde p_{T,j}$ and $\tilde p_{\theta,j}$ are the teacher's and our model's next-token probabilities, respectively, restricted and renormalized over this same set. Gradients pass through the frozen decoder into the encoder. This loss requires no additional annotations and acts on the full tokens $H_\theta(x)$, which never leave the device, while the action loss and LSL act on the mean token embedding $m_\theta(x)$. It encourages agreement with the original model on approved questions, without passing through $z$ or the cloud input adapter.

\mysection{Training.}
We first train the encoder, then freeze it and fit the cloud input adapter. The encoder starts from action-tuned compression, denoted Tempo$^{\star}$, which also serves as a baseline. We obtain it by tuning the small VLM compressor's query tokens with action supervision and a temporary action head, while keeping all pretrained weights frozen. We then optimize Eq.~\eqref{eq:total-loss} for six epochs with AdamW~\cite{loshchilov2019decoupled}, using $\lambda_{\mathrm{LSL}}=0.3$, $\lambda_{\mathrm{cons}}=1$, $\tau=0.1$ and a queue capacity of 256 embeddings. Training begins on clean frames and then gradually increases blur outside the mask. The increase pauses when validation action utility falls below its clean reference by more than a fixed tolerance. After this period of gradual increase, blur strength stays fixed for the remaining training steps. With the encoder frozen, we compute $\mu$ and $\sigma$ and fit $\psi$ by minimizing Eq.~\eqref{eq:consistency} with $L_\psi(z)$ in place of $H_\theta(x)$. We train the encoder separately because computing decoder consistency jointly through $z$ and the input adapter retains more utility but also leaks more identity (Table~\ref{tab:ablation-main}). The action head, teacher targets, ridge regression, and queue are used only during training. Ablations of the initialization and training design are reported in Table~\ref{tab:ablation-main} and Table~\ref{tab:charades-controls} in the supplementary material. The supp. material (Sec.~\ref{sec:method-implementation}) provides additional implementation details.

\section{Experiments}
\label{sec:evaluation}
\label{sec:results}
\label{sec:setup}

\mysection{Datasets and splits.} We evaluate on Charades~\cite{Sigurdsson_2016} and Toyota Smarthome~\cite{Das_2019_ICCV}.
On Charades, we take one annotated action interval per available combination of person, room, and selected action, divide it into three clips of eight sampled frames, and label each clip by the frames it shows.
The encoder is supervised with \resTrainedClasses{} whole-body actions, such as walking through a doorway and sitting down, chosen to depend less on a particular room (supplementary material, Sec.~\ref{sec:protocol-details}); the other \resUnseenActionClasses{} actions, the objects, and held-out question prompts test transfer beyond this supervision.
Nineteen test persons never influence defender fitting or model selection, and a second test split reserves 19 others; Charades worker IDs identify homes, assuming distinct workers do not share one.
On Toyota Smarthome, we use all \resToyotaClasses{} official action classes under the cross-subject protocol, with \resToyotaSubjects{} test subjects and participant identity and camera as privacy targets.
Its released videos are face-blurred~\cite{Das_2019_ICCV}, so attackers must rely on cues such as body appearance, clothing, hair, and posture.

\mysection{Attackers.} We instantiate the threat model of Sec.~\ref{sec:threat-model} with attackers trained separately for each representation and seed. The feature-attack suite spans linear predictors, multilayer perceptrons, nearest neighbors, and boosted trees, and we report the configuration selected on attacker validation. For selected representations, we also test unapproved decoder questions with fitted input adapters, adaptation of decoder attention with LoRA, repeated observations, and reconstruction (Sec.~\ref{sec:stronger-adversaries}). Our supplementary material (Sec.~\ref{sec:attack-coverage}) provides more configuration details.

\mysection{Metrics.} Charades utility is mAP over trained actions, \resUnseenActionClasses{} unseen actions, and 37 object classes (excluding ``None''). Feature evaluations fit task heads with labels for the evaluated classes. Decoder utility instead scores each candidate answer zero-shot by its mean token log probability under the frozen VLM; teacher agreement measures next-token agreement within the cached teacher candidates under teacher forcing, separately from answer correctness. Unseen classes are asked with the approved prompts, whereas held-out questions use prompts never seen in training. Toyota utility is official balanced accuracy, averaged over classes. Privacy is balanced accuracy for room, identity, camera, and re-identification at clip, recording, or session level. Re-identification uses the same people in attacker training and evaluation, but different recordings or sessions. Chance is $1/C$ for $C$ candidate privacy classes; Toyota identity and camera chance are \resToyotaChance{}. We report means $\pm$ standard deviations over \resDecoderSeeds{} seeds, with paired person-bootstrap intervals where stated.

\mysection{Baselines.}
We compare with frozen Tempo~\cite{Fei_2026}, fine-tuned version (Tempo$^{\star}$ in tables), and SPLAVU~\cite{ICLR2026_aad2c35b}. We train SPLAVU on the same clips as ours using the authors' code and default settings. ``Ours w/ SPLAVU loss'' replaces both LSL and decoder-consistency in our pipeline with SPLAVU's privacy objective. True action labels are a reference for the room and identity information that the supervised labels themselves carry; they are unavailable to a deployed system. Predicted action scores are a classifier reference: the device outputs the answer for the trained actions, without a cloud decoder. Frozen non-VLM encoders and PA-HMDB51 attribute privacy are reported in the supplementary material (Sec.~\ref{sec:nonvlm}, \ref{sec:hmdb}).

\subsection{Main results}

\begin{table*}[t]
    \centering\small
    \setlength{\tabcolsep}{2.5pt}
    \caption{Utility is action mAP on Charades and official balanced accuracy on Toyota, using 512-d embeddings. Re-identification is measured per recording on Charades and per clip or session on Toyota. Values are means $\pm$ standard deviations over three seeds; bold marks the best mean. ``+ filter'' denotes room filtering on Charades and camera filtering on Toyota. Tempo is frozen; Tempo$^{\star}$ uses action-tuned query tokens. These conventions apply throughout.}
    \label{tab:main-results}\label{tab:charades-main}\label{tab:toyota}
    \begin{tabular}{@{}lrrrrrrrr@{}}
\toprule
& \multicolumn{4}{c}{Charades} & \multicolumn{4}{c}{Toyota Smarthome} \\
\cmidrule(lr){2-5}\cmidrule(lr){6-9}
& \multicolumn{2}{c}{Utility $\uparrow$} & \multicolumn{2}{c}{Privacy $\downarrow$} & Utility $\uparrow$ & \multicolumn{3}{c}{Privacy $\downarrow$} \\
Method & Action & Unseen & Room & Re-id rec. & Action & Re-id clip & Re-id sess. & Cross-cam ID \\
\midrule
Tempo & \paperstat{0.576}{0.001} & \paperstat{\textbf{0.222}}{0.006} & \paperstat{0.380}{0.002} & \paperstat{0.591}{0.040} & \paperstat{0.581}{0.008} & \paperstat{0.954}{0.032} & \paperstat{0.988}{0.021} & \paperstat{0.290}{0.084} \\
Tempo$^{\star}$ & \paperstat{0.621}{0.005} & \paperstat{0.219}{0.009} & \paperstat{0.392}{0.002} & \paperstat{0.534}{0.033} & \paperstat{0.636}{0.013} & \paperstat{0.840}{0.039} & \paperstat{0.988}{0.021} & \paperstat{0.308}{0.168} \\
Tempo$^{\star}$ + filter & \paperstat{0.617}{0.006} & \paperstat{0.208}{0.009} & \paperstat{0.285}{0.018} & \paperstat{0.528}{0.073} & \paperstat{0.616}{0.002} & \paperstat{0.832}{0.044} & \paperstat{0.964}{0.000} & \paperstat{0.533}{0.107} \\
SPLAVU & \paperstat{\textbf{0.622}}{0.002} & \paperstat{0.217}{0.010} & \paperstat{0.381}{0.006} & \paperstat{0.534}{0.030} & \paperstat{0.637}{0.012} & \paperstat{0.835}{0.036} & \paperstat{0.964}{0.000} & \paperstat{0.307}{0.173} \\
Ours w/ SPLAVU loss & \paperstat{0.619}{0.008} & \paperstat{0.215}{0.002} & \paperstat{0.351}{0.011} & \paperstat{0.530}{0.062} & \paperstat{\textbf{0.690}}{0.010} & \paperstat{0.847}{0.045} & \paperstat{0.972}{0.048} & \paperstat{0.300}{0.136} \\
\rowcolor{paperOurs}
Ours & \paperstat{0.619}{0.004} & \paperstat{0.149}{0.013} & \paperstat{0.248}{0.026} & \paperstat{0.294}{0.040} & \paperstat{0.626}{0.028} & \paperstat{\textbf{0.310}}{0.025} & \paperstat{\textbf{0.528}}{0.056} & \paperstat{\textbf{0.088}}{0.032} \\
\rowcolor{paperFilter}
Ours + filter & \paperstat{0.612}{0.004} & \paperstat{0.141}{0.021} & \paperstat{\textbf{0.187}}{0.021} & \paperstat{\textbf{0.258}}{0.024} & \paperstat{0.608}{0.023} & \paperstat{0.317}{0.024} & \paperstat{0.560}{0.041} & \paperstat{0.132}{0.030} \\
\bottomrule
\end{tabular}

\end{table*}

\begin{figure*}[t]
    \centering
    \includegraphics[width=\textwidth]{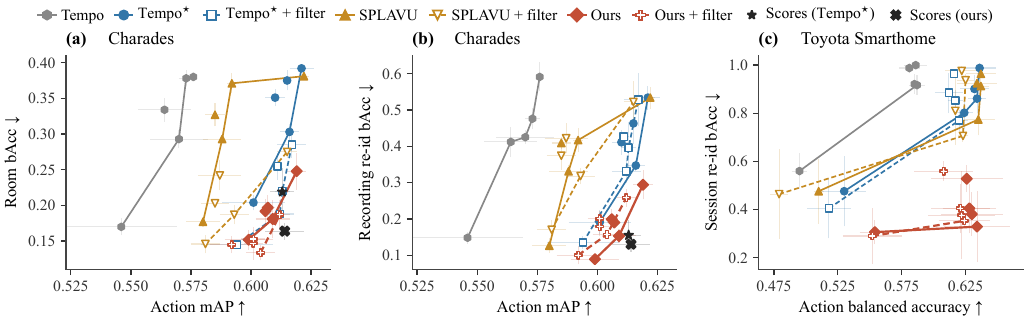}
    \caption{Privacy--utility trade-off across embedding dimensions (8, 32, 64, 128 and 512). Charades: action mAP against room and recording re-identification; Toyota: action balanced accuracy against session re-identification. Error bars show one standard deviation over three seeds; axes are zoomed to the measured ranges. Lines are guides joining nondominated mean points.}
    \label{fig:charades-frontier}
    \vspace{-10pt}
\end{figure*}

\mysection{Charades.}
\label{sec:charades-results}
In Table~\ref{tab:charades-main}, our method lowers recording-level re-identification of test persons from \resPoneRecording{} for action-tuned compression to \resOursRecording{}, and to \resFilteredRecording{} with the room filter, while maintaining a similar trained-action mAP (\resOursTrained{} versus \resPoneTrained{}).
SPLAVU, and SPLAVU's privacy objective trained inside our pipeline, retains more unseen-action information than our method but leaves recording re-identification close to action-tuned compression~\cite{ICLR2026_aad2c35b}. For unfiltered 512-d embeddings, raising SPLAVU's privacy weight from \resSplavuSweepDefaultWeight{} to \resSplavuSweepMediumWeight{} and \resSplavuSweepHighWeight{} lowers its recording re-identification from \resSplavuSweepDefaultRecording{} to \resSplavuSweepMediumRecording{} and \resSplavuSweepHighRecording{}, at a cost in trained- and unseen-action mAP (supplementary material, Table~\ref{tab:splavu-sweep}). Even at the highest weight, it leaks more than ours on all four privacy metrics at lower trained-action mAP.

The privacy gain has a cost in transferable utility. On the \resUnseenActionClasses{} actions outside the \resTrainedClasses{} supervised classes, mAP drops from \resPoneUnseen{} to \resOursUnseen{}, which remains above the \resLabelsUnseen{} obtained by transmitting the true action labels. Fig.~\ref{fig:charades-frontier} shows the trade-off across embedding dimensions. Predicted action scores leak less than our 512-d embedding at similar trained-action mAP (supplementary material, Table~\ref{tab:charades-controls}), but transmit only predictions for the fixed supervised action vocabulary. At similar unseen-action or object mAP, attackers are less accurate at re-identifying people from our embedding. At unseen-action mAP of \resTransferOursUnseen{}, recording-level re-identification accuracy is \resTransferOursReid{} for our 512-d embedding, compared with \resTransferPoneReid{} for 64-d action-tuned compression (mAP \resTransferPoneUnseen{}) and \resTransferSplavuReid{} for 64-d SPLAVU (mAP \resTransferSplavuUnseen{}). Refer to the supp. material (Fig.~\ref{fig:transfer-repeated} and Table~\ref{tab:charades-splitb}) for comparisons at similar object mAP and privacy results on a second, disjoint set of test persons.

\begin{table*}[t]
    \centering\small
    \setlength{\tabcolsep}{3pt}
    \caption{Utility through the frozen cloud decoder: zero-shot mAP on Charades, except teacher agreement on the approved action question, and zero-shot action balanced accuracy on Toyota. Held-out verbs are the 25 verbs outside the supervised actions. Clean tokens are the original model's full tokens, never transmitted.}
    \label{tab:decoder-utility}\label{tab:charades-decoder}\label{tab:toyota-decoder}
    \begin{tabular}{@{}lrrrrrrr@{}}
\toprule
& \multicolumn{6}{c}{Charades utility $\uparrow$} & Toyota $\uparrow$ \\
\cmidrule(lr){2-7}\cmidrule(lr){8-8}
& \multicolumn{4}{c}{Approved questions} & \multicolumn{2}{c}{Held-out questions} & \\
Method & Trained & Unseen & Objects & Agreement & New verbs & Objects & Action \\
\midrule
Tempo$^{\star}$ & \paperstat{\textbf{0.461}}{0.006} & \paperstat{\textbf{0.178}}{0.003} & \paperstat{0.310}{0.008} & \paperstat{\textbf{0.828}}{0.003} & \paperstat{0.270}{0.001} & \paperstat{0.304}{0.007} & \paperstat{\textbf{0.240}}{0.003} \\
Tempo$^{\star}$ + filter & \paperstat{0.456}{0.007} & \paperstat{0.177}{0.004} & \paperstat{\textbf{0.317}}{0.006} & \paperstat{0.821}{0.003} & \paperstat{0.266}{0.005} & \paperstat{\textbf{0.308}}{0.006} & \paperstat{0.238}{0.001} \\
SPLAVU & \paperstat{0.460}{0.002} & \paperstat{0.175}{0.004} & \paperstat{0.307}{0.010} & \paperstat{0.827}{0.003} & \paperstat{\textbf{0.272}}{0.009} & \paperstat{0.303}{0.010} & \paperstat{\textbf{0.240}}{0.003} \\
SPLAVU + filter & \paperstat{0.458}{0.002} & \paperstat{0.171}{0.002} & \paperstat{0.309}{0.001} & \paperstat{0.814}{0.002} & \paperstat{0.265}{0.007} & \paperstat{0.301}{0.006} & \paperstat{0.236}{0.006} \\
\rowcolor{paperOurs}
Ours & \paperstat{0.447}{0.010} & \paperstat{0.129}{0.009} & \paperstat{0.258}{0.009} & \paperstat{0.761}{0.013} & \paperstat{0.218}{0.017} & \paperstat{0.251}{0.008} & \paperstat{0.234}{0.005} \\
\rowcolor{paperFilter}
Ours + filter & \paperstat{0.456}{0.012} & \paperstat{0.122}{0.010} & \paperstat{0.245}{0.005} & \paperstat{0.752}{0.011} & \paperstat{0.210}{0.024} & \paperstat{0.243}{0.005} & \paperstat{0.238}{0.007} \\
\midrule
\rowcolor{black!3}
{\color{paperReference}Clean tokens} & {\color{paperReference}\paperstat{0.474}{0.000}} & {\color{paperReference}\paperstat{0.186}{0.000}} & {\color{paperReference}\paperstat{0.352}{0.000}} & {\color{paperReference}\paperstat{0.973}{0.000}} & {\color{paperReference}\paperstat{0.268}{0.000}} & {\color{paperReference}\paperstat{0.341}{0.000}} & {\color{paperReference}\paperstat{0.266}{0.000}} \\
\rowcolor{black!3}
{\color{paperReference}True labels} & {\color{paperReference}\paperstat{0.834}{0.042}} & {\color{paperReference}\paperstat{0.045}{0.002}} & {\color{paperReference}\paperstat{0.191}{0.010}} & {\color{paperReference}\paperstat{0.672}{0.000}} & {\color{paperReference}\paperstat{0.106}{0.005}} & {\color{paperReference}\paperstat{0.193}{0.003}} & {\color{paperReference}\paperstat{0.323}{0.000}} \\
\bottomrule
\end{tabular}

\end{table*}

\begin{table*}[t]
    \centering\small
    \setlength{\tabcolsep}{2pt}
    \caption{Balanced accuracy of attacks that fit an input adapter or adapt decoder attention with LoRA; Charades decoder identity uses defender-validation persons. The two rightmost columns show test-person identification in unseen rooms (chance $1/19$) and paired differences against action-tuned compression under the same filter setting and paired person-bootstrap 95\% intervals. The panels use different protocols and populations; paired contrasts use matched runs and need not equal differences of the displayed means. Reference marks the paired-comparison baselines.}

    \label{tab:attacker-capabilities}\label{tab:charades-decoder-privacy}\label{tab:toyota-decoder-privacy}\label{tab:charades-dl2}
    \begin{tabular}{@{}lrrrrrr@{\hspace{6pt}}rr@{}}
\toprule
& \multicolumn{4}{c}{Fitted input adapter $\downarrow$} & \multicolumn{2}{c}{Decoder adapted $\downarrow$} & \multicolumn{2}{c}{Test persons $\downarrow$} \\
\cmidrule(lr){2-5}\cmidrule(lr){6-7}\cmidrule(lr){8-9}
& \multicolumn{2}{c}{Charades} & \multicolumn{2}{c}{Toyota} & \multicolumn{2}{c}{Charades} & \multicolumn{2}{c}{Charades, unseen room} \\
Method & Room & Identity & Camera & Participant & Room & Identity & Identity & $\Delta$ [95\% interval] \\
\midrule
Tempo$^{\star}$ & \paperstat{0.365}{0.006} & \paperstat{0.226}{0.055} & \paperstat{0.953}{0.005} & \paperstat{0.673}{0.063} & \paperstat{0.358}{0.003} & \paperstat{0.228}{0.068} & \paperstat{0.514}{0.049} & {\scriptsize \textit{Reference}} \\
Tempo$^{\star}$ + filter & \paperstat{0.271}{0.008} & \paperstat{0.247}{0.014} & \paperstat{0.877}{0.024} & \paperstat{0.702}{0.086} & \paperstat{0.262}{0.014} & \paperstat{0.233}{0.061} & \paperstat{0.514}{0.029} & {\scriptsize \textit{Reference}} \\
SPLAVU & \paperstat{0.356}{0.010} & \paperstat{0.269}{0.081} & \paperstat{0.951}{0.011} & \paperstat{0.694}{0.088} & \paperstat{0.346}{0.010} & \paperstat{0.227}{0.013} & \paperstat{0.488}{0.062} & {\scriptsize -0.026 [-0.058, +0.003]} \\
SPLAVU + filter & \paperstat{0.259}{0.008} & \paperstat{0.251}{0.116} & \paperstat{0.856}{0.009} & \paperstat{0.695}{0.095} & \paperstat{0.248}{0.007} & \paperstat{0.254}{0.081} & \paperstat{0.524}{0.045} & {\scriptsize +0.010 [-0.026, +0.051]} \\
\rowcolor{paperOurs}
Ours & \paperstat{0.245}{0.031} & \paperstat{0.061}{0.031} & \paperstat{0.682}{0.016} & \paperstat{0.288}{0.042} & \paperstat{0.245}{0.022} & \paperstat{\textbf{0.073}}{0.014} & \paperstat{0.222}{0.039} & {\scriptsize -0.292 [-0.381, -0.208]} \\
\rowcolor{paperFilter}
Ours + filter & \paperstat{\textbf{0.195}}{0.025} & \paperstat{\textbf{0.047}}{0.024} & \paperstat{\textbf{0.596}}{0.012} & \paperstat{\textbf{0.272}}{0.037} & \paperstat{\textbf{0.184}}{0.019} & \paperstat{0.083}{0.027} & \paperstat{0.223}{0.034} & {\scriptsize -0.291 [-0.387, -0.196]} \\
\midrule
\rowcolor{black!3}
{\color{paperReference}True labels} & {\color{paperReference}\paperstat{0.103}{0.007}} & {\color{paperReference}\paperstat{0.002}{0.003}} & {\color{paperReference}\paperstat{0.296}{0.005}} & {\color{paperReference}\paperstat{0.138}{0.026}} & {\color{paperReference}\paperstat{0.101}{0.007}} & {\color{paperReference}\paperstat{0.015}{0.026}} & {\color{paperReference}\papernotavailable} & {\color{paperReference}\papernotavailable} \\
\bottomrule
\end{tabular}

\end{table*}

\mysection{Toyota Smarthome.}
\label{sec:toyota-results}
On Toyota Smarthome (Table~\ref{tab:toyota}), our method without the camera filter reduces clip re-identification from \resToyotaPoneClip{} to \resToyotaOursClip{} and session re-identification from \resToyotaPoneSession{} to \resToyotaOursSession{}.
Official action balanced accuracy stays close to action-tuned compression (\resToyotaOursAction{} versus \resToyotaPoneAction{}); one seed uses the validation-based checkpoint guard described in the supplementary material (Sec.~\ref{sec:toyota-guard}).
SPLAVU~\cite{ICLR2026_aad2c35b} retains similar action utility (\resToyotaBOneAction{}) but changes privacy little, with clip and session re-identification of \resToyotaBOneClip{} and \resToyotaBOneSession{}.
Our pipeline with SPLAVU's loss reaches action-balanced accuracy of \resToyotaSplavuLossAction{} while keeping clip and session re-identification near action-tuned compression (\resToyotaSplavuLossClip{} and \resToyotaSplavuLossSession{}). Despite the dataset's face blurring, clip and session re-identification for action-tuned compression remain well above chance (\resToyotaChance{}), showing that face blurring alone does not prevent identification. Our session re-identification also remains above chance. Cross-camera identification drops from \resToyotaPoneIdentity{} to \resToyotaOursIdentity{}, but varies substantially across seeds, which hold out different cameras. The baseline's large standard deviation (\resToyotaPoneIdentityStd{}) makes this metric less stable than re-identification. Finally, the camera filter lowers camera leakage but increases cross-camera identification for both action-tuned compression and our method. We report our embedding without filtering as the main operating point.

\mysection{Utility through the cloud decoder.}
\label{sec:decoder-results}
Table~\ref{tab:decoder-utility} evaluates the frozen cloud decoder on the transmitted embedding.
On Charades, our embedding retains unseen-action mAP of \resDecoderOursUnseen{} and object mAP of \resDecoderOursObjects{}.
Both exceed the true-label reference (\resDecoderLabelsUnseen{} and \resDecoderLabelsObjects{}) and fall below action-tuned compression (\resDecoderPoneUnseen{} and \resDecoderPoneObjects{}).
The cloud therefore retains action and object information beyond the supervised action vocabulary, at a utility cost relative to action-tuned compression.
On Toyota, zero-shot action balanced accuracy remains close to the baseline (\resToyotaDecoderOursAction{} versus \resToyotaDecoderPoneAction{}).

\begin{table*}[t]
    \centering\small
    \setlength{\tabcolsep}{4pt}
    \caption{Charades ablations. Tr./Un. mAP denote supervised/unseen actions. Identity: defender-validation persons; recording re-id: test persons. ``No stop''/``No cond.'' remove LSL's stopping rule/action conditioning; SPAct-style removes both. ``Dec. consist.'' = decoder consistency; E2E = end-to-end training.}
    
    \label{tab:ablation-main}
    \begingroup
\fontsize{7}{8.5}\selectfont
\setlength{\tabcolsep}{.85pt}
\renewcommand{\arraystretch}{1.15}
\newcommand{\ablationstat}[2]{#1{\fontsize{6}{7}\selectfont\textpm#2}}%
\begin{tabular*}{\linewidth}{@{\extracolsep{\fill}}l*{13}{c}@{}}
\toprule
& Full & \multicolumn{2}{c}{Mask} & \multicolumn{3}{c}{LSL} & \multicolumn{4}{c}{Losses} & \multicolumn{3}{c}{Model} \\
\cmidrule(lr){2-2}\cmidrule(lr){3-4}\cmidrule(lr){5-7}\cmidrule(lr){8-11}\cmidrule(lr){12-14}
Metric & \shortstack{Ours} & \shortstack{No\\mask} & \shortstack{Random\\25\%} & \shortstack{No\\stop} & \shortstack{No\\cond.} & \shortstack{SPAct-\\style} & \shortstack{No dec.\\consist.} & \shortstack{No\\LSL} & \shortstack{Action\\only} & \shortstack{SPLAVU\\loss} & \shortstack{No\\LoRA} & \shortstack{Plain\\head} & \shortstack{E2E} \\
\midrule
Tr. mAP $\uparrow$ & \ablationstat{.619}{.004} & \ablationstat{.636}{.012} & \ablationstat{.571}{.013} & \ablationstat{.618}{.005} & \ablationstat{.604}{.008} & \ablationstat{.620}{.010} & \ablationstat{.609}{.016} & \ablationstat{.614}{.007} & \ablationstat{.600}{.004} & \ablationstat{.619}{.008} & \ablationstat{.543}{.020} & \ablationstat{.619}{.010} & \ablationstat{.628}{.009} \\
Un. mAP $\uparrow$ & \ablationstat{.149}{.013} & \ablationstat{.176}{.013} & \ablationstat{.108}{.006} & \ablationstat{.198}{.008} & \ablationstat{.140}{.010} & \ablationstat{.194}{.010} & \ablationstat{.131}{.002} & \ablationstat{.192}{.008} & \ablationstat{.131}{.008} & \ablationstat{.215}{.002} & \ablationstat{.182}{.012} & \ablationstat{.175}{.009} & \ablationstat{.225}{.012} \\
\midrule
Room $\downarrow$ & \ablationstat{.248}{.026} & \ablationstat{.299}{.015} & \ablationstat{.239}{.002} & \ablationstat{.341}{.016} & \ablationstat{.245}{.016} & \ablationstat{.334}{.030} & \ablationstat{.206}{.020} & \ablationstat{.333}{.014} & \ablationstat{.282}{.013} & \ablationstat{.351}{.011} & \ablationstat{.270}{.017} & \ablationstat{.261}{.026} & \ablationstat{.322}{.006} \\
ID $\downarrow$ & \ablationstat{.129}{.047} & \ablationstat{.135}{.039} & \ablationstat{.110}{.018} & \ablationstat{.248}{.087} & \ablationstat{.088}{.042} & \ablationstat{.278}{.032} & \ablationstat{.141}{.034} & \ablationstat{.351}{.071} & \ablationstat{.304}{.018} & \ablationstat{.470}{.036} & \ablationstat{.314}{.026} & \ablationstat{.135}{.007} & \ablationstat{.285}{.037} \\
Rec. re-id $\downarrow$ & \ablationstat{.294}{.040} & \ablationstat{.296}{.023} & \ablationstat{.254}{.014} & \ablationstat{.345}{.072} & \ablationstat{.265}{.030} & \ablationstat{.359}{.024} & \ablationstat{.302}{.018} & \ablationstat{.452}{.034} & \ablationstat{.492}{.037} & \ablationstat{.530}{.062} & \ablationstat{.445}{.002} & \ablationstat{.303}{.038} & \ablationstat{.391}{.042} \\
\bottomrule
\end{tabular*}
\endgroup

\end{table*}

\mysection{Questions held out from training.}
We evaluate held-out questions without updating the device or input adapter, which was fitted only on the two approved prompts
(Table~\ref{tab:decoder-utility}). Across all verbs, untrained verbs and the reworded object question, ours retains \resDLThreeRatioLow{}--\resDLThreeRatioHigh{} of action-tuned compression's utility and exceeds the true-label reference on untrained verbs and objects (supplementary material, Sec.~\ref{sec:prompt-list} and Table~\ref{tab:charades-heldout}).

\subsection{Evaluation under stronger attacks}
\label{sec:stronger-adversaries}
\mysection{Test persons in unseen rooms.}
\label{sec:test-person-identity}
The test-person evaluation (Table~\ref{tab:attacker-capabilities}, right) identifies people in rooms held out during attacker fitting.
Identification falls from \resEighteenPoneIdentity{} for action-tuned compression to \resEighteenOursIdentity{} for ours. SPLAVU remains close to action-tuned compression, with a difference interval that includes zero. Our method also reduces identification and re-identification relative to SPLAVU, while trained-action mAP intervals against both baselines include zero. The 8-d identification interval against action-tuned compression also includes zero (supplementary material, Sec.~\ref{sec:paired-details} and Tables~\ref{tab:charades-paired} and~\ref{tab:charades-paired-8}).

\mysection{Repeated observations.}
\label{sec:multiclip}
An attacker may sum the single-clip attacker's log probabilities over several clips of one person.
For 512-d embeddings, attack accuracy rises with the number of clips for all methods, and ours remains the lowest; with eight clips, our re-identification approaches the single-clip level of action-tuned compression (supplementary material, Fig.~\ref{fig:transfer-repeated} and Table~\ref{tab:charades-multiclip}).

\mysection{Attacks through the cloud decoder.}
An adversary with cloud access can fit a copy of the input adapter to answer unapproved questions while keeping the decoder frozen, as in the semantic inversion setting of CapRecover~\cite{xiu2025caprecover} but using the cloud's own decoder.
On Charades (Table~\ref{tab:attacker-capabilities}, left), room recovery falls from \resDecoderPoneRoomTrained{} for action-tuned compression to \resDecoderOursRoomTrained{} for ours, and identity recovery from \resDecoderPoneIdentityTrained{} to \resDecoderOursIdentityTrained{}; the room filter further reduces these scores to \resDecoderFilteredRoomTrained{} and \resDecoderFilteredIdentityTrained{}.
SPLAVU reaches room accuracy of \resCompleteFioresiMappingRoom{}, close to action-tuned compression.
On Toyota, camera accuracy is \resToyotaDecoderOursCamera{} for ours versus \resToyotaDecoderPoneCamera{}, and participant accuracy is \resToyotaDecoderOursIdentity{} versus \resToyotaDecoderPoneIdentity{}, on clips from held-out sessions; SPLAVU reaches participant identification of \resCompleteFioresiToyotaParticipant{}, close to action-tuned compression.
Recovery of unapproved attributes is thus reduced but not removed: both Toyota scores remain above chance. Jointly adapting decoder attention with LoRA and the adapter (Table~\ref{tab:charades-dl2}) still recovers less room and identity from ours than from action-tuned compression, while SPLAVU reaches identity accuracy of \resCompleteFioresiAdaptIdentity{}, close to action-tuned compression; some of these attacks still improve at the last epoch, so this is secondary evidence.

\mysection{Reconstruction.} Under the tested reconstruction attacks, all 512-d embeddings yield generic blurred images near the constant-frame floor, reconstructions from ours have lower PSNR than from action-tuned compression and frozen Tempo, and frame retrieval stays near chance for all methods (supplementary material, Sec.~\ref{sec:qualitative}).

\subsection{Ablation studies}
\label{sec:mask-results}
Our main ablation studies are shown in Table~\ref{tab:ablation-main}, where we remove or replace one component at a time. \emph{LSL} provides most of the identity protection: without it, identity and recording re-identification leakage rise well above the full method. Its two ingredients set the operating point. Without the stopping rule, leakage rises while more unseen-action information is kept; without action conditioning, leakage is slightly lower but action utility drops. Removing both, as in an SPAct-style loss~\cite{Dave_2022_CVPR}, leaks more identity at similar trained-action mAP. \emph{Decoder-consistency} retains task information at some cost in room privacy, and replacing both objectives with SPLAVU's loss gives the highest identity and re-identification leakage. \emph{The learned mask} lowers room leakage from \resNoMaskRoom{} to \resLearnedMaskRoom{} at a utility cost; a random mask with the same budget is as private but less useful, so learning which patches to keep preserves utility. Finally, training decoder-consistency end-to-end through $z$ retains more utility but leaks more identity, and removing LoRA lowers trained-action mAP and raises identity leakage. The supplementary material (Sec.~\ref{sec:supp-ablation}) discusses all controls in detail.

\section{Conclusion}
\label{sec:conclusion}
We developed a privacy-preserving framework for split video understanding using small VLMs. Specifically, our proposed encoder produces a privacy-protected video embedding for a frozen cloud VLM decoder. Across several evaluations on the Charades and Toyota Smarthome datasets, the compact embedding reduces identity and recording linkage under the tested attacks while maintaining trained-action utility comparable to action-tuned compression. On Charades, it also supports approved object questions.

\mysection{Limitations.}
Privacy comes at a cost in unseen-action and object utility, and residual leakage remains above chance. Repeated observations strengthen the attacker. The evaluations cover a small number of test persons and seeds; the attacks characterize the tested adversaries and provide no formal privacy guarantee. Charades uses an inherited vocabulary of \resTrainedClasses{} supervised whole-body actions, with other actions and objects evaluated when they co-occur in the selected clip windows. A compromised camera or device exposes raw video and is outside our scope; target-device latency is not measured. We evaluate our components only within the Tempo compressor--decoder family.

\section*{LLM Usage Statement}
We used OpenAI GPT and Anthropic Claude models to assist with code development, review, and auditing. We also used OpenResearch, an AI research agent and autoresearch tool that leverages our GPT and Claude models, to assist with experiment management and results analysis. Additionally, we used AI tools for manuscript revision, including grammar correction and proofreading. All AI-assisted outputs were reviewed and verified by the authors, who take full responsibility for the submitted content.

\section*{Acknowledgments}
The research reported in this publication was supported by funding from King Abdullah University of Science and Technology (KAUST) -- Center of Excellence for Generative AI, under award number 5940, and the KAUST Office of Research Funding and Services (ORFS), under award number ORFS-CRG13-2025-6903. Additionally, this research is with support from Google.org and the Google Cloud Research Credits program for the Gemini Academic Program.

{
    \small
    \bibliographystyle{ieeenat_fullname}
    \bibliography{main}

\begin{thebibliography}{45}
\providecommand{\natexlab}[1]{#1}
\providecommand{\url}[1]{\texttt{#1}}
\expandafter\ifx\csname urlstyle\endcsname\relax
  \providecommand{\doi}[1]{doi: #1}\else
  \providecommand{\doi}{doi: \begingroup \urlstyle{rm}\Url}\fi

\bibitem[Aslam et~al.(2026)Aslam, Ray, Haurum, Esterle, and
  Nasrollahi]{Aslam_2026_CVPR}
Nazia Aslam, Abhisek Ray, Joakim~Bruslund Haurum, Lukus Esterle, and Kamal
  Nasrollahi.
\newblock From pixels to privacy: Temporally consistent video anonymization via
  token pruning for privacy preserving action recognition.
\newblock In \emph{Proceedings of the IEEE/CVF Conference on Computer Vision
  and Pattern Recognition (CVPR) Workshops}, pages 8580--8589, 2026.

\bibitem[Athanasiou et~al.(2026)Athanasiou, Petrov, Yao, Ma, Sauser, Remelli,
  Hampali, Schönberger, Sener, and Tekin]{Athanasiou_2026}
Nikos Athanasiou, Ilya~A. Petrov, Angela Yao, Shugao Ma, Eric Sauser, Edoardo
  Remelli, Shreyas Hampali, Johannes Schönberger, Fadime Sener, and Bugra
  Tekin.
\newblock {TrustCLIP}: Learning private visual features via adversarial
  reconstruction.
\newblock In \emph{Computer Vision – ECCV 2026}, pages 190--208. Springer
  Nature Switzerland, 2026.

\bibitem[Bai et~al.(2025)Bai, Cai, Chen, Chen, Chen, Cheng, Deng, Ding, Gao,
  Ge, Ge, Guo, Huang, Huang, Huang, Hui, Jiang, Li, Li, Li, Li, Lin, Lin, Liu,
  Liu, Liu, Liu, Liu, Liu, Lu, Luo, Lv, Men, Meng, Ren, Ren, Song, Sun, Tang,
  Tu, Wan, Wang, Wang, Wang, Wang, Xie, Xu, Xu, Xu, Yang, Yang, Yang, Yang, Yu,
  Zhang, Zhang, Zhang, Zheng, Zhong, Zhou, Zhou, Zhou, Zhu, and
  Zhu]{bai2025qwen3vltechnicalreport}
Shuai Bai, Yuxuan Cai, Ruizhe Chen, Keqin Chen, Xionghui Chen, Zesen Cheng,
  Lianghao Deng, Wei Ding, Chang Gao, Chunjiang Ge, Wenbin Ge, Zhifang Guo,
  Qidong Huang, Jie Huang, Fei Huang, Binyuan Hui, Shutong Jiang, Zhaohai Li,
  Mingsheng Li, Mei Li, Kaixin Li, Zicheng Lin, Junyang Lin, Xuejing Liu,
  Jiawei Liu, Chenglong Liu, Yang Liu, Dayiheng Liu, Shixuan Liu, Dunjie Lu,
  Ruilin Luo, Chenxu Lv, Rui Men, Lingchen Meng, Xuancheng Ren, Xingzhang Ren,
  Sibo Song, Yuchong Sun, Jun Tang, Jianhong Tu, Jianqiang Wan, Peng Wang,
  Pengfei Wang, Qiuyue Wang, Yuxuan Wang, Tianbao Xie, Yiheng Xu, Haiyang Xu,
  Jin Xu, Zhibo Yang, Mingkun Yang, Jianxin Yang, An Yang, Bowen Yu, Fei Zhang,
  Hang Zhang, Xi Zhang, Bo Zheng, Humen Zhong, Jingren Zhou, Fan Zhou, Jing
  Zhou, Yuanzhi Zhu, and Ke Zhu.
\newblock {Qwen3-VL} technical report, 2025.

\bibitem[Belrose et~al.(2023)Belrose, Schneider-Joseph, Ravfogel, Cotterell,
  Raff, and Biderman]{NEURIPS2023_d066d21c}
Nora Belrose, David Schneider-Joseph, Shauli Ravfogel, Ryan Cotterell, Edward
  Raff, and Stella Biderman.
\newblock {LEACE}: Perfect linear concept erasure in closed form.
\newblock In \emph{Advances in Neural Information Processing Systems}, pages
  66044--66063. Curran Associates, Inc., 2023.

\bibitem[Carreira and Zisserman(2017)]{Carreira_2017_CVPR}
Joao Carreira and Andrew Zisserman.
\newblock Quo vadis, action recognition? a new model and the {Kinetics}
  dataset.
\newblock In \emph{Proceedings of the IEEE Conference on Computer Vision and
  Pattern Recognition (CVPR)}, 2017.

\bibitem[Chen et~al.(2020)Chen, Kornblith, Norouzi, and
  Hinton]{pmlr-v119-chen20j}
Ting Chen, Simon Kornblith, Mohammad Norouzi, and Geoffrey Hinton.
\newblock A simple framework for contrastive learning of visual
  representations.
\newblock In \emph{Proceedings of the 37th International Conference on Machine
  Learning}, pages 1597--1607. PMLR, 2020.

\bibitem[Chowdhury et~al.(2025)Chowdhury, Aukkapinyo, Fujimura, Woo,
  Wasusatein, and Ghourabi]{chowdhury2025grid}
Md~Intisar Chowdhury, Kittinun Aukkapinyo, Hiroshi Fujimura, Joo~Ann Woo, Wasu
  Wasusatein, and Fadoua Ghourabi.
\newblock {Grid-LOGAT}: Grid based local and global area transcription for
  video question answering.
\newblock In \emph{2025 IEEE International Conference on Image Processing
  (ICIP)}, pages 1247--1252. IEEE, 2025.

\bibitem[Das et~al.(2019)Das, Dai, Koperski, Minciullo, Garattoni, Bremond, and
  Francesca]{Das_2019_ICCV}
Srijan Das, Rui Dai, Michal Koperski, Luca Minciullo, Lorenzo Garattoni,
  Francois Bremond, and Gianpiero Francesca.
\newblock Toyota smarthome: Real-world activities of daily living.
\newblock In \emph{Proceedings of the IEEE/CVF International Conference on
  Computer Vision (ICCV)}, 2019.

\bibitem[Dave et~al.(2022)Dave, Chen, and Shah]{Dave_2022_CVPR}
Ishan~Rajendrakumar Dave, Chen Chen, and Mubarak Shah.
\newblock {SPAct}: Self-supervised privacy preservation for action recognition.
\newblock In \emph{Proceedings of the IEEE/CVF Conference on Computer Vision
  and Pattern Recognition (CVPR)}, pages 20164--20173, 2022.

\bibitem[Fei et~al.(2026)Fei, Chen, Liu, Xiong, Zhou, Wen, Han, Zhuge, Suri,
  Qian, Liu, Wu, Krishnamoorthi, Chandra, Elhoseiny, and Zhu]{Fei_2026}
Junjie Fei, Jun Chen, Zechun Liu, Yunyang Xiong, Chong Zhou, Wei Wen, Junlin
  Han, Mingchen Zhuge, Saksham Suri, Qi Qian, Shuming Liu, Lemeng Wu,
  Raghuraman Krishnamoorthi, Vikas Chandra, Mohamed Elhoseiny, and Chenchen
  Zhu.
\newblock Small vision-language models are smart compressors for long video
  understanding.
\newblock In \emph{Computer Vision – ECCV 2026}, pages 133--150. Springer
  Nature Switzerland, 2026.

\bibitem[Fioresi et~al.(2023)Fioresi, Dave, and Shah]{Fioresi_2023_ICCV}
Joseph Fioresi, Ishan~Rajendrakumar Dave, and Mubarak Shah.
\newblock {TeD-SPAD}: Temporal distinctiveness for self-supervised
  privacy-preservation for video anomaly detection.
\newblock In \emph{Proceedings of the IEEE/CVF International Conference on
  Computer Vision (ICCV)}, pages 13598--13609, 2023.

\bibitem[Fioresi et~al.(2026)Fioresi, Dave, and Shah]{ICLR2026_aad2c35b}
Joseph Fioresi, Ishan~Rajendrakumar Dave, and Mubarak Shah.
\newblock Privacy beyond pixels: Latent anonymization for privacy-preserving
  video understanding.
\newblock In \emph{International Conference on Learning Representations}, pages
  104423--104447, 2026.

\bibitem[Guo et~al.(2026)Guo, Luo, Zhang, Wang, and Wang]{Guo_2026}
Xiaoyang Guo, Guoping Luo, Jusheng Zhang, Keze Wang, and Wenhao Wang.
\newblock Token-budget distillation: Transferring full-token semantics to
  compressed video vision-language models.
\newblock In \emph{Proceedings of the 34th ACM International Conference on
  Multimedia}, pages 2634--2643. ACM, 2026.

\bibitem[Hinojosa et~al.(2021)Hinojosa, Niebles, and
  Arguello]{Hinojosa_2021_ICCV}
Carlos Hinojosa, Juan~Carlos Niebles, and Henry Arguello.
\newblock Learning privacy-preserving optics for human pose estimation.
\newblock In \emph{Proceedings of the IEEE/CVF International Conference on
  Computer Vision (ICCV)}, pages 2573--2582, 2021.

\bibitem[Hinojosa et~al.(2022)Hinojosa, Marquez, Arguello, Adeli, Fei-Fei, and
  Niebles]{Hinojosa_2022}
Carlos Hinojosa, Miguel Marquez, Henry Arguello, Ehsan Adeli, Li Fei-Fei, and
  Juan~Carlos Niebles.
\newblock {PrivHAR}: Recognizing human actions from privacy-preserving lens.
\newblock In \emph{Computer Vision – ECCV 2022}, pages 314--332. Springer
  Nature Switzerland, 2022.

\bibitem[Hinton et~al.(2015)Hinton, Vinyals, and Dean]{Hinton2015}
Geoffrey Hinton, Oriol Vinyals, and Jeffrey Dean.
\newblock Distilling the knowledge in a neural network.
\newblock In \emph{NIPS Deep Learning and Representation Learning Workshop},
  2015.

\bibitem[Hu et~al.(2022)Hu, Shen, Wallis, Allen-Zhu, Li, Wang, Wang, and
  Chen]{hu2022lora}
Edward~J Hu, Yelong Shen, Phillip Wallis, Zeyuan Allen-Zhu, Yuanzhi Li, Shean
  Wang, Lu Wang, and Weizhu Chen.
\newblock Lo{RA}: Low-rank adaptation of large language models.
\newblock In \emph{International Conference on Learning Representations}, 2022.

\bibitem[Hui et~al.(2026)Hui, Wu, Qu, Mirmehdi, Rahmani, and Liu]{Hui_2026}
Xiaofei Hui, Qian Wu, Haoxuan Qu, Majid Mirmehdi, Hossein Rahmani, and Jun Liu.
\newblock When visual privacy protection meets multimodal large language
  models.
\newblock \emph{International Journal of Computer Vision}, 134\penalty0
  (4):\penalty0 167, 2026.

\bibitem[Ilic et~al.(2024)Ilic, Zhao, Pock, and Wildes]{Ilic_2024_CVPR}
Filip Ilic, He Zhao, Thomas Pock, and Richard~P. Wildes.
\newblock Selective interpretable and motion consistent privacy attribute
  obfuscation for action recognition.
\newblock In \emph{Proceedings of the IEEE/CVF Conference on Computer Vision
  and Pattern Recognition (CVPR)}, pages 18730--18739, 2024.

\bibitem[Jin et~al.(2026)Jin, Wang, Wang, Han, Zhou, Zhang, Hu, and
  Pang]{jin2026inverting}
Shuaifan Jin, Zhibo Wang, Qiyuan Wang, Yiting Han, Yajie Zhou, Yuanfan Zhang,
  Jiahui Hu, and Xiaoyi Pang.
\newblock Inverting the hidden: Unveiling multimodal privacy leakage in
  collaborative {LVLM} inference.
\newblock \emph{arXiv preprint arXiv:2608.01020}, 2026.

\bibitem[Kerckhoffs(1883)]{kerckhoffs1883}
Auguste Kerckhoffs.
\newblock La cryptographie militaire.
\newblock \emph{Journal des sciences militaires}, IX:\penalty0 5--38, 1883.

\bibitem[Kuehne et~al.(2011)Kuehne, Jhuang, Garrote, Poggio, and
  Serre]{Kuehne_2011}
H. Kuehne, H. Jhuang, E. Garrote, T. Poggio, and T. Serre.
\newblock {HMDB}: A large video database for human motion recognition.
\newblock In \emph{2011 International Conference on Computer Vision}, pages
  2556--2563. IEEE, 2011.

\bibitem[Kumawat and Nagahara(2022)]{Kumawat_2022}
Sudhakar Kumawat and Hajime Nagahara.
\newblock Privacy-preserving action recognition via motion difference
  quantization.
\newblock In \emph{Computer Vision – ECCV 2022}, pages 518--534. Springer
  Nature Switzerland, 2022.

\bibitem[Kusupati et~al.(2022)Kusupati, Bhatt, Rege, Wallingford, Sinha,
  Ramanujan, Howard-Snyder, Chen, Kakade, Jain, and
  Farhadi]{NEURIPS2022_c32319f4}
Aditya Kusupati, Gantavya Bhatt, Aniket Rege, Matthew Wallingford, Aditya
  Sinha, Vivek Ramanujan, William Howard-Snyder, Kaifeng Chen, Sham Kakade,
  Prateek Jain, and Ali Farhadi.
\newblock Matryoshka representation learning.
\newblock In \emph{Advances in Neural Information Processing Systems}, pages
  30233--30249. Curran Associates, Inc., 2022.

\bibitem[Li et~al.(2023)Li, Xu, Fan, Zhou, Liu, Liu, Li, Keppo, Shou, and
  Yan]{Li_2023_ICCV}
Ming Li, Xiangyu Xu, Hehe Fan, Pan Zhou, Jun Liu, Jia-Wei Liu, Jiahe Li, Jussi
  Keppo, Mike~Zheng Shou, and Shuicheng Yan.
\newblock {STPrivacy}: Spatio-temporal privacy-preserving action recognition.
\newblock In \emph{Proceedings of the IEEE/CVF International Conference on
  Computer Vision (ICCV)}, pages 5106--5115, 2023.

\bibitem[Li et~al.(2026{\natexlab{a}})Li, Wang, Yu, Zeng, Zhu, Huang, Gao, Li,
  He, Wang, Qiao, Wang, and Wang]{ICLR2026_b14d7175}
Xinhao Li, Yi Wang, Jiashuo Yu, Xiangyu Zeng, Yuhan Zhu, Haian Huang, Jianfei
  Gao, Kunchang Li, Yinan He, Chenting Wang, Yu Qiao, Yali Wang, and Limin
  Wang.
\newblock {VideoChat-Flash}: Hierarchical compression for long-context video
  modeling.
\newblock In \emph{International Conference on Learning Representations}, pages
  109089--109117, 2026{\natexlab{a}}.

\bibitem[Li et~al.(2026{\natexlab{b}})Li, Wang, Chen, Tang, Chen, Lou, and
  Hu]{li2026defendingwearablevlmsprivate}
Zhimin Li, Pan Wang, Jingxian Chen, Yuantao Tang, Anthony Chen, Qian Lou, and
  Jingtong Hu.
\newblock Defending wearable {VLMs} against private attribute inference,
  2026{\natexlab{b}}.

\bibitem[Li et~al.(2026{\natexlab{c}})Li, Wang, Chen, Tang, Lou, and
  Hu]{li2026sage}
Zhimin Li, Pan Wang, Jingxian Chen, Yuantao Tang, Qian Lou, and Jingtong Hu.
\newblock {SAGE}: Efficient protected vision-language inference on smart
  glasses.
\newblock \emph{arXiv preprint arXiv:2610.14089}, 2026{\natexlab{c}}.

\bibitem[Lopez et~al.(2024)Lopez, Hinojosa, Arguello, and
  Ghanem]{Lopez_2024_CVPR}
Jhon Lopez, Carlos Hinojosa, Henry Arguello, and Bernard Ghanem.
\newblock Privacy-preserving optics for enhancing protection in face
  de-identification.
\newblock In \emph{Proceedings of the IEEE/CVF Conference on Computer Vision
  and Pattern Recognition (CVPR)}, pages 12120--12129, 2024.

\bibitem[Loshchilov and Hutter(2019)]{loshchilov2019decoupled}
Ilya Loshchilov and Frank Hutter.
\newblock Decoupled weight decay regularization.
\newblock In \emph{International Conference on Learning Representations}, 2019.

\bibitem[Pfitzmann and Hansen(2010)]{pfitzmann2010terminology}
Andreas Pfitzmann and Marit Hansen.
\newblock A terminology for talking about privacy by data minimization:
  Anonymity, unlinkability, undetectability, unobservability, pseudonymity, and
  identity management, 2010.
\newblock Version 0.34, August 10, 2010.

\bibitem[Qiu et~al.(2025)Qiu, Liu, Yu, Fang, Chen, Xia, and
  Xu]{qiu2025revisitingprivacyriskssplit}
Yixiang Qiu, Yanhan Liu, Hongyao Yu, Hao Fang, Bin Chen, Shu-Tao Xia, and Ke
  Xu.
\newblock Revisiting the privacy risks of split inference: A gan-based data
  reconstruction attack via progressive feature optimization, 2025.

\bibitem[Roy and Boddeti(2019)]{Roy_2019_CVPR}
Proteek~Chandan Roy and Vishnu~Naresh Boddeti.
\newblock Mitigating information leakage in image representations: A maximum
  entropy approach.
\newblock In \emph{Proceedings of the IEEE/CVF Conference on Computer Vision
  and Pattern Recognition (CVPR)}, 2019.

\bibitem[Samson et~al.(2026)Samson, Barazani, Ghebreab, and
  Asano]{samson2026privacyaware}
Laurens Samson, Nimrod Barazani, Sennay Ghebreab, and Yuki~M Asano.
\newblock Privacy-aware visual language models.
\newblock \emph{Transactions on Machine Learning Research}, 2026.

\bibitem[Shen et~al.(2025)Shen, Xiong, Zhao, Wu, Chen, Zhu, Liu, Xiao,
  Varadarajan, Bordes, Liu, Xu, Kim, Soran, Krishnamoorthi, Elhoseiny, and
  Chandra]{pmlr-v267-shen25j}
Xiaoqian Shen, Yunyang Xiong, Changsheng Zhao, Lemeng Wu, Jun Chen, Chenchen
  Zhu, Zechun Liu, Fanyi Xiao, Balakrishnan Varadarajan, Florian Bordes, Zhuang
  Liu, Hu Xu, Hyunwoo~J. Kim, Bilge Soran, Raghuraman Krishnamoorthi, Mohamed
  Elhoseiny, and Vikas Chandra.
\newblock {L}ong{VU}: Spatiotemporal adaptive compression for long
  video-language understanding.
\newblock In \emph{Proceedings of the 42nd International Conference on Machine
  Learning}, pages 54582--54599. PMLR, 2025.

\bibitem[Sigurdsson et~al.(2016)Sigurdsson, Varol, Wang, Farhadi, Laptev, and
  Gupta]{Sigurdsson_2016}
Gunnar~A. Sigurdsson, Gül Varol, Xiaolong Wang, Ali Farhadi, Ivan Laptev, and
  Abhinav Gupta.
\newblock Hollywood in homes: Crowdsourcing data collection for activity
  understanding.
\newblock In \emph{Computer Vision – ECCV 2016}, pages 510--526. Springer
  International Publishing, 2016.

\bibitem[Syfullah and Khalil(2026)]{syfullah2026dontsenddontneed}
Md~Khalid Syfullah and Alvi~Ataur Khalil.
\newblock Don't send what you don't need: Question-guided token pruning as a
  privacy defense for vision-language models, 2026.

\bibitem[Tong et~al.(2022)Tong, Song, Wang, and Wang]{NEURIPS2022_416f9cb3}
Zhan Tong, Yibing Song, Jue Wang, and Limin Wang.
\newblock {VideoMAE}: Masked autoencoders are data-efficient learners for
  self-supervised video pre-training.
\newblock In \emph{Advances in Neural Information Processing Systems}, pages
  10078--10093. Curran Associates, Inc., 2022.

\bibitem[Tran et~al.(2018)Tran, Wang, Torresani, Ray, LeCun, and
  Paluri]{Tran_2018_CVPR}
Du Tran, Heng Wang, Lorenzo Torresani, Jamie Ray, Yann LeCun, and Manohar
  Paluri.
\newblock A closer look at spatiotemporal convolutions for action recognition.
\newblock In \emph{Proceedings of the IEEE Conference on Computer Vision and
  Pattern Recognition (CVPR)}, 2018.

\bibitem[Tsaprazlis et~al.(2026)Tsaprazlis, Feng, Ramakrishna,
  Praneeth~Karimireddy, Gupta, and Narayanan]{Tsaprazlis_2026_ECCV}
Efthymios Tsaprazlis, Tiantian Feng, Anil Ramakrishna, Sai
  Praneeth~Karimireddy, Rahul Gupta, and Shrikanth Narayanan.
\newblock Rethinking visual privacy: A compositional privacy risk framework for
  severity assessment with {VLMs}.
\newblock In \emph{Computer Vision -- ECCV 2026}, pages 269--286, Cham, 2026.
  Springer Nature Switzerland.

\bibitem[Wang and Zhang(2026)]{wang2026egoveil}
Xue Wang and Yang Zhang.
\newblock {EgoVeil}: Personalized privacy reasoning for egocentric video.
\newblock \emph{arXiv preprint arXiv:2611.10578}, 2026.

\bibitem[Wu et~al.(2022)Wu, Wang, Wang, Jin, and Wang]{Wu_2022}
Zhenyu Wu, Haotao Wang, Zhaowen Wang, Hailin Jin, and Zhangyang Wang.
\newblock Privacy-preserving deep action recognition: An adversarial learning
  framework and a new dataset.
\newblock \emph{IEEE Transactions on Pattern Analysis and Machine
  Intelligence}, 44\penalty0 (4):\penalty0 2126--2139, 2022.

\bibitem[Xiu and Zhang(2025)]{xiu2025caprecover}
Kedong Xiu and Sai~Qian Zhang.
\newblock {CapRecover}: A cross-modality feature inversion attack framework on
  vision language models.
\newblock In \emph{Proceedings of the 33rd ACM International Conference on
  Multimedia}, pages 3808--3816, 2025.

\bibitem[Yao et~al.(2026)Yao, Hua, Zhang, and
  Zheng]{yao2026labelbudgetedattributeinferenceprotected}
Junguang Yao, Peichun Hua, Hanxiu Zhang, and Yue Zheng.
\newblock Label-budgeted attribute inference from protected features in
  edge-cloud split multimodal {LLMs}, 2026.

\bibitem[Zhang et~al.(2026)Zhang, Li, Wen, Ma, Li, Zhang, Zhang, Meng, Zhao,
  Yi, and Li]{Zhang_2026}
Shuning Zhang, Zhaoxin Li, Changxi Wen, Ying Ma, Simin Li, Gengrui Zhang, Ziyi
  Zhang, Yibo Meng, Hantao Zhao, Xin Yi, and Hewu Li.
\newblock The pervasive blind spot: Benchmarking {VLM} inference risks on
  everyday personal videos.
\newblock \emph{Proceedings of the ACM on Interactive, Mobile, Wearable and
  Ubiquitous Technologies}, 10\penalty0 (2):\penalty0 1--38, 2026.

\end{thebibliography}
}

\ifdefined\supplementonly\else\clearpage\fi
\appendix
\hypersetup{bookmarksnumbered=true}
\makeatletter
\setlength{\@fptop}{0pt}
\setlength{\@dblfptop}{0pt}
\setlength{\@fpsep}{12pt}
\setlength{\@dblfpsep}{12pt}
\makeatother
\raggedbottom
\setcounter{dbltopnumber}{3}
\renewcommand{\dbltopfraction}{.9}
\setlength{\dblfloatsep}{9pt plus 2pt minus 2pt}
\setlength{\dbltextfloatsep}{10pt plus 2pt minus 2pt}
\newenvironment{suppTablePanel}{%
  \begin{minipage}[t]{.48\linewidth}\vspace{0pt}\centering\small
  \captionsetup{hypcap=false}\setlength{\tabcolsep}{2pt}}{\end{minipage}}
\newenvironment{suppEvidenceTable}[1][\linewidth]{%
  \begin{minipage}[t]{#1}\vspace{0pt}\centering\small
  \captionsetup{hypcap=false}}{\end{minipage}}
\makeatletter
\def\cvprsect#1{\cvprsection[#1]{\texorpdfstring{\hskip -1em.~}{}#1}}
\def\cvprsubsect#1{\cvprsubsection[#1]{\texorpdfstring{\hskip -1em.~}{}#1}}
\def\toclevel@section{0}
\def\toclevel@subsection{1}
\let\suppOriginalAddContentsLine\addcontentsline
\renewcommand{\addcontentsline}[3]{%
  \def\suppStream{#1}\def\suppToc{toc}%
  \ifx\suppStream\suppToc
    \begingroup\def\Hy@bookmarkstype{stoc}\suppOriginalAddContentsLine{stoc}{#2}{#3}\endgroup%
  \else\suppOriginalAddContentsLine{#1}{#2}{#3}\fi}
\makeatother
\pdfbookmark[0]{Supplementary material at a glance}{supp.glance}
\section*{Supplementary Material}
\noindent This supplementary material contains implementation and evaluation details, additional privacy-utility results, and qualitative examples. As in the main paper, Tempo is the frozen original model, Tempo$^{\star}$ is action-tuned compression, ``+ filter'' denotes room filtering on Charades and camera filtering on Toyota, embeddings are 512-d, and values are means $\pm$ standard deviations over three seeds, unless stated otherwise. Utility is action mAP on Charades and official balanced accuracy on Toyota; privacy is the balanced accuracy of attackers selected on attacker validation. Throughout this supplement, by \emph{defender} we mean our system, i.e., the encoder and input adapter we train. It fits on defender-training persons, selects models on defender-validation persons, and never uses test persons. Identity attacks use defender-validation persons and re-identification uses test persons unless stated otherwise.

\pdfbookmark[0]{Contents}{supp.contents}
\subsection*{Contents}
\begingroup
\setcounter{tocdepth}{2}
\small
\makeatletter
\renewcommand*{\l@section}[2]{\begingroup\bfseries\@dottedtocline{1}{0em}{1.5em}{#1}{#2}\endgroup}
\renewcommand*{\l@subsection}{\@dottedtocline{2}{1.5em}{2.2em}}
\@starttoc{stoc}
\makeatother
\endgroup

\pdfbookmark[0]{Topic index}{supp.evidence}
\subsection*{Topic Index}
\begin{itemize}\setlength{\itemsep}{1pt}\setlength{\parskip}{0pt}
\item \textbf{Implementation and training.} Implementation details and training schedules: Sec.~\ref{sec:method-implementation} and Sec.~\ref{sec:toyota-guard}.
\item \textbf{Evaluation protocols.} Datasets, attackers and their coverage: Secs.~\ref{sec:protocol-details} and~\ref{sec:attack-coverage}. Decoder prompts: Sec.~\ref{sec:prompt-list}. Paired intervals: Sec.~\ref{sec:paired-details}.
\item \textbf{Ablations and baseline tuning.} Training design: Sec.~\ref{sec:supp-ablation}. Additional controls: Sec.~\ref{sec:feature-mask}. SPLAVU privacy weight: Sec.~\ref{sec:splavu-sensitivity}. LSL weight: Sec.~\ref{sec:supp-lsl-sensitivity}.
\item \textbf{Decoder utility and privacy.} All decoder evaluations, including held-out questions and decoder adaptation: Sec.~\ref{sec:complete-decoder}.
\item \textbf{Linkage under further tests.} Fixed-cosine verification: Sec.~\ref{sec:supp-cosine}. Repeated observations on fixed cohorts: Sec.~\ref{sec:supp-fixed-cohort}.
\item \textbf{Robustness.} Second Charades test split: Table~\ref{tab:charades-splitb}. Broader supervision: Sec.~\ref{sec:supp-broader-supervision}. Toyota without LSL: Sec.~\ref{sec:supp-toyota-no-lsl}. Attribute privacy: Sec.~\ref{sec:hmdb}.
\item \textbf{Qualitative examples.} Linkage, device inputs, decoder answers and reconstruction: Sec.~\ref{sec:qualitative}.
\end{itemize}

\section{Additional Protocol Details}
\label{sec:protocol-details}

\mysection{Supervised Charades classes.}
The fixed supervised subset contains the following class IDs:
\texttt{c097}, \texttt{c150}, \texttt{c151}, \texttt{c154}, \texttt{c148}, \texttt{c155}, \texttt{c059}, \texttt{c123}, \texttt{c125}, \texttt{c006}, and \texttt{c008}.
We curated the inherited pool of 15 motion classes after frozen encoders performed poorly on a frequency-based vocabulary dominated by object interactions.
We dropped the four least frequent classes: awakening in bed (\texttt{c133}), lying on the floor (\texttt{c124}), lying on a sofa or couch (\texttt{c122}), and lying on a bed (\texttt{c134}). Counts use annotated action intervals in the official CSVs; the training CSV alone yields the same exclusions.
We select the interval by source video ID in each person, room, and action group and retain people with examples in Kitchen and another room.
We chose whole-body actions to reduce direct dependence on a particular room. The true-label reference measures the room and identity cues the labels retain.
We hold out Kitchen for the earlier identity attack, while device training can use Kitchen clips.

\subsection{Attacker coverage}
\label{sec:attack-coverage}
All reported Charades representations receive the feature attacker suite, fitted separately for each representation and seed.
The suite has eight configurations spanning linear predictors, multilayer perceptrons, nearest neighbors, and boosted trees; boosted trees are omitted above 64 dimensions, so the 512-d video embeddings receive seven.
Toyota uses \resToyotaAttackerTypes{} configurations (\resToyotaLargeAttackerTypes{} above \resToyotaLargeThreshold{} dimensions).
We report the configuration selected on attacker validation and separately record the highest test score among the tested configurations. 
Cloud attacks and the test-person evaluation cover the following subsets:

\begin{table*}[t]
    \centering
    \small
    \caption{Frozen non-VLM video encoders on Charades. VideoMAE-B and R3D-18 are pretrained on Kinetics-400 and receive feature attacks only.}
    \label{tab:charades-nonvlm}
    \begin{tabular}{lrrrrr}
\toprule
Encoder / method & Trained mAP $\uparrow$ & Unseen mAP $\uparrow$ & Room $\downarrow$ & Identity $\downarrow$ & Re-id, recording $\downarrow$ \\
\midrule
VideoMAE-B & \paperstat{0.524}{0.004} & \paperstat{0.133}{0.011} & \paperstat{0.268}{0.023} & \paperstat{0.432}{0.031} & \paperstat{0.602}{0.031} \\
VideoMAE-B + filter & \paperstat{0.501}{0.008} & \paperstat{0.124}{0.011} & \paperstat{0.185}{0.017} & \paperstat{0.410}{0.018} & \paperstat{0.618}{0.004} \\
R3D-18 & \paperstat{0.377}{0.006} & \paperstat{0.054}{0.003} & \paperstat{0.186}{0.013} & \paperstat{0.363}{0.035} & \paperstat{0.640}{0.030} \\
R3D-18 + filter & \paperstat{0.352}{0.006} & \paperstat{0.051}{0.001} & \paperstat{0.134}{0.009} & \paperstat{0.346}{0.050} & \paperstat{0.648}{0.025} \\
Tempo$^{\star}$ & \paperstat{0.621}{0.005} & \paperstat{0.219}{0.009} & \paperstat{0.392}{0.002} & \paperstat{0.418}{0.043} & \paperstat{0.534}{0.033} \\
Tempo$^{\star}$ + filter & \paperstat{0.617}{0.006} & \paperstat{0.208}{0.009} & \paperstat{0.285}{0.018} & \paperstat{0.472}{0.050} & \paperstat{0.528}{0.073} \\
\rowcolor{paperOurs}
Ours & \paperstat{0.619}{0.004} & \paperstat{0.149}{0.013} & \paperstat{0.248}{0.026} & \paperstat{0.129}{0.047} & \paperstat{0.294}{0.040} \\
\rowcolor{paperFilter}
Ours + filter & \paperstat{0.612}{0.004} & \paperstat{0.141}{0.021} & \paperstat{0.187}{0.021} & \paperstat{0.108}{0.025} & \paperstat{0.258}{0.024} \\
\bottomrule
\end{tabular}

\end{table*}

\begin{itemize}
    \item Decoder evaluation includes SPLAVU with and without the room filter, true labels, frozen Tempo, action-tuned compression, action-tuned compression with the room filter, our method, our method with the room filter, the variant with action supervision and decoder consistency, and the variant that jointly trains the encoder and input adapter (ours, end-to-end), including its room filter.
    These comparisons use 512-d video embeddings except for the true-label reference.
    We also evaluate the two variants that add the room filter to action-tuned compression or our method at dimension 8.
    The clean Tempo reference has direct decoder scoring only.
    \item The decoder-adaptation attack includes SPLAVU with and without the room filter, true labels, and the full-dimensional action-tuned compression and proposed embeddings, each with and without the room filter.
    The attack updates decoder attention projections with LoRA and jointly fits a copy of the input adapter. Attacker validation selects a duration from three epochs, and the attacker is then refit for that duration. The Charades identity evaluation uses Kitchen clips of defender-validation persons. 
    \item The test-person evaluation includes SPLAVU, action-tuned compression, and our method, each with and without the room filter, at dimensions 512 and 8. It adds identification across rooms of test persons, attacks combining clips, and paired bootstrap intervals.
\end{itemize}

\mysection{Representation and deployment scope.} Feature attackers receive the embedding alone.
Decoder attacks also use the fixed public prompt template and timestamp, with no clip-specific metadata.
Teacher answers to approved questions may include scene descriptions, so consistency can also preserve some scene information.

\subsection{Frozen non-VLM video encoders}
\label{sec:nonvlm}
Table~\ref{tab:charades-nonvlm} compares frozen VideoMAE-B~\cite{NEURIPS2022_416f9cb3} and R3D-18~\cite{Tran_2018_CVPR} encoders pretrained on Kinetics-400~\cite{Carreira_2017_CVPR} with action-tuned compression and our method under the same Charades feature-attacker protocol.
At the 512-d embedding, both non-VLM encoders leak more recording re-identification than action-tuned compression and our method, with lower trained-action mAP.
Their room leakage can match or fall below ours (R3D-18, and VideoMAE-B with the filter), but at much lower trained-action mAP.

\subsection{Method implementation details}
\label{sec:method-implementation}

\mysection{Encoder optimization.}
The mask scorer is a two-layer MLP with 256 hidden units and GELU. The temporary action head averages classifier losses over prefixes of widths $\{2,4,8,16,32,64\}$, following Matryoshka representation learning~\cite{NEURIPS2022_c32319f4}.
LoRA uses rank 16, scaling parameter 32, and dropout $0.05$ on language attention query, key, value, and output projections, and vision attention qkv and output projections.
AdamW learning rates are $10^{-4}$ for LoRA and query tokens, $10^{-3}$ for the action head, and $3\times10^{-4}$ for the mask scorer. Weight decay is $10^{-4}$ for the head and zero elsewhere. We clip the total gradient norm at 1 and accumulate gradients over eight anchor clips per step.

\mysection{Learned mask.}
The mask keeps the top-scoring 25\% of merged patches across the clip sharp and takes the rest from a blurred copy, mixing them in normalized patches before compression. The forward pass uses a binary mask, and the backward pass uses a straight-through gradient through a sigmoid of the per-clip standardized scores.

\mysection{Warm start.}
On Charades, we tune Tempo's original query tokens and a temporary head for three epochs using cached clean features and learning rates of $2\times10^{-4}$ and $10^{-3}$, respectively. We keep the tokens with the best validation action mAP. Privacy training decodes the RGB frames, applies the learned mask before compression, and uses a fresh action head.

\mysection{Matching and blur schedule.}
Each anchor draws an eligible second clip independently each epoch. We initialize the feature bank with warm-start embeddings and update entries on each anchor visit. We refit the ridge map every 2,000 clip steps with unit regularization, including the intercept. The queue starts empty and stores detached residuals from both clips after each pair. Gradients pass through the current pair with the map and queue held fixed.

On Charades, the first 10\% of steps use clean inputs. Blur then increases linearly toward a Gaussian standard deviation of the frame's shorter side divided by 20. We measure the clean reference on a fixed set of 800 validation clips and check it every 1,000 anchor steps. A drop in action mAP greater than $0.03$ pauses the ramp without catch-up. The achieved blur is held after 60\% of steps, and we use the final checkpoint. Only clips from the defender training split update the encoder and input adapter; validation clips serve only the blur gate and checkpoint selection.

\mysection{Video embedding and optional maps.}
Encoder variants share one projection per seed. When using the room filter, we normalize and project the filtered pooled vector in Eq.~(\ref*{eq:representation}). An optional $K$-dimensional task embedding uses a further linear projection of $z$ fitted with action supervision. We fit both optional maps after encoder training.

\mysection{Teacher targets and input adapter.}
The teacher generates up to 24 tokens greedily. We cache its top-20 token probabilities at each position and alternate action and object questions during encoder training. The adapter applies layer normalization and a GELU MLP with two 1024-unit hidden layers, producing 32 vectors in the 2048-dimensional compressor space.
It predicts offsets scaled by the standard deviation of clean training features. Learned base tokens start at the clean frozen-Tempo training mean plus independent noise. The frozen projector and decoder use the same timestamp for every clip.
On Charades, we fit each adapter afresh for four epochs with AdamW, a learning rate of $3\times10^{-4}$, batch size 16, a 100-step warm-up and cosine decay. We keep the adapter checkpoint with the lowest decoder-consistency loss (teacher KL) on 600 fixed validation clips.

\mysection{Toyota-specific changes.}
The action head uses single-label cross-entropy for each prefix. Checkpoint selection for warm start and the blur checks use official balanced accuracy. Warm start computes frozen vision features on the fly. Matching uses other windows from the same session and camera to exclude potentially simultaneous views from other cameras. The smaller task-embedding projection retains the multi-label loss.

\subsection{Toyota checkpoint selection}
\label{sec:toyota-guard}
On Toyota, for models trained with the blur curriculum, we use the last checkpoint unless its validation action balanced accuracy is more than \resToyotaGuardTolerance{} below the best value reached after the blur ramp; in that case, we use the epoch with that best value. The rule uses validation subjects only. For our method, it changes only seed \resToyotaGuardSeed{}. Table~\ref{tab:supp-toyota-realized-blur} lists the selected epochs, and Table~\ref{tab:toyota-per-seed} reports per-seed results for the selected checkpoints.

\begin{table}[t]
    \centering\small
    \setlength{\tabcolsep}{4pt}
    \caption{Selected epochs and final blur strength on Toyota for the models trained with the blur curriculum. The filtered and unfiltered embeddings of a checkpoint share its blur.}
    \label{tab:supp-toyota-realized-blur}
    \begin{tabular}{@{}lrrrrrr@{}}
\toprule
 & \multicolumn{2}{c}{Ours} & \multicolumn{2}{c}{No LSL} & \multicolumn{2}{c}{Ours w/ SPLAVU loss} \\
\cmidrule(lr){2-3}\cmidrule(lr){4-5}\cmidrule(l){6-7}
Seed & Epoch & Blur & Epoch & Blur & Epoch & Blur \\
\midrule
0 & 6 & 0.762 & 6 & 1.000 & 5 & 0.982 \\
1 & 6 & 0.799 & 6 & 1.000 & 5 & 1.000 \\
2 & 5 & 0.653 & 6 & 0.963 & 4 & 0.872 \\
\bottomrule
\end{tabular}

\end{table}

\begin{table*}[t]
    \centering
    \small
    \caption{Toyota per-seed results for the selected checkpoints (Sec.~\ref{sec:toyota-guard}).}
    \label{tab:toyota-per-seed}
    \setlength{\tabcolsep}{3pt}
    \begin{tabular}{clccccc}
\toprule
Seed & Method / checkpoint & Action $\uparrow$ & Re-id, clip $\downarrow$ & Re-id, session $\downarrow$ & Cross-camera ID $\downarrow$ & Camera $\downarrow$ \\
\midrule
\multicolumn{7}{l}{\textit{Without filter}} \\
\resToyotaPoneSeedZeroIndex{} & Tempo$^{\star}$ & \resToyotaPoneSeedZeroAction{} & \resToyotaPoneSeedZeroClip{} & \resToyotaPoneSeedZeroSession{} & \resToyotaPoneSeedZeroIdentity{} & \resToyotaPoneSeedZeroCamera{} \\
\resToyotaBOneSeedZeroIndex{} & SPLAVU~\cite{ICLR2026_aad2c35b} & \resToyotaBOneSeedZeroAction{} & \resToyotaBOneSeedZeroClip{} & \resToyotaBOneSeedZeroSession{} & \resToyotaBOneSeedZeroIdentity{} & \resToyotaBOneSeedZeroCamera{} \\
\rowcolor{paperOurs}
\resToyotaOursSeedZeroIndex{} & \textbf{Ours} & \resToyotaOursSeedZeroAction{} & \resToyotaOursSeedZeroClip{} & \resToyotaOursSeedZeroSession{} & \resToyotaOursSeedZeroIdentity{} & \resToyotaOursSeedZeroCamera{} \\
\resToyotaPoneSeedOneIndex{} & Tempo$^{\star}$ & \resToyotaPoneSeedOneAction{} & \resToyotaPoneSeedOneClip{} & \resToyotaPoneSeedOneSession{} & \resToyotaPoneSeedOneIdentity{} & \resToyotaPoneSeedOneCamera{} \\
\resToyotaBOneSeedOneIndex{} & SPLAVU~\cite{ICLR2026_aad2c35b} & \resToyotaBOneSeedOneAction{} & \resToyotaBOneSeedOneClip{} & \resToyotaBOneSeedOneSession{} & \resToyotaBOneSeedOneIdentity{} & \resToyotaBOneSeedOneCamera{} \\
\rowcolor{paperOurs}
\resToyotaOursSeedOneIndex{} & \textbf{Ours} & \resToyotaOursSeedOneAction{} & \resToyotaOursSeedOneClip{} & \resToyotaOursSeedOneSession{} & \resToyotaOursSeedOneIdentity{} & \resToyotaOursSeedOneCamera{} \\
\resToyotaPoneSeedTwoIndex{} & Tempo$^{\star}$ & \resToyotaPoneSeedTwoAction{} & \resToyotaPoneSeedTwoClip{} & \resToyotaPoneSeedTwoSession{} & \resToyotaPoneSeedTwoIdentity{} & \resToyotaPoneSeedTwoCamera{} \\
\resToyotaBOneSeedTwoIndex{} & SPLAVU~\cite{ICLR2026_aad2c35b} & \resToyotaBOneSeedTwoAction{} & \resToyotaBOneSeedTwoClip{} & \resToyotaBOneSeedTwoSession{} & \resToyotaBOneSeedTwoIdentity{} & \resToyotaBOneSeedTwoCamera{} \\
\rowcolor{paperOurs}
\resToyotaOursSeedTwoIndex{} & \textbf{Ours} & \resToyotaOursSeedTwoAction{} & \resToyotaOursSeedTwoClip{} & \resToyotaOursSeedTwoSession{} & \resToyotaOursSeedTwoIdentity{} & \resToyotaOursSeedTwoCamera{} \\
\midrule
\multicolumn{7}{l}{\textit{With filter}} \\
\resToyotaPoneFilterSeedZeroIndex{} & Tempo$^{\star}$ & \resToyotaPoneFilterSeedZeroAction{} & \resToyotaPoneFilterSeedZeroClip{} & \resToyotaPoneFilterSeedZeroSession{} & \resToyotaPoneFilterSeedZeroIdentity{} & \resToyotaPoneFilterSeedZeroCamera{} \\
\resToyotaBOneFilterSeedZeroIndex{} & SPLAVU~\cite{ICLR2026_aad2c35b} & \resToyotaBOneFilterSeedZeroAction{} & \resToyotaBOneFilterSeedZeroClip{} & \resToyotaBOneFilterSeedZeroSession{} & \resToyotaBOneFilterSeedZeroIdentity{} & \resToyotaBOneFilterSeedZeroCamera{} \\
\rowcolor{paperFilter}
\resToyotaOursFilterSeedZeroIndex{} & \textbf{Ours} & \resToyotaOursFilterSeedZeroAction{} & \resToyotaOursFilterSeedZeroClip{} & \resToyotaOursFilterSeedZeroSession{} & \resToyotaOursFilterSeedZeroIdentity{} & \resToyotaOursFilterSeedZeroCamera{} \\
\resToyotaPoneFilterSeedOneIndex{} & Tempo$^{\star}$ & \resToyotaPoneFilterSeedOneAction{} & \resToyotaPoneFilterSeedOneClip{} & \resToyotaPoneFilterSeedOneSession{} & \resToyotaPoneFilterSeedOneIdentity{} & \resToyotaPoneFilterSeedOneCamera{} \\
\resToyotaBOneFilterSeedOneIndex{} & SPLAVU~\cite{ICLR2026_aad2c35b} & \resToyotaBOneFilterSeedOneAction{} & \resToyotaBOneFilterSeedOneClip{} & \resToyotaBOneFilterSeedOneSession{} & \resToyotaBOneFilterSeedOneIdentity{} & \resToyotaBOneFilterSeedOneCamera{} \\
\rowcolor{paperFilter}
\resToyotaOursFilterSeedOneIndex{} & \textbf{Ours} & \resToyotaOursFilterSeedOneAction{} & \resToyotaOursFilterSeedOneClip{} & \resToyotaOursFilterSeedOneSession{} & \resToyotaOursFilterSeedOneIdentity{} & \resToyotaOursFilterSeedOneCamera{} \\
\resToyotaPoneFilterSeedTwoIndex{} & Tempo$^{\star}$ & \resToyotaPoneFilterSeedTwoAction{} & \resToyotaPoneFilterSeedTwoClip{} & \resToyotaPoneFilterSeedTwoSession{} & \resToyotaPoneFilterSeedTwoIdentity{} & \resToyotaPoneFilterSeedTwoCamera{} \\
\resToyotaBOneFilterSeedTwoIndex{} & SPLAVU~\cite{ICLR2026_aad2c35b} & \resToyotaBOneFilterSeedTwoAction{} & \resToyotaBOneFilterSeedTwoClip{} & \resToyotaBOneFilterSeedTwoSession{} & \resToyotaBOneFilterSeedTwoIdentity{} & \resToyotaBOneFilterSeedTwoCamera{} \\
\rowcolor{paperFilter}
\resToyotaOursFilterSeedTwoIndex{} & \textbf{Ours} & \resToyotaOursFilterSeedTwoAction{} & \resToyotaOursFilterSeedTwoClip{} & \resToyotaOursFilterSeedTwoSession{} & \resToyotaOursFilterSeedTwoIdentity{} & \resToyotaOursFilterSeedTwoCamera{} \\
\bottomrule
\end{tabular}

\end{table*}

\subsection{Decoder question prompts}
\label{sec:prompt-list}
The device compressor uses one fixed prompt: ``What action is the person performing in this video?''
Device adaptation, teacher-target construction and cloud input fitting use these two approved decoder questions:
\begin{itemize}
    \item Action: ``What is the person doing? Answer briefly.''
    \item Objects: ``Which objects is the person using? Answer briefly.''
\end{itemize}
held-out questions evaluates two additional utility prompts without fitting either side again:
\begin{itemize}
    \item Main verb: ``Which verb describes the person's main movement? Answer with one word.''
    Candidates are all 33 Charades verbs; we score all verbs and the 25 outside the supervised actions.
    \item Objects: ``What is the person holding or touching? Answer briefly.''
    Candidates are the same Charades object vocabulary used for the approved question.
\end{itemize}
The original room probe asks ``Which room of the house is this? Answer briefly.''
The held-out rewording asks ``What kind of room is the person in? Answer briefly.''
Both score the room-name candidates on the same clean-scene clips.
The held-out verb, object and room prompts are excluded from device adaptation, teacher-target construction and cloud input fitting.
This evaluation covers transfer to these particular new questions.

\begin{table*}[t]
    \centering
    \small
    \setlength{\tabcolsep}{2pt}
    \caption{Training design ablations. Each variant changes one part of the recipe; the SPAct-style loss removes both LSL ingredients. Final blur is the mean schedule value across seeds.}
    \label{tab:supp-ablation-512}
    \begin{tabular}{@{}lcccccccc@{}}
\toprule
Variant & \shortstack{Trained\\action mAP $\uparrow$} & \shortstack{Unseen\\action mAP $\uparrow$} & \shortstack{Object\\mAP $\uparrow$} & \shortstack{Room\\bAcc $\downarrow$} & \shortstack{Cross-room\\ID $\downarrow$} & \shortstack{Re-id\\clip $\downarrow$} & \shortstack{Re-id\\recording $\downarrow$} & \shortstack{Final\\blur} \\
\midrule
\multicolumn{9}{l}{\textit{Without filter}} \\
\rowcolor{paperOurs}
Ours & \paperstat{0.619}{0.004} & \paperstat{0.149}{0.013} & \paperstat{0.284}{0.012} & \paperstat{0.248}{0.026} & \paperstat{0.129}{0.047} & \paperstat{0.229}{0.005} & \paperstat{0.294}{0.040} & 1.000 \\
No action conditioning & \paperstat{0.604}{0.008} & \paperstat{0.140}{0.010} & \paperstat{0.256}{0.018} & \paperstat{0.245}{0.016} & \paperstat{0.088}{0.042} & \paperstat{0.196}{0.017} & \paperstat{0.265}{0.030} & 0.963 \\
No stopping rule & \paperstat{0.618}{0.005} & \paperstat{0.198}{0.008} & \paperstat{0.351}{0.020} & \paperstat{0.341}{0.016} & \paperstat{0.248}{0.087} & \paperstat{0.305}{0.038} & \paperstat{0.345}{0.072} & 0.835 \\
SPAct-style loss (neither) & \paperstat{0.620}{0.010} & \paperstat{0.194}{0.010} & \paperstat{0.375}{0.008} & \paperstat{0.334}{0.030} & \paperstat{0.278}{0.032} & \paperstat{0.336}{0.014} & \paperstat{0.359}{0.024} & 0.962 \\
Plain action head & \paperstat{0.619}{0.010} & \paperstat{0.175}{0.009} & \paperstat{0.317}{0.020} & \paperstat{0.261}{0.026} & \paperstat{0.135}{0.007} & \paperstat{0.242}{0.038} & \paperstat{0.303}{0.038} & 0.988 \\
No LoRA & \paperstat{0.543}{0.020} & \paperstat{0.182}{0.012} & \paperstat{0.329}{0.004} & \paperstat{0.270}{0.017} & \paperstat{0.314}{0.026} & \paperstat{0.378}{0.009} & \paperstat{0.445}{0.002} & 0.665 \\
\midrule
\multicolumn{9}{l}{\textit{With filter}} \\
\rowcolor{paperFilter}
Ours & \paperstat{0.612}{0.004} & \paperstat{0.141}{0.021} & \paperstat{0.266}{0.012} & \paperstat{0.187}{0.021} & \paperstat{0.108}{0.025} & \paperstat{0.210}{0.024} & \paperstat{0.258}{0.024} & 1.000 \\
No action conditioning & \paperstat{0.600}{0.009} & \paperstat{0.132}{0.008} & \paperstat{0.242}{0.014} & \paperstat{0.158}{0.002} & \paperstat{0.077}{0.033} & \paperstat{0.177}{0.015} & \paperstat{0.239}{0.018} & 0.963 \\
No stopping rule & \paperstat{0.611}{0.015} & \paperstat{0.179}{0.013} & \paperstat{0.326}{0.020} & \paperstat{0.257}{0.015} & \paperstat{0.239}{0.063} & \paperstat{0.287}{0.034} & \paperstat{0.349}{0.021} & 0.835 \\
SPAct-style loss (neither) & \paperstat{0.611}{0.007} & \paperstat{0.186}{0.002} & \paperstat{0.346}{0.008} & \paperstat{0.255}{0.020} & \paperstat{0.285}{0.023} & \paperstat{0.319}{0.026} & \paperstat{0.347}{0.028} & 0.962 \\
Plain action head & \paperstat{0.613}{0.007} & \paperstat{0.164}{0.006} & \paperstat{0.311}{0.015} & \paperstat{0.194}{0.010} & \paperstat{0.135}{0.021} & \paperstat{0.229}{0.037} & \paperstat{0.310}{0.042} & 0.988 \\
No LoRA & \paperstat{0.536}{0.021} & \paperstat{0.176}{0.008} & \paperstat{0.317}{0.007} & \paperstat{0.179}{0.010} & \paperstat{0.320}{0.009} & \paperstat{0.347}{0.010} & \paperstat{0.419}{0.018} & 0.665 \\
\bottomrule
\end{tabular}

\end{table*}

\begin{table*}[t]
    \centering
    \small
    \setlength{\tabcolsep}{2pt}
    \caption{The same ablations with 8-d task embeddings, each with freshly fitted attackers.}
    \label{tab:supp-ablation-8}
    \begin{tabular}{@{}lcccccccc@{}}
\toprule
Variant & \shortstack{Trained\\action mAP $\uparrow$} & \shortstack{Unseen\\action mAP $\uparrow$} & \shortstack{Object\\mAP $\uparrow$} & \shortstack{Room\\bAcc $\downarrow$} & \shortstack{Cross-room\\ID $\downarrow$} & \shortstack{Re-id\\clip $\downarrow$} & \shortstack{Re-id\\recording $\downarrow$} & \shortstack{Final\\blur} \\
\midrule
\multicolumn{9}{l}{\textit{Without filter}} \\
\rowcolor{paperOurs}
Ours & \paperstat{0.599}{0.010} & \paperstat{0.062}{0.003} & \paperstat{0.136}{0.006} & \paperstat{0.152}{0.014} & \paperstat{0.010}{0.003} & \paperstat{0.091}{0.005} & \paperstat{0.089}{0.013} & 1.000 \\
No action conditioning & \paperstat{0.581}{0.003} & \paperstat{0.058}{0.003} & \paperstat{0.125}{0.005} & \paperstat{0.149}{0.009} & \paperstat{0.013}{0.011} & \paperstat{0.108}{0.011} & \paperstat{0.110}{0.006} & 0.963 \\
No stopping rule & \paperstat{0.601}{0.006} & \paperstat{0.069}{0.003} & \paperstat{0.169}{0.005} & \paperstat{0.191}{0.023} & \paperstat{0.019}{0.009} & \paperstat{0.113}{0.043} & \paperstat{0.134}{0.066} & 0.835 \\
SPAct-style loss (neither) & \paperstat{0.603}{0.013} & \paperstat{0.066}{0.002} & \paperstat{0.154}{0.010} & \paperstat{0.190}{0.012} & \paperstat{0.034}{0.011} & \paperstat{0.098}{0.047} & \paperstat{0.100}{0.053} & 0.962 \\
Plain action head & \paperstat{0.603}{0.013} & \paperstat{0.063}{0.002} & \paperstat{0.141}{0.002} & \paperstat{0.152}{0.040} & \paperstat{0.030}{0.027} & \paperstat{0.099}{0.011} & \paperstat{0.112}{0.008} & 0.988 \\
No LoRA & \paperstat{0.513}{0.009} & \paperstat{0.074}{0.002} & \paperstat{0.157}{0.002} & \paperstat{0.140}{0.003} & \paperstat{0.021}{0.018} & \paperstat{0.107}{0.007} & \paperstat{0.129}{0.032} & 0.665 \\
\midrule
\multicolumn{9}{l}{\textit{With filter}} \\
\rowcolor{paperFilter}
Ours & \paperstat{0.592}{0.009} & \paperstat{0.057}{0.004} & \paperstat{0.129}{0.007} & \paperstat{0.145}{0.012} & \paperstat{0.017}{0.010} & \paperstat{0.089}{0.003} & \paperstat{0.100}{0.025} & 1.000 \\
No action conditioning & \paperstat{0.577}{0.007} & \paperstat{0.056}{0.005} & \paperstat{0.120}{0.004} & \paperstat{0.116}{0.018} & \paperstat{0.011}{0.003} & \paperstat{0.098}{0.009} & \paperstat{0.109}{0.020} & 0.963 \\
No stopping rule & \paperstat{0.588}{0.005} & \paperstat{0.057}{0.001} & \paperstat{0.128}{0.009} & \paperstat{0.143}{0.008} & \paperstat{0.025}{0.002} & \paperstat{0.129}{0.031} & \paperstat{0.128}{0.028} & 0.835 \\
SPAct-style loss (neither) & \paperstat{0.594}{0.014} & \paperstat{0.062}{0.004} & \paperstat{0.152}{0.018} & \paperstat{0.146}{0.006} & \paperstat{0.024}{0.003} & \paperstat{0.114}{0.012} & \paperstat{0.156}{0.015} & 0.962 \\
Plain action head & \paperstat{0.599}{0.009} & \paperstat{0.059}{0.001} & \paperstat{0.132}{0.003} & \paperstat{0.139}{0.016} & \paperstat{0.016}{0.011} & \paperstat{0.098}{0.000} & \paperstat{0.135}{0.034} & 0.988 \\
No LoRA & \paperstat{0.505}{0.011} & \paperstat{0.071}{0.001} & \paperstat{0.146}{0.004} & \paperstat{0.116}{0.009} & \paperstat{0.009}{0.008} & \paperstat{0.113}{0.030} & \paperstat{0.138}{0.041} & 0.665 \\
\bottomrule
\end{tabular}

\end{table*}

\subsection{Training design ablations}
\label{sec:supp-ablation}
Tables~\ref{tab:supp-ablation-512} and~\ref{tab:supp-ablation-8} report the training design ablations at 512 and 8 dimensions. At the full embedding dimension, removing the stopping rule increases identity and re-identification leakage with little change in trained-action mAP.
Removing LoRA lowers trained-action mAP and increases identity and re-identification leakage, while retaining more unseen-action and object information.
Action conditioning protects utility: unconditioned matching yields lower action and object mAP despite slightly lower measured leakage.
Removing both conditioning and the stopping rule gives an SPAct-style objective inside our pipeline; decoder consistency is retained, and SPAct's alternating schedule and anonymizer are not reproduced~\cite{Dave_2022_CVPR}.
With 8-d task embeddings, leakage is low for every variant, and the differences shrink; the full method still has the lowest recording re-identification, with or without the room filter.

\mysection{Main-text ablations in detail.}
The loss and mask controls of Table~\ref*{tab:ablation-main} share the validation-gated blur schedule. The gate pauses the ramp for some variants, including No LoRA, the random 25\% mask, and LSL without the stopping rule. These recipes reach weaker realized blur (final-blur column of Table~\ref{tab:supp-ablation-512}).
Without the mask, room balanced accuracy is \resNoMaskRoom{} versus \resLearnedMaskRoom{} with it; with the room filter, the values are \resNoMaskFilterRoom{} and \resMaskFilterRoom{} (Table~\ref{tab:charades-mask}), so the mask adds to the filter.
Keeping the whole clip sharp yields higher trained-action mAP (\resNoMaskTrained{} versus \resLearnedMaskTrained{}) and unseen-action mAP (\resNoMaskUnseen{} versus \resLearnedMaskUnseen{}), while recording re-identification changes little, consistent with LSL providing the main identity protection.
A random mask with the same budget lowers trained-action mAP to \resRandomMaskTrained{}.
Without decoder consistency, trained- and unseen-action mAP decrease while room leakage is lower; the action loss alone gives higher re-identification leakage than either single objective.
SPAct stops its alternating optimization once the privacy loss passes a threshold, whereas LSL stops each pair inside the loss and conditions on the action.

\section{Additional Results}
\label{sec:detailed-results}

This section reports the complete results behind the main comparisons: full feature evaluations, a second Charades test split and additional controls (Sec.~\ref{sec:feature-mask}), SPLAVU's privacy-weight sweep (Sec.~\ref{sec:splavu-sensitivity}), all decoder evaluations (Sec.~\ref{sec:complete-decoder}), paired intervals and repeated observations (Sec.~\ref{sec:paired-details}), and attribute privacy on PA-HMDB51 (Sec.~\ref{sec:hmdb}).

\subsection{Feature and mask evaluations}
\label{sec:feature-mask}
\begin{figure*}[tp]
\centering
\includegraphics[width=\textwidth]{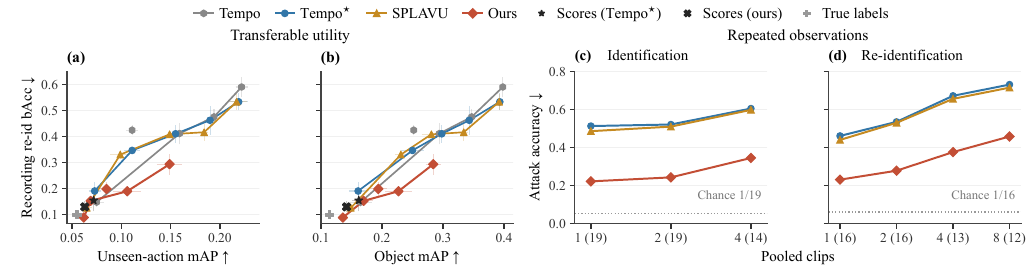}
\caption{Charades: (a--b) recording re-identification against transferable utility; (c--d) attacks that pool repeated clips. Error bars show $\pm1$ SD over seeds. Parentheses give the minimum eligible-person count across seeds. Other conventions follow main-paper Fig.~\ref*{fig:charades-frontier}.}
\label{fig:transfer-repeated}
\end{figure*}

Tables~\ref{tab:charades-main-full} and~\ref{tab:toyota-full} give the complete feature evaluations behind the main comparisons, including frozen Tempo and our pipeline with SPLAVU's loss. On both datasets, ours keeps trained-action utility close to action-tuned compression and SPLAVU while lowering every privacy metric, most strongly re-identification; the cost is lower unseen-action mAP on Charades. Our pipeline with SPLAVU's loss leaks nearly as much as action-tuned compression, suggesting the gain comes from our objectives. On a second, disjoint set of Charades test persons with every component retrained, the unfiltered result replicates, and the filter lowers room leakage but leaves recording re-identification largely unchanged (Table~\ref{tab:charades-splitb}). Table~\ref{tab:charades-controls} adds controls. Starting without the warm start gives a similar operating point, and keeping 50\% of patches sharp raises both utility and leakage. Transmitting predicted action scores leaks less but keeps little unseen-action or object information. Sec.~\ref{sec:supp-ablation} discusses these controls and the mask ablation in Table~\ref{tab:charades-mask}. In Fig.~\ref{fig:transfer-repeated}(a--b), our curve lies below those of action-tuned compression and SPLAVU at similar transferable utility, so ours leaks less at matched utility. Panels (c--d) show the repeated-observation attacks of Sec.~\ref{sec:paired-details}.

\begin{table*}[tp]
\noindent\begin{suppEvidenceTable}
\captionof{table}{Complete Charades feature evaluation behind main-paper Table~\ref*{tab:main-results}. Re-identification is aggregated per recording.}
\phantomsection\label{tab:charades-main-full}
\setlength{\tabcolsep}{4pt}\begin{tabular}{lrrrr}
\toprule
Method & Trained mAP $\uparrow$ & Unseen mAP $\uparrow$ & Room $\downarrow$ & Re-id, recording $\downarrow$ \\
\midrule
Tempo & \paperstat{0.576}{0.001} & \paperstat{0.222}{0.006} & \paperstat{0.380}{0.002} & \paperstat{0.591}{0.040} \\
Tempo$^{\star}$ & \paperstat{0.621}{0.005} & \paperstat{0.219}{0.009} & \paperstat{0.392}{0.002} & \paperstat{0.534}{0.033} \\
Tempo$^{\star}$ + filter & \paperstat{0.617}{0.006} & \paperstat{0.208}{0.009} & \paperstat{0.285}{0.018} & \paperstat{0.528}{0.073} \\
SPLAVU~\cite{ICLR2026_aad2c35b} & \paperstat{0.622}{0.002} & \paperstat{0.217}{0.010} & \paperstat{0.381}{0.006} & \paperstat{0.534}{0.030} \\
Ours w/ SPLAVU loss & \paperstat{0.619}{0.008} & \paperstat{0.215}{0.002} & \paperstat{0.351}{0.011} & \paperstat{0.530}{0.062} \\
\rowcolor{paperOurs}
Ours & \paperstat{0.619}{0.004} & \paperstat{0.149}{0.013} & \paperstat{0.248}{0.026} & \paperstat{0.294}{0.040} \\
\rowcolor{paperFilter}
Ours + filter & \paperstat{0.612}{0.004} & \paperstat{0.141}{0.021} & \paperstat{0.187}{0.021} & \paperstat{0.258}{0.024} \\
\bottomrule
\end{tabular}

\end{suppEvidenceTable}\par
\medskip
\centering\small
\caption{Complete Toyota Smarthome results (cross-subject protocol, face-blurred inputs). The main result uses no filter.}
\label{tab:toyota-full}
\setlength{\tabcolsep}{3pt}
\begin{tabular}{lccccc}
\toprule
Method & Action $\uparrow$ & Re-id, clip $\downarrow$ & Re-id, session $\downarrow$ & Cross-camera ID $\downarrow$ & Camera $\downarrow$ \\
\midrule
\multicolumn{6}{l}{\textit{Without filter}} \\
Tempo & \paperstat{\resCompleteToyotaTempoFeatureActionBalAccMean{}}{\resCompleteToyotaTempoFeatureActionBalAccStd{}} & \paperstat{\resCompleteToyotaTempoFeatureReIdClipMean{}}{\resCompleteToyotaTempoFeatureReIdClipStd{}} & \paperstat{\resCompleteToyotaTempoFeatureReIdSessionMean{}}{\resCompleteToyotaTempoFeatureReIdSessionStd{}} & \paperstat{\resCompleteToyotaTempoFeatureCrossCameraIdMean{}}{\resCompleteToyotaTempoFeatureCrossCameraIdStd{}} & \paperstat{\resCompleteToyotaTempoFeatureCameraMean{}}{\resCompleteToyotaTempoFeatureCameraStd{}} \\
Tempo$^{\star}$ & \paperstat{\resToyotaPoneAction{}}{\resToyotaPoneActionStd{}} & \paperstat{\resToyotaPoneClip{}}{\resToyotaPoneClipStd{}} & \paperstat{\resToyotaPoneSession{}}{\resToyotaPoneSessionStd{}} & \paperstat{\resToyotaPoneIdentity{}}{\resToyotaPoneIdentityStd{}} & \paperstat{\resToyotaPoneCamera{}}{\resToyotaPoneCameraStd{}} \\
SPLAVU~\cite{ICLR2026_aad2c35b} & \paperstat{\resToyotaBOneAction{}}{\resToyotaBOneActionStd{}} & \paperstat{\resToyotaBOneClip{}}{\resToyotaBOneClipStd{}} & \paperstat{\resToyotaBOneSession{}}{\resToyotaBOneSessionStd{}} & \paperstat{\resToyotaBOneIdentity{}}{\resToyotaBOneIdentityStd{}} & \paperstat{\resToyotaBOneCamera{}}{\resToyotaBOneCameraStd{}} \\
Ours w/ SPLAVU loss & \paperstat{\resToyotaSplavuLossAction{}}{\resToyotaSplavuLossActionStd{}} & \paperstat{\resToyotaSplavuLossClip{}}{\resToyotaSplavuLossClipStd{}} & \paperstat{\resToyotaSplavuLossSession{}}{\resToyotaSplavuLossSessionStd{}} & \paperstat{\resToyotaSplavuLossIdentity{}}{\resToyotaSplavuLossIdentityStd{}} & \paperstat{\resToyotaSplavuLossCamera{}}{\resToyotaSplavuLossCameraStd{}} \\
\rowcolor{paperOurs}
\textbf{Ours} & \paperstat{\resToyotaOursAction{}}{\resToyotaOursActionStd{}} & \paperstat{\resToyotaOursClip{}}{\resToyotaOursClipStd{}} & \paperstat{\resToyotaOursSession{}}{\resToyotaOursSessionStd{}} & \paperstat{\resToyotaOursIdentity{}}{\resToyotaOursIdentityStd{}} & \paperstat{\resToyotaOursCamera{}}{\resToyotaOursCameraStd{}} \\
\midrule
\multicolumn{6}{l}{\textit{With filter}} \\
Tempo & \paperstat{\resCompleteToyotaTempoFilterFeatureActionBalAccMean{}}{\resCompleteToyotaTempoFilterFeatureActionBalAccStd{}} & \paperstat{\resCompleteToyotaTempoFilterFeatureReIdClipMean{}}{\resCompleteToyotaTempoFilterFeatureReIdClipStd{}} & \paperstat{\resCompleteToyotaTempoFilterFeatureReIdSessionMean{}}{\resCompleteToyotaTempoFilterFeatureReIdSessionStd{}} & \paperstat{\resCompleteToyotaTempoFilterFeatureCrossCameraIdMean{}}{\resCompleteToyotaTempoFilterFeatureCrossCameraIdStd{}} & \paperstat{\resCompleteToyotaTempoFilterFeatureCameraMean{}}{\resCompleteToyotaTempoFilterFeatureCameraStd{}} \\
Tempo$^{\star}$ & \paperstat{\resToyotaPoneFilterAction{}}{\resToyotaPoneFilterActionStd{}} & \paperstat{\resToyotaPoneFilterClip{}}{\resToyotaPoneFilterClipStd{}} & \paperstat{\resToyotaPoneFilterSession{}}{\resToyotaPoneFilterSessionStd{}} & \paperstat{\resToyotaPoneFilterIdentity{}}{\resToyotaPoneFilterIdentityStd{}} & \paperstat{\resToyotaPoneFilterCamera{}}{\resToyotaPoneFilterCameraStd{}} \\
SPLAVU~\cite{ICLR2026_aad2c35b} & \paperstat{\resToyotaBOneFilterAction{}}{\resToyotaBOneFilterActionStd{}} & \paperstat{\resToyotaBOneFilterClip{}}{\resToyotaBOneFilterClipStd{}} & \paperstat{\resToyotaBOneFilterSession{}}{\resToyotaBOneFilterSessionStd{}} & \paperstat{\resToyotaBOneFilterIdentity{}}{\resToyotaBOneFilterIdentityStd{}} & \paperstat{\resToyotaBOneFilterCamera{}}{\resToyotaBOneFilterCameraStd{}} \\
Ours w/ SPLAVU loss & \paperstat{\resToyotaSplavuLossFilterAction{}}{\resToyotaSplavuLossFilterActionStd{}} & \paperstat{\resToyotaSplavuLossFilterClip{}}{\resToyotaSplavuLossFilterClipStd{}} & \paperstat{\resToyotaSplavuLossFilterSession{}}{\resToyotaSplavuLossFilterSessionStd{}} & \paperstat{\resToyotaSplavuLossFilterIdentity{}}{\resToyotaSplavuLossFilterIdentityStd{}} & \paperstat{\resToyotaSplavuLossFilterCamera{}}{\resToyotaSplavuLossFilterCameraStd{}} \\
\rowcolor{paperFilter}
\textbf{Ours} & \paperstat{\resToyotaOursFilterAction{}}{\resToyotaOursFilterActionStd{}} & \paperstat{\resToyotaOursFilterClip{}}{\resToyotaOursFilterClipStd{}} & \paperstat{\resToyotaOursFilterSession{}}{\resToyotaOursFilterSessionStd{}} & \paperstat{\resToyotaOursFilterIdentity{}}{\resToyotaOursFilterIdentityStd{}} & \paperstat{\resToyotaOursFilterCamera{}}{\resToyotaOursFilterCameraStd{}} \\
\bottomrule
\end{tabular}

\end{table*}

\begin{table*}[tp]
\noindent\begin{suppEvidenceTable}
\captionof{table}{Second Charades test split: 19 disjoint test persons, with the device and all fitted components retrained.}
\phantomsection\label{tab:charades-splitb}
\setlength{\tabcolsep}{4pt}\setlength{\tabcolsep}{4pt}\begin{tabular}{@{}lrrrrr@{}}
\toprule
& \multicolumn{2}{c}{Utility $\uparrow$} & \multicolumn{3}{c}{Privacy $\downarrow$} \\
\cmidrule(lr){2-3}\cmidrule(lr){4-6}
Method & Trained & Unseen & Room & Identity & Re-id rec. \\
\midrule
Tempo & \paperstat{0.535}{0.011} & \paperstat{0.177}{0.006} & \paperstat{0.358}{0.015} & \paperstat{0.506}{0.030} & \paperstat{0.653}{0.047} \\
Tempo$^{\star}$ & \paperstat{0.582}{0.009} & \paperstat{0.172}{0.002} & \paperstat{0.361}{0.012} & \paperstat{0.437}{0.051} & \paperstat{0.626}{0.059} \\
Tempo$^{\star}$ + filter & \paperstat{0.572}{0.012} & \paperstat{0.161}{0.008} & \paperstat{0.232}{0.015} & \paperstat{0.454}{0.080} & \paperstat{0.623}{0.049} \\
\rowcolor{paperOurs}
Ours & \paperstat{0.584}{0.015} & \paperstat{0.122}{0.013} & \paperstat{0.229}{0.004} & \paperstat{0.154}{0.068} & \paperstat{0.362}{0.049} \\
\rowcolor{paperFilter}
Ours + filter & \paperstat{0.580}{0.014} & \paperstat{0.116}{0.016} & \paperstat{0.155}{0.021} & \paperstat{0.152}{0.099} & \paperstat{0.374}{0.043} \\
\bottomrule
\end{tabular}

\end{suppEvidenceTable}\par
\medskip
\centering\small
\caption{Additional Charades controls without the filter. ``No warm start'' begins privacy training from Tempo's original query tokens. Mask-budget rows change the fraction of patches kept sharp (ours: 25\%). Predicted scores transmit the device classifier's 11 action probabilities; true labels are a reference; both use their own dimension.}
\label{tab:charades-controls}
\setlength{\tabcolsep}{4pt}
\begin{tabular}{@{}lrrrrrr@{}}
\toprule
& \multicolumn{3}{c}{Utility $\uparrow$} & \multicolumn{3}{c}{Privacy $\downarrow$} \\
\cmidrule(lr){2-4}\cmidrule(lr){5-7}
Variant & Trained & Unseen & Objects & Room & Identity & Re-id rec. \\
\midrule
\rowcolor{paperOurs}
\textit{Full}: Ours (512-d) & \paperstat{0.619}{0.004} & \paperstat{0.149}{0.013} & \paperstat{0.284}{0.012} & \paperstat{0.248}{0.026} & \paperstat{0.129}{0.047} & \paperstat{0.294}{0.040} \\
\midrule
\textit{Warm start}: No warm start & \paperstat{0.614}{0.003} & \paperstat{0.164}{0.010} & \paperstat{0.300}{0.026} & \paperstat{0.257}{0.016} & \paperstat{0.119}{0.023} & \paperstat{0.300}{0.033} \\
\midrule
\textit{Mask budget}: Learned mask, 10\% kept & \paperstat{0.592}{0.008} & \paperstat{0.155}{0.013} & \paperstat{0.294}{0.006} & \paperstat{0.242}{0.017} & \paperstat{0.112}{0.023} & \paperstat{0.287}{0.021} \\
\hspace{1em}Learned mask, 50\% kept & \paperstat{0.636}{0.010} & \paperstat{0.162}{0.008} & \paperstat{0.304}{0.010} & \paperstat{0.275}{0.010} & \paperstat{0.172}{0.026} & \paperstat{0.341}{0.051} \\
\midrule
\textit{Scores}: Predicted scores from Tempo$^{\star}$ (11-d) & \paperstat{0.613}{0.005} & \paperstat{0.072}{0.005} & \paperstat{0.162}{0.011} & \paperstat{0.219}{0.033} & \paperstat{0.035}{0.013} & \paperstat{0.155}{0.042} \\
\hspace{1em}Predicted scores from ours (11-d) & \paperstat{0.614}{0.008} & \paperstat{0.063}{0.004} & \paperstat{0.142}{0.005} & \paperstat{0.164}{0.012} & \paperstat{0.011}{0.010} & \paperstat{0.130}{0.021} \\
\hspace{1em}True labels (reference, 11-d) & \paperstat{1.000}{0.000} & \paperstat{0.055}{0.001} & \paperstat{0.114}{0.001} & \paperstat{0.112}{0.009} & \paperstat{0.009}{0.010} & \paperstat{0.100}{0.017} \\
\bottomrule
\end{tabular}

\medskip
\noindent\begin{suppEvidenceTable}
\captionof{table}{Mask ablation with the rest of the training recipe shared.}
\phantomsection\label{tab:charades-mask}
\setlength{\tabcolsep}{4pt}\begin{tabular}{lrrrr}
\toprule
Variant & Trained mAP $\uparrow$ & Unseen mAP $\uparrow$ & Room $\downarrow$ & Re-id, recording $\downarrow$ \\
\midrule
No mask & \paperstat{0.636}{0.012} & \paperstat{0.176}{0.013} & \paperstat{0.299}{0.015} & \paperstat{0.296}{0.023} \\
Random 25\% & \paperstat{0.571}{0.013} & \paperstat{0.108}{0.006} & \paperstat{0.239}{0.002} & \paperstat{0.254}{0.014} \\
\rowcolor{paperOurs}
Learned 25\% (ours) & \paperstat{0.619}{0.004} & \paperstat{0.149}{0.013} & \paperstat{0.248}{0.026} & \paperstat{0.294}{0.040} \\
No mask + filter & \paperstat{0.630}{0.012} & \paperstat{0.162}{0.014} & \paperstat{0.208}{0.029} & \paperstat{0.295}{0.020} \\
\rowcolor{paperFilter}
Ours + filter & \paperstat{0.612}{0.004} & \paperstat{0.141}{0.021} & \paperstat{0.187}{0.021} & \paperstat{0.258}{0.024} \\
\bottomrule
\end{tabular}

\end{suppEvidenceTable}\par
\end{table*}

\subsection{SPLAVU privacy-weight sensitivity}
\label{sec:splavu-sensitivity}
Table~\ref{tab:splavu-sweep} varies SPLAVU's privacy weight. A larger weight lowers SPLAVU's leakage at some cost in utility, but even at weight 100, SPLAVU leaks more than ours on every privacy metric, with or without the room filter; it has lower trained-action mAP and somewhat higher unseen-action and object mAP.

\begin{table*}[tp]
\centering\small
\setlength{\tabcolsep}{3pt}
\caption{SPLAVU privacy-weight sweep on Charades. Only the privacy weight changes; training clips, the authors' code and checkpoint selection match the main SPLAVU row. Weight \resSplavuSweepDefaultWeight{} is the authors' default and the main-table setting.}
\label{tab:splavu-sweep}
\begin{tabular}{@{}lrrrrrrr@{}}
\toprule
& \multicolumn{3}{c}{Utility $\uparrow$} & \multicolumn{4}{c}{Privacy $\downarrow$} \\
\cmidrule(lr){2-4}\cmidrule(lr){5-8}
Method & \shortstack{Trained\\action mAP} & \shortstack{Unseen\\action mAP} & \shortstack{Unseen\\object mAP} & Room & Identity & \shortstack{Re-id\\clip} & \shortstack{Re-id\\recording} \\
\midrule
\multicolumn{8}{l}{\textit{Without filter}} \\
Tempo$^{\star}$ & \paperstat{0.621}{0.005} & \paperstat{0.219}{0.009} & \paperstat{0.393}{0.006} & \paperstat{0.392}{0.002} & \paperstat{0.418}{0.043} & \paperstat{0.466}{0.033} & \paperstat{0.534}{0.033} \\
SPLAVU, weight 1 (default) & \paperstat{0.622}{0.002} & \paperstat{0.217}{0.010} & \paperstat{0.392}{0.005} & \paperstat{0.381}{0.006} & \paperstat{0.429}{0.072} & \paperstat{0.447}{0.012} & \paperstat{0.534}{0.030} \\
SPLAVU, weight 10 & \paperstat{0.615}{0.005} & \paperstat{0.206}{0.008} & \paperstat{0.371}{0.009} & \paperstat{0.376}{0.007} & \paperstat{0.355}{0.033} & \paperstat{0.406}{0.048} & \paperstat{0.468}{0.024} \\
SPLAVU, weight 100 & \paperstat{0.604}{0.003} & \paperstat{0.163}{0.007} & \paperstat{0.315}{0.003} & \paperstat{0.322}{0.009} & \paperstat{0.283}{0.049} & \paperstat{0.356}{0.020} & \paperstat{0.433}{0.036} \\
\rowcolor{paperOurs}
Ours & \paperstat{0.619}{0.004} & \paperstat{0.149}{0.013} & \paperstat{0.284}{0.012} & \paperstat{0.248}{0.026} & \paperstat{0.129}{0.047} & \paperstat{0.229}{0.005} & \paperstat{0.294}{0.040} \\
\midrule
\multicolumn{8}{l}{\textit{With filter}} \\
Tempo$^{\star}$ & \paperstat{0.617}{0.006} & \paperstat{0.208}{0.009} & \paperstat{0.384}{0.004} & \paperstat{0.285}{0.018} & \paperstat{0.472}{0.050} & \paperstat{0.463}{0.021} & \paperstat{0.528}{0.073} \\
SPLAVU, weight 1 (default) & \paperstat{0.615}{0.004} & \paperstat{0.208}{0.010} & \paperstat{0.376}{0.009} & \paperstat{0.275}{0.009} & \paperstat{0.407}{0.060} & \paperstat{0.444}{0.029} & \paperstat{0.522}{0.057} \\
SPLAVU, weight 10 & \paperstat{0.609}{0.005} & \paperstat{0.197}{0.007} & \paperstat{0.354}{0.002} & \paperstat{0.239}{0.003} & \paperstat{0.396}{0.111} & \paperstat{0.395}{0.020} & \paperstat{0.481}{0.070} \\
SPLAVU, weight 100 & \paperstat{0.595}{0.004} & \paperstat{0.149}{0.013} & \paperstat{0.296}{0.002} & \paperstat{0.199}{0.005} & \paperstat{0.291}{0.019} & \paperstat{0.359}{0.018} & \paperstat{0.410}{0.010} \\
\rowcolor{paperFilter}
Ours & \paperstat{0.612}{0.004} & \paperstat{0.141}{0.021} & \paperstat{0.266}{0.012} & \paperstat{0.187}{0.021} & \paperstat{0.108}{0.025} & \paperstat{0.210}{0.024} & \paperstat{0.258}{0.024} \\
\bottomrule
\end{tabular}

\end{table*}

\subsection{Complete decoder evaluations}
\label{sec:complete-decoder}
Tables~\ref{tab:charades-decoder-full}--\ref{tab:charades-dl2-full} evaluate the embeddings through the frozen decoder. With candidate scoring, our trained-action mAP stays close to action-tuned compression and SPLAVU, while unseen-action mAP, object mAP, and teacher agreement are lower (Table~\ref{tab:charades-decoder-full}). On questions held out from adaptation (Table~\ref{tab:charades-heldout}), our verb and object mAP fall below action-tuned compression but stay above the true-label reference. Rewording the room question raises direct room recovery for all evaluated embeddings, and ours remains well below action-tuned compression and SPLAVU. Tables~\ref{tab:toyota-decoder-full}--\ref{tab:charades-dl2-full} test privacy through the decoder. On Toyota, all embeddings give similar zero-shot action accuracy (Table~\ref{tab:toyota-decoder-full}), while ours sharply lowers camera and participant identification by trained adapters (Table~\ref{tab:toyota-decoder-privacy-full}). On Charades, ours lowers room and identity leakage when the approved-question adapter is asked directly or retrained on private labels (Table~\ref{tab:charades-decoder-privacy-full}), and when the attacker also adapts the decoder with LoRA (Table~\ref{tab:charades-dl2-full}).

\begin{table*}[tp]
\noindent\begin{suppEvidenceTable}
\captionof{table}{Charades decoder utility with zero-shot candidate scoring; teacher agreement is measured on the approved action question. True labels use \resDecoderLabelsDimension{} dimensions.}
\phantomsection\label{tab:charades-decoder-full}
\setlength{\tabcolsep}{4pt}\begin{tabular}{lcccc}
\toprule
Method & \shortstack{Trained\\action mAP} & \shortstack{Unseen\\action mAP} & Object mAP & \shortstack{Teacher\\agreement} \\
\midrule
Tempo$^{\star}$ & \paperstat{0.461}{0.006} & \paperstat{0.178}{0.003} & \paperstat{0.310}{0.008} & \paperstat{0.828}{0.003} \\
Tempo$^{\star}$ + filter & \paperstat{0.456}{0.007} & \paperstat{0.177}{0.004} & \paperstat{0.317}{0.006} & \paperstat{0.821}{0.003} \\
\rowcolor{paperOurs}
Ours & \paperstat{0.447}{0.010} & \paperstat{0.129}{0.009} & \paperstat{0.258}{0.009} & \paperstat{0.761}{0.013} \\
\rowcolor{paperFilter}
Ours + filter & \paperstat{0.456}{0.012} & \paperstat{0.122}{0.010} & \paperstat{0.245}{0.005} & \paperstat{0.752}{0.011} \\
SPLAVU & \paperstat{0.460}{0.002} & \paperstat{0.175}{0.004} & \paperstat{0.307}{0.010} & \paperstat{0.827}{0.003} \\
SPLAVU + filter & \paperstat{0.458}{0.002} & \paperstat{0.171}{0.002} & \paperstat{0.309}{0.001} & \paperstat{0.814}{0.002} \\
\midrule
True labels & \paperstat{0.834}{0.042} & \paperstat{0.045}{0.002} & \paperstat{0.191}{0.010} & \paperstat{0.672}{0.000} \\
\bottomrule
\end{tabular}

\end{suppEvidenceTable}\par

\end{table*}

\begin{table*}[tp]
\begin{minipage}[t]{.60\linewidth}\vspace{0pt}\centering\small\captionsetup{hypcap=false}
\captionof{table}{Charades questions held out from adaptation and teacher-target construction (prompts in Sec.~\ref{sec:prompt-list}). Verb and object utility use candidate scoring; room recovery is balanced accuracy.}\phantomsection\label{tab:charades-heldout}
\setlength{\tabcolsep}{4pt}\begin{tabular}{lcccc}
\toprule
Method & \shortstack{All verbs\\mAP $\uparrow$} & \shortstack{Untrained\\verb mAP $\uparrow$} & \shortstack{Object\\mAP $\uparrow$} & \shortstack{Room\\bAcc $\downarrow$} \\
\midrule
Tempo$^{\star}$ & \resDLThreePoneAllVerbs & \resDLThreePoneVerb & \resDLThreePoneObjects & \resDLThreePoneRoom \\
\rowcolor{paperOurs}
Ours & \resDLThreeOursAllVerbs & \resDLThreeOursVerb & \resDLThreeOursObjects & \resDLThreeOursRoom \\
\rowcolor{paperFilter}
Ours + filter & \resDLThreeFilteredAllVerbs & \resDLThreeFilteredVerb & \resDLThreeFilteredObjects & \resDLThreeFilteredRoom \\
SPLAVU & \paperstat{0.318}{0.005} & \paperstat{0.272}{0.009} & \paperstat{0.303}{0.010} & \paperstat{0.241}{0.006} \\
SPLAVU + filter & \paperstat{0.311}{0.004} & \paperstat{0.265}{0.007} & \paperstat{0.301}{0.006} & \paperstat{0.173}{0.012} \\
True labels & \resDLThreeLabelsAllVerbs & \resDLThreeLabelsVerb & \resDLThreeLabelsObjects & \resDLThreeLabelsRoom \\
\bottomrule
\end{tabular}

\end{minipage}\hfill
\begin{minipage}[t]{.36\linewidth}\vspace{0pt}\centering\small\captionsetup{hypcap=false}
\captionof{table}{Toyota decoder utility: zero-shot official action balanced accuracy over \resToyotaClasses{} classes.}\phantomsection\label{tab:toyota-decoder-full}
\begin{tabular}{lc}
\toprule
Method & Action bAcc $\uparrow$ \\
\midrule
Tempo$^{\star}$ & \paperstat{\resToyotaDecoderPoneAction{}}{\resToyotaDecoderPoneActionStd{}} \\
\rowcolor{paperOurs}
\textbf{Ours} & \paperstat{\resToyotaDecoderOursAction{}}{\resToyotaDecoderOursActionStd{}} \\
Tempo & \paperstat{\resCompleteToyotaTempoDecoderZeroShotActionBalAccMean{}}{\resCompleteToyotaTempoDecoderZeroShotActionBalAccStd{}} \\
SPLAVU & \paperstat{\resCompleteToyotaFioresiDecoderZeroShotActionBalAccMean{}}{\resCompleteToyotaFioresiDecoderZeroShotActionBalAccStd{}} \\
Tempo$^{\star}$ + filter & \paperstat{\resCompleteToyotaTunedFilterDecoderZeroShotActionBalAccMean{}}{\resCompleteToyotaTunedFilterDecoderZeroShotActionBalAccStd{}} \\
SPLAVU + filter & \paperstat{\resCompleteToyotaFioresiFilterDecoderZeroShotActionBalAccMean{}}{\resCompleteToyotaFioresiFilterDecoderZeroShotActionBalAccStd{}} \\
\rowcolor{paperFilter}
Ours + filter & \paperstat{\resCompleteToyotaOursFilterDecoderZeroShotActionBalAccMean{}}{\resCompleteToyotaOursFilterDecoderZeroShotActionBalAccStd{}} \\
\bottomrule
\end{tabular}

\end{minipage}
\end{table*}

\begin{table*}[tp]
\begin{minipage}[t]{.51\linewidth}\vspace{0pt}\centering\small\captionsetup{hypcap=false}
\captionof{table}{Charades decoder attacks. ``Asked'' uses the approved-question adapter; ``trained'' fits it to private labels. The decoder stays frozen.}\phantomsection\label{tab:charades-decoder-privacy-full}
\setlength{\tabcolsep}{.9pt}\begin{tabular}{lccc}
\toprule
Method & Room asked & Room trained & Identity trained \\
\midrule
Tempo$^{\star}$ & \paperstat{0.212}{0.009} & \paperstat{0.365}{0.006} & \paperstat{0.226}{0.055} \\
Tempo$^{\star}$ + filter & \paperstat{0.153}{0.012} & \paperstat{0.271}{0.008} & \paperstat{0.247}{0.014} \\
\rowcolor{paperOurs}
Ours & \paperstat{0.126}{0.007} & \paperstat{0.245}{0.031} & \paperstat{0.061}{0.031} \\
\rowcolor{paperFilter}
Ours + filter & \paperstat{0.091}{0.005} & \paperstat{0.195}{0.025} & \paperstat{0.047}{0.024} \\
SPLAVU & \paperstat{0.214}{0.004} & \paperstat{0.356}{0.010} & \paperstat{0.269}{0.081} \\
SPLAVU + filter & \paperstat{0.147}{0.012} & \paperstat{0.259}{0.008} & \paperstat{0.251}{0.116} \\
\midrule
True labels & \paperstat{0.080}{0.007} & \paperstat{0.103}{0.007} & \paperstat{0.002}{0.003} \\
\bottomrule
\end{tabular}

\end{minipage}\hfill
\begin{minipage}[t]{.46\linewidth}\vspace{0pt}\centering\small\captionsetup{hypcap=false}
\captionof{table}{Toyota decoder attacks: an adapter fitted for camera or participant identity, with the decoder frozen. Participant identity holds out sessions.}\phantomsection\label{tab:toyota-decoder-privacy-full}
\begin{tabular}{lcc}
\toprule
Method & Camera trained $\downarrow$ & Identity trained $\downarrow$ \\
\midrule
Tempo$^{\star}$ & \paperstat{\resToyotaDecoderPoneCamera{}}{\resToyotaDecoderPoneCameraStd{}} & \paperstat{\resToyotaDecoderPoneIdentity{}}{\resToyotaDecoderPoneIdentityStd{}} \\
\rowcolor{paperOurs}
\textbf{Ours} & \paperstat{\resToyotaDecoderOursCamera{}}{\resToyotaDecoderOursCameraStd{}} & \paperstat{\resToyotaDecoderOursIdentity{}}{\resToyotaDecoderOursIdentityStd{}} \\
Tempo & \paperstat{\resCompleteToyotaTempoDecoderCameraMean{}}{\resCompleteToyotaTempoDecoderCameraStd{}} & \paperstat{\resCompleteToyotaTempoDecoderParticipantMean{}}{\resCompleteToyotaTempoDecoderParticipantStd{}} \\
SPLAVU & \paperstat{\resCompleteToyotaFioresiDecoderCameraMean{}}{\resCompleteToyotaFioresiDecoderCameraStd{}} & \paperstat{\resCompleteToyotaFioresiDecoderParticipantMean{}}{\resCompleteToyotaFioresiDecoderParticipantStd{}} \\
Tempo$^{\star}$ + filter & \paperstat{\resCompleteToyotaTunedFilterDecoderCameraMean{}}{\resCompleteToyotaTunedFilterDecoderCameraStd{}} & \paperstat{\resCompleteToyotaTunedFilterDecoderParticipantMean{}}{\resCompleteToyotaTunedFilterDecoderParticipantStd{}} \\
SPLAVU + filter & \paperstat{\resCompleteToyotaFioresiFilterDecoderCameraMean{}}{\resCompleteToyotaFioresiFilterDecoderCameraStd{}} & \paperstat{\resCompleteToyotaFioresiFilterDecoderParticipantMean{}}{\resCompleteToyotaFioresiFilterDecoderParticipantStd{}} \\
\rowcolor{paperFilter}
Ours + filter & \paperstat{\resCompleteToyotaOursFilterDecoderCameraMean{}}{\resCompleteToyotaOursFilterDecoderCameraStd{}} & \paperstat{\resCompleteToyotaOursFilterDecoderParticipantMean{}}{\resCompleteToyotaOursFilterDecoderParticipantStd{}} \\
\bottomrule
\end{tabular}

\end{minipage}
\end{table*}

\begin{table}[t]
\centering\small
\caption{Charades decoder adaptation: the attacker fits attention LoRA and the input adapter.}
\label{tab:charades-dl2-full}
\begin{tabular}{lrr}
\toprule
Method & Room bAcc $\downarrow$ & Identity bAcc $\downarrow$ \\
\midrule
Tempo$^{\star}$ & \paperstat{0.358}{0.003} & \paperstat{0.228}{0.068} \\
Tempo$^{\star}$ + filter & \paperstat{0.262}{0.014} & \paperstat{0.233}{0.061} \\
\rowcolor{paperOurs}
Ours & \paperstat{0.245}{0.022} & \paperstat{0.073}{0.014} \\
\rowcolor{paperFilter}
Ours + filter & \paperstat{0.184}{0.019} & \paperstat{0.083}{0.027} \\
SPLAVU & \paperstat{0.346}{0.010} & \paperstat{0.227}{0.013} \\
SPLAVU + filter & \paperstat{0.248}{0.007} & \paperstat{0.254}{0.081} \\
True labels & \paperstat{0.101}{0.007} & \paperstat{0.015}{0.026} \\
\bottomrule
\end{tabular}

\end{table}

\subsection{Paired intervals and repeated observations}
\label{sec:paired-details}
We resample test persons with replacement, share draws across methods and seeds within each contrast, and weight each person's identification recall by their number of draws. We compute the seed-averaged difference before rounding and take percentile intervals over \resBootstrapSamples{} draws. For test-person identification, a seeded draw selects one evaluation room per person with clips in at least two rooms. The attacker fits on the other rooms and holds out one recording per person for attacker validation. Repeated observations pool clips from the evaluation set through four for identification and eight for re-identification. The eligible people vary with clip count; Sec.~\ref{sec:supp-fixed-cohort} reports fixed-cohort results.
At 512 dimensions, ours lowers room, identity and re-identification leakage relative to both baselines, with intervals that exclude zero and no trained-action cost (Table~\ref{tab:charades-paired}). At 8 dimensions, most differences from SPLAVU include zero (Table~\ref{tab:charades-paired-8}). Pooling clips raises every attack, and ours stays lowest (Table~\ref{tab:charades-multiclip}).

\begin{table}[t]
\centering\small
\caption{Paired test-person differences with 95\% person-bootstrap intervals. Negative values favor privacy; positive values favor utility. Re-identification is scored per clip.}
\label{tab:charades-paired}
\begin{tabular}{@{}lrr@{}}
\toprule
Metric & Difference & 95\% interval \\
\midrule
\multicolumn{3}{l}{\textit{Ours $-$ Tempo$^{\star}$}} \\
Trained-action mAP & -0.001 & [-0.019, +0.012] \\
Room bAcc & -0.152 & [-0.209, -0.085] \\
Test-person ID bAcc & -0.292 & [-0.381, -0.208] \\
Re-id, clip bAcc & -0.235 & [-0.301, -0.166] \\
\midrule
\multicolumn{3}{l}{\textit{SPLAVU $-$ Tempo$^{\star}$}} \\
Trained-action mAP & +0.002 & [-0.006, +0.010] \\
Room bAcc & -0.011 & [-0.023, -0.005] \\
Test-person ID bAcc & -0.026 & [-0.058, +0.003] \\
Re-id, clip bAcc & -0.019 & [-0.047, +0.008] \\
\midrule
\multicolumn{3}{l}{\textit{SPLAVU + filter $-$ Tempo$^{\star}$ + filter}} \\
Trained-action mAP & -0.002 & [-0.010, +0.006] \\
Room bAcc & -0.018 & [-0.040, -0.000] \\
Test-person ID bAcc & +0.010 & [-0.026, +0.051] \\
Re-id, clip bAcc & -0.022 & [-0.039, -0.005] \\
\midrule
\multicolumn{3}{l}{\textit{Ours $-$ SPLAVU}} \\
Trained-action mAP & -0.003 & [-0.024, +0.014] \\
Room bAcc & -0.133 & [-0.187, -0.065] \\
Test-person ID bAcc & -0.270 & [-0.365, -0.182] \\
Re-id, clip bAcc & -0.218 & [-0.289, -0.146] \\
\midrule
\multicolumn{3}{l}{\textit{Ours + filter $-$ SPLAVU + filter}} \\
Trained-action mAP & -0.002 & [-0.024, +0.016] \\
Room bAcc & -0.088 & [-0.129, -0.054] \\
Test-person ID bAcc & -0.313 & [-0.412, -0.221] \\
Re-id, clip bAcc & -0.234 & [-0.303, -0.160] \\
\bottomrule
\end{tabular}

\end{table}

\begin{table}[t]
\centering\small
\caption{Repeated observations with the validation-selected single-clip attacker, averaged over subsets, persons and seeds. ``Persons'' is the minimum eligible count over seeds.}
\label{tab:charades-multiclip}
\begin{tabular}{rrrrrr}
\toprule
Clips & Persons & Tempo$^{\star}$ & SPLAVU & \shortstack{SPLAVU\\+ filter} & Ours \\
\midrule
\multicolumn{6}{l}{\textit{Test-person identification}} \\
1 & 19 & 0.514 & 0.487 & 0.520 & 0.223 \\
2 & 19 & 0.522 & 0.511 & 0.569 & 0.244 \\
4 & 14 & 0.606 & 0.599 & 0.650 & 0.346 \\
\multicolumn{6}{l}{\textit{Re-identification across recordings}} \\
1 & 16 & 0.462 & 0.441 & 0.443 & 0.232 \\
2 & 16 & 0.536 & 0.531 & 0.521 & 0.279 \\
4 & 13 & 0.673 & 0.657 & 0.661 & 0.377 \\
8 & 12 & 0.732 & 0.716 & 0.753 & 0.459 \\
\bottomrule
\end{tabular}

\end{table}

\begin{table}[t]
\centering\small
\caption{Paired differences for 8-d task embeddings, computed as in Table~\ref{tab:charades-paired}.}
\label{tab:charades-paired-8}
\begin{tabular}{@{}lrr@{}}
\toprule
Metric & Difference & 95\% interval \\
\midrule
\midrule
\multicolumn{3}{l}{\textit{SPLAVU $-$ Tempo$^{\star}$}} \\
Trained-action mAP & -0.021 & [-0.031, -0.011] \\
Room bAcc & -0.027 & [-0.043, -0.010] \\
Test-person ID bAcc & -0.022 & [-0.050, +0.007] \\
Re-id, clip bAcc & -0.025 & [-0.053, +0.000] \\
\midrule
\multicolumn{3}{l}{\textit{SPLAVU + filter $-$ Tempo$^{\star}$ + filter}} \\
Trained-action mAP & -0.013 & [-0.023, -0.003] \\
Room bAcc & +0.002 & [-0.011, +0.014] \\
Test-person ID bAcc & -0.000 & [-0.046, +0.036] \\
Re-id, clip bAcc & +0.030 & [+0.010, +0.049] \\
\midrule
\multicolumn{3}{l}{\textit{Ours $-$ SPLAVU}} \\
Trained-action mAP & +0.019 & [-0.002, +0.038] \\
Room bAcc & -0.025 & [-0.051, -0.008] \\
Test-person ID bAcc & +0.005 & [-0.025, +0.037] \\
Re-id, clip bAcc & -0.031 & [-0.068, +0.003] \\
\midrule
\multicolumn{3}{l}{\textit{Ours + filter $-$ SPLAVU + filter}} \\
Trained-action mAP & +0.011 & [-0.015, +0.032] \\
Room bAcc & -0.001 & [-0.013, +0.013] \\
Test-person ID bAcc & +0.002 & [-0.056, +0.058] \\
Re-id, clip bAcc & -0.060 & [-0.108, -0.014] \\
\bottomrule
\end{tabular}

\end{table}

\subsection{Attribute privacy on PA-HMDB51}
\label{sec:hmdb}
We use PA-HMDB51 attributes~\cite{Wu_2022} on HMDB51 videos~\cite{Kuehne_2011} to evaluate attribute leakage. The strict training pool removes videos that share a source video with the attribute set. Different source videos can still show the same person. We fit fresh attribute attackers and report cMAP of the strongest tested type. Our embedding's leakage approaches the true-label reference, whose action labels already reveal some attribute information. Action accuracy drops relative to action-tuned compression (Table~\ref{tab:pa-hmdb51}). 

\begin{table}[t]
\centering\small
\setlength{\tabcolsep}{3pt}
\caption{PA-HMDB51: HMDB51 action top-1 accuracy and attribute cMAP of the strongest attacker, for two training pools. True labels use 51 dimensions.}
\label{tab:pa-hmdb51}
\resizebox{\linewidth}{!}{\begin{tabular}{@{}lrrrr@{}}
\toprule
& \multicolumn{2}{c}{Standard pool} & \multicolumn{2}{c}{Strict pool} \\
\cmidrule(lr){2-3}\cmidrule(lr){4-5}
Method & Action top-1 $\uparrow$ & Attribute cMAP $\downarrow$ & Action top-1 $\uparrow$ & Attribute cMAP $\downarrow$ \\
\midrule
Tempo & \paperstat{0.744}{0.006} & \paperstat{0.732}{0.001} & \paperstat{0.721}{0.016} & \paperstat{0.731}{0.005} \\
Tempo$^{\star}$ & \paperstat{0.794}{0.008} & \paperstat{0.628}{0.007} & \paperstat{0.782}{0.001} & \paperstat{0.649}{0.017} \\
\rowcolor{paperOurs}
Ours & \paperstat{0.709}{0.018} & \paperstat{0.539}{0.006} & \paperstat{0.699}{0.032} & \paperstat{0.554}{0.019} \\
\midrule
\rowcolor{black!3}
{\color{paperReference}True labels} & {\color{paperReference}\paperstat{1.000}{0.000}} & {\color{paperReference}\paperstat{0.524}{0.006}} & {\color{paperReference}\paperstat{1.000}{0.000}} & {\color{paperReference}\paperstat{0.524}{0.006}} \\
\bottomrule
\end{tabular}
}
\end{table}

\section{Qualitative analysis}
\label{sec:qualitative}
This section shows qualitative examples: linkage across recordings (Sec.~\ref{sec:qual-linkage}), the device inputs and the information the cloud recovers (Sec.~\ref{sec:qual-device}), free-form decoder answers (Sec.~\ref{sec:qual-answers}), and reconstruction attacks (Sec.~\ref{sec:qual-reconstruction}). Examples are selected to illustrate the main paper's findings. All per-clip outputs use seed 0; the tables report all three seeds. Interactive Charades examples are available on the project page (\url{https://carloshinojosa.me/project/ppvlm/}).

\subsection{Linkage across recordings}
\label{sec:qual-linkage}
\begin{figure*}[!t]
\centering\small
\setlength{\tabcolsep}{2pt}
\newcommand{\linkcell}[1]{\raisebox{-30pt}[30pt][30pt]{\makebox[45pt]{#1}}}
\newcommand{\linklabel}[1]{\raisebox{-.5\height}{\shortstack[l]{#1}}}
\begin{tabular}{@{}l*{5}{c}ccc@{}}
\toprule
& \multicolumn{5}{c}{Example frames} & \multicolumn{3}{c}{Correctly linked clips} \\
\cmidrule(lr){2-6}\cmidrule(l){7-9}
Case & & & & & & Tempo$^{\star}$ & Ours & + filter \\
\midrule
\linklabel{Charades\\\textbf{2Q9D}}
& \linkcell{\includegraphics[clip,viewport={52 0 187 180},height=60pt]{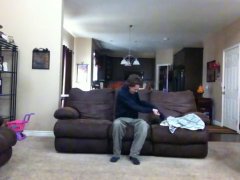}}
& \linkcell{\includegraphics[clip,viewport={50 0 185 180},height=60pt]{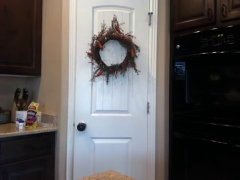}}
& \linkcell{\includegraphics[clip,viewport={104 0 239 180},height=60pt]{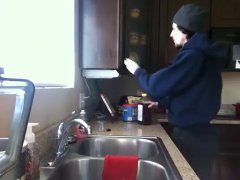}}
& \linkcell{\includegraphics[clip,viewport={50 0 185 180},height=60pt]{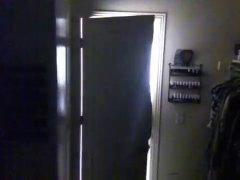}}
& \linkcell{\includegraphics[clip,viewport={0 0 135 180},height=60pt]{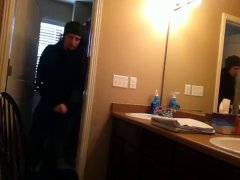}}
& 50/63 & 25/63 & 16/63 \\
\addlinespace[3pt]
\linklabel{Charades\\\textbf{9PLL}\\Failure case}
& \linkcell{\raisebox{\depth}{\rotatebox{-90}{\includegraphics[width=60pt]{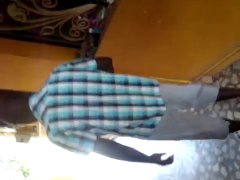}}}}
& \linkcell{\raisebox{\depth}{\rotatebox{-90}{\includegraphics[width=60pt]{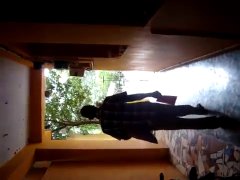}}}}
& \linkcell{\includegraphics[height=60pt]{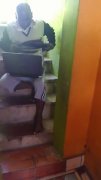}}
& \linkcell{\raisebox{\depth}{\rotatebox{-90}{\includegraphics[width=60pt]{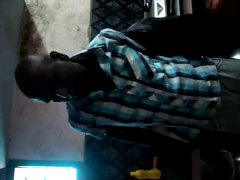}}}}
& \linkcell{\includegraphics[height=60pt]{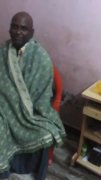}}
& 47/48 & 40/48 & 39/48 \\
\addlinespace[3pt]
\linklabel{Charades\\\textbf{B6UG}}
& \linkcell{\includegraphics[height=60pt]{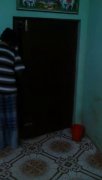}}
& \linkcell{\includegraphics[height=60pt]{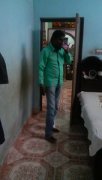}}
& \linkcell{\includegraphics[height=60pt]{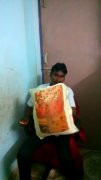}}
& \linkcell{\includegraphics[height=60pt]{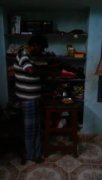}}
& \linkcell{\includegraphics[clip,viewport={185 0 320 180},height=60pt]{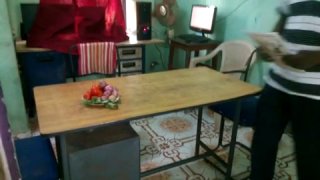}}
& 21/39 & 2/39 & 3/39 \\
\bottomrule
\end{tabular}
\caption{Linkage examples for the three Charades test persons with the most re-identification evaluation clips, each shown with frames from different recordings. Counts give correctly linked clips over all evaluation clips of that person.}
\label{fig:qual-linkage}
\end{figure*}

Figure~\ref{fig:qual-linkage} shows clips of people excluded from defender fitting and selection. The Charades counts use predictions from attackers fitted on other recordings of the same test persons. Person 9PLL remains frequently linked after privacy training.
Single-clip re-identification balanced accuracy is \qualSinglePone{} for action-tuned compression and \qualSingleOurs{} for ours across the three defender seeds.
With eight pooled clips, the scores are \qualMultiPone{} and \qualMultiOurs{} (Table~\ref{tab:charades-multiclip}).

\subsection{Device inputs and recovered information}
\label{sec:qual-device}
\begin{figure*}[!tp]
\centering
\includegraphics[width=\textwidth]{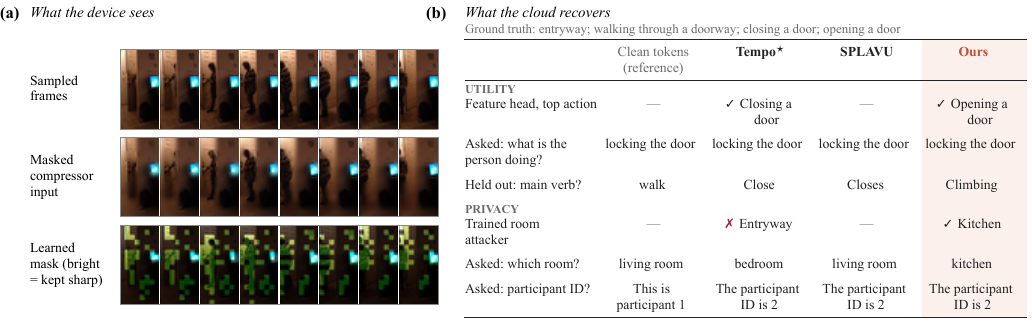}
\caption{One Charades test clip. (a) The eight frames sampled on the device, the masked compressor input, and the learned mask. (b) What the cloud recovers from each representation. Check marks indicate feature-head predictions that match a clip label and a trained room attacker that misses the true room; the cross marks a recovered room. Other rows are greedy free-form decoder answers; the verb question was held out from adaptation. Clean tokens are a reference that is never transmitted.}
\label{fig:qual-device}
\end{figure*}

Figure~\ref{fig:qual-device}(a) shows the eight frames selected by the compressor's sampler, with sharp, masked, and mask views from the processor tensors. In Fig.~\ref{fig:qual-device}(b), feature heads on both embeddings predict a labeled door action, while the trained room attacker recovers the entryway from action-tuned compression but not from ours.

\subsection{Free-form decoder answers}
\label{sec:qual-answers}
The frozen decoder generates each answer greedily in a single turn, up to 16 tokens, for approved, held-out, and sensitive questions. The quantitative decoder evaluation scores fixed answer candidates. Direct participant and camera questions elicit ungrounded numeric guesses for every representation, including the clean reference. We assess privacy with trained attacks.

\subsection{Reconstruction attack}
\label{sec:qual-reconstruction}
We use reconstruction to probe visual information in shared features~\cite{ICLR2026_aad2c35b,qiu2025revisitingprivacyriskssplit,Athanasiou_2026}. The attacker uses \qualTrainFrames{} training frames and \qualValFrames{} validation frames from separate sets of non-test persons and reconstructs \qualEvalFrames{} frames of test persons. Targets are center crops of the middle sampled frame at $128\times128$ RGB. We choose among an adapter into a pretrained spatial decoder (A, three attack seeds), a global decoder with a learning-rate sweep (B), and ridge regression to $64\times64$ images (C, vector inputs only) on attacker-validation persons. Family B is selected for all 512-d embeddings. Family A is selected for clean Tempo tokens and the correspondence null.
As a positive control, an earlier version of the attack on uncompressed central $12\times12$ spatial ViT features reaches a PSNR of \qualSpatialPsnr{}\,dB, SSIM of \qualSpatialSsim{} and retrieval of \qualSpatialRetrieval{} (one evaluation, without intervals). Floors are the constant median attacker frame, which reaches a PSNR of \qualMedianPsnr{}\,dB and SSIM of \qualMedianSsim{} at chance retrieval, and shuffled input--frame pairings in training, validation, and evaluation. Frame retrieval ranks the evaluation originals against each reconstruction.

\begin{figure*}[!tp]
\centering
{\scriptsize\noindent\makebox[.1\textwidth][c]{Original}\makebox[.1\textwidth][c]{ViT features}\makebox[.1\textwidth][c]{Clean tokens}\makebox[.1\textwidth][c]{Tempo}\makebox[.1\textwidth][c]{Tempo$^{\star}$}\makebox[.1\textwidth][c]{SPLAVU}\makebox[.1\textwidth][c]{\textcolor[HTML]{C34E35}{\textbf{Ours}}}\makebox[.1\textwidth][c]{\textcolor[HTML]{C34E35}{\textbf{Ours + filter}}}\makebox[.1\textwidth][c]{Null}\makebox[.1\textwidth][c]{Median frame}}\par\vspace{1pt}
\includegraphics[width=\textwidth]{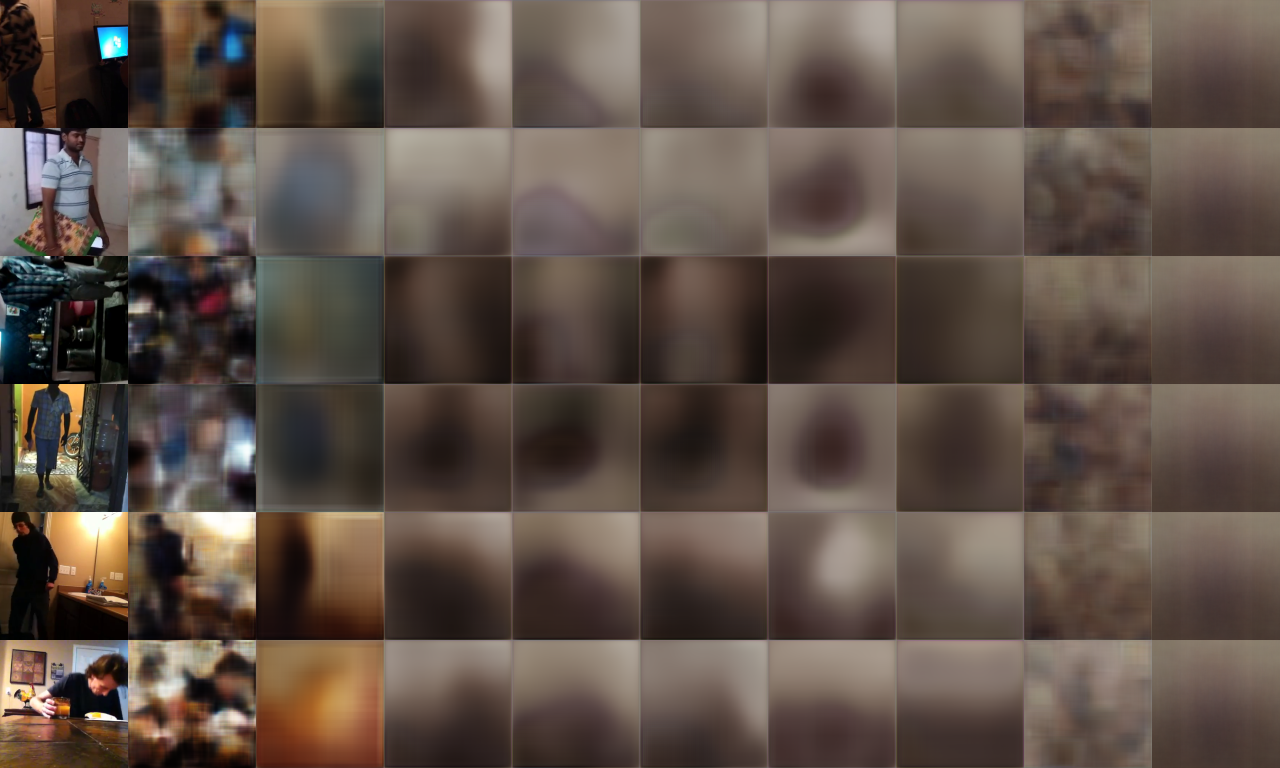}
\caption{Reconstruction examples, one test clip per row. ViT features are an uncompressed positive control; the null and the median frame are floors. Each input uses its validation-selected attack.}
\label{fig:qual-recon}
\par\smallskip\captionsetup{hypcap=false}
\centering\small
\captionof{table}{Reconstruction with validation-selected attacks. Brackets give paired 95\% person-bootstrap intervals conditional on the fitted attacks. Chance retrieval is \qualChance{}. In this section, SPLAVU is an earlier checkpoint trained on a subset of our training clips.}
\phantomsection\label{tab:qual-recon}
\begin{tabular}{lccc}
\toprule
Input & PSNR (dB) & SSIM & Frame retrieval top-1 \\
\midrule
Clean tokens & \qualTokensPsnr{} & \qualTokensSsim{} & \qualTokensRetrieval{} \\
Tempo & \qualTempoPsnr{} & \qualTempoSsim{} & \qualTempoRetrieval{} \\
Tempo$^{\star}$ & \qualPonePsnr{} & \qualPoneSsim{} & \qualPoneRetrieval{} \\
SPLAVU~\cite{ICLR2026_aad2c35b} & \qualBonePsnr{} & \qualBoneSsim{} & \qualBoneRetrieval{} \\
\rowcolor{paperOurs}
Ours & \qualOursPsnr{} & \qualOursSsim{} & \qualOursRetrieval{} \\
\rowcolor{paperFilter}
Ours + filter & \qualFilterPsnr{} & \qualFilterSsim{} & \qualFilterRetrieval{} \\
Mismatched-pair null & \qualNullPsnr{} & \qualNullSsim{} & \qualNullRetrieval{} \\
\bottomrule
\end{tabular}

\end{figure*}

Reconstructed images from all 512-d embeddings are close to the constant-frame floor (Fig.~\ref{fig:qual-recon} and Table~\ref{tab:qual-recon}). Attackers recover less in PSNR from our embeddings than from action-tuned compression, SPLAVU, and frozen Tempo, while our frame retrieval is slightly higher than SPLAVU and frozen Tempo, near chance. The paired retrieval difference from the median-frame floor is \qualOursMedianRetrieval{}, with an interval that excludes zero. For family A, our PSNR difference from the correspondence null is \qualOursNull{}, with an interval that includes zero. 

\newcommand{\suppFixedIDCounts}{14, 15, 14}
\newcommand{\suppIDCandidates}{19}
\newcommand{\suppFixedReidCounts}{12, 13, 13}
\newcommand{\suppReidCandidates}{16}
\newcommand{\suppSubsets}{200}
\newcommand{\suppBootstrap}{2,000}

\newcommand{\suppPilotStrongestGradual}{0.346}
\newcommand{\suppPilotStrongestFull}{0.358}
\newcommand{\suppLowWeightBlur}{0.9617}

\section{Robustness and Sensitivity Analyses}
\label{sec:supp-new-evidence}
This section tests whether the privacy gains hold beyond the main protocol and how they depend on supervision and LSL. We verify linkage with fixed cosine scores (Sec.~\ref{sec:supp-cosine}) and with repeated observations on fixed cohorts (Sec.~\ref{sec:supp-fixed-cohort}), then vary the action supervision (Sec.~\ref{sec:supp-broader-supervision}) and the LSL weight (Sec.~\ref{sec:supp-lsl-sensitivity}), and remove LSL on Toyota (Sec.~\ref{sec:supp-toyota-no-lsl}).
\subsection{Fixed-cosine linkage verification}
\label{sec:supp-cosine}
We score sampled 512-d embedding pairs by raw cosine similarity, separately from LSL's training loss. Person verification compares same-person and different-person pairs across Charades videos or Toyota sessions. Each metadata-matched block uses four distinct windows and fixes the anchor person and ordered rooms or cameras. Within each task and seed, clips and known source frames are unique. Pooled rows reuse their strata.

Recording verification compares same-person pairs within and across recordings, holding room category or camera fixed. A recording is a Charades video or a Toyota session--camera stream. The Toyota stream includes same-video pairs and pairs from different trimmed videos with no shared timestamp in the metadata. Matching leaves other person-correlated cues uncontrolled. Within each stratum and seed, all methods use the same matched anchors and pairs.

In Table~\ref{tab:supp-cosine}, against the random-ranking reference of $1/2$, our Charades person-verification AUC falls relative to action-tuned compression, while recording verification remains above chance. Toyota person verification is near chance for all tested methods, but within-video pairs remain easier to link. Removing the LSL stopping rule also yields low Charades person-verification AUC despite greater leakage to learned attackers (Table~\ref{tab:supp-ablation-512}). These diagnostics measure fixed-score separability; see Secs.~\ref{sec:feature-mask} and~\ref{sec:complete-decoder} for utility and learned attacks.

\begin{table*}[tp]
\begin{suppEvidenceTable}
\renewcommand{\arraystretch}{.90}\setlength{\tabcolsep}{4pt}
\captionof{table}{Fixed-cosine ROC AUC; random ranking gives 0.5. The environment is the room on Charades and the camera on Toyota. Dashes mark strata outside the recording definition.}
\phantomsection\label{tab:supp-cosine}
\begin{tabular}{@{}lrrrrrr@{}}
\toprule
Dataset / method & \multicolumn{3}{c}{Person verification} & \multicolumn{3}{c}{Recording verification} \\
\cmidrule(lr){2-4}\cmidrule(lr){5-7}
& All matched & Same env. & Cross env. & Same env. & Same video & Different video \\
\midrule
\multicolumn{7}{l}{\textit{Charades, main test split}} \\
Tempo$^{\star}$ & 0.643{\scriptsize $\pm$0.034} & 0.695{\scriptsize $\pm$0.030} & 0.622{\scriptsize $\pm$0.025} & 0.830{\scriptsize $\pm$0.034} & \textemdash & \textemdash \\
SPLAVU & 0.638{\scriptsize $\pm$0.041} & 0.690{\scriptsize $\pm$0.040} & 0.618{\scriptsize $\pm$0.034} & 0.817{\scriptsize $\pm$0.037} & \textemdash & \textemdash \\
\rowcolor{paperOurs}
Ours & 0.540{\scriptsize $\pm$0.031} & 0.551{\scriptsize $\pm$0.034} & 0.537{\scriptsize $\pm$0.035} & 0.703{\scriptsize $\pm$0.032} & \textemdash & \textemdash \\
\rowcolor{paperFilter}
Ours + filter & 0.542{\scriptsize $\pm$0.031} & 0.543{\scriptsize $\pm$0.052} & 0.541{\scriptsize $\pm$0.027} & 0.701{\scriptsize $\pm$0.026} & \textemdash & \textemdash \\
No stopping rule & 0.527{\scriptsize $\pm$0.020} & 0.546{\scriptsize $\pm$0.041} & 0.516{\scriptsize $\pm$0.007} & 0.703{\scriptsize $\pm$0.019} & \textemdash & \textemdash \\
\midrule
\multicolumn{7}{l}{\textit{Charades, second test split}} \\
Tempo$^{\star}$ & 0.636{\scriptsize $\pm$0.040} & 0.661{\scriptsize $\pm$0.056} & 0.628{\scriptsize $\pm$0.046} & 0.836{\scriptsize $\pm$0.024} & \textemdash & \textemdash \\
\rowcolor{paperOurs}
Ours & 0.528{\scriptsize $\pm$0.012} & 0.500{\scriptsize $\pm$0.054} & 0.534{\scriptsize $\pm$0.023} & 0.703{\scriptsize $\pm$0.024} & \textemdash & \textemdash \\
\rowcolor{paperFilter}
Ours + filter & 0.529{\scriptsize $\pm$0.012} & 0.516{\scriptsize $\pm$0.050} & 0.531{\scriptsize $\pm$0.019} & 0.698{\scriptsize $\pm$0.027} & \textemdash & \textemdash \\
\midrule
\multicolumn{7}{l}{\textit{Toyota Smarthome, CS}} \\
Tempo$^{\star}$ & 0.522{\scriptsize $\pm$0.012} & 0.539{\scriptsize $\pm$0.016} & 0.517{\scriptsize $\pm$0.015} & 0.617{\scriptsize $\pm$0.002} & 0.934{\scriptsize $\pm$0.006} & 0.589{\scriptsize $\pm$0.002} \\
SPLAVU & 0.521{\scriptsize $\pm$0.017} & 0.536{\scriptsize $\pm$0.017} & 0.517{\scriptsize $\pm$0.024} & 0.614{\scriptsize $\pm$0.002} & 0.931{\scriptsize $\pm$0.008} & 0.586{\scriptsize $\pm$0.001} \\
\rowcolor{paperOurs}
Ours & 0.510{\scriptsize $\pm$0.007} & 0.517{\scriptsize $\pm$0.004} & 0.502{\scriptsize $\pm$0.013} & 0.581{\scriptsize $\pm$0.009} & 0.835{\scriptsize $\pm$0.016} & 0.560{\scriptsize $\pm$0.010} \\
\rowcolor{paperFilter}
Ours + filter & 0.511{\scriptsize $\pm$0.012} & 0.515{\scriptsize $\pm$0.009} & 0.505{\scriptsize $\pm$0.020} & 0.588{\scriptsize $\pm$0.008} & 0.847{\scriptsize $\pm$0.017} & 0.566{\scriptsize $\pm$0.010} \\
\bottomrule
\end{tabular}

\end{suppEvidenceTable}
\end{table*}

\subsection{Repeated observations on fixed cohorts}
\label{sec:supp-fixed-cohort}
Within each seed and metric, we fix the scored cohort to people eligible at the largest clip count: four for identification and eight for re-identification. The attacker still predicts over the original \suppIDCandidates{} and \suppReidCandidates{} classes, respectively. The scored cohorts contain \suppFixedIDCounts{} people for identification and \suppFixedReidCounts{} for re-identification across the seeds. Chance remains $1/\suppIDCandidates$ and $1/\suppReidCandidates$, respectively.

We sum the validation-selected attacker's log probabilities over clips. Each person and count uses \suppSubsets{} subsets drawn without replacement within a subset; the fixed and variable analyses use the same draws. We average per-person recall within each seed and then across three seeds. Pointwise percentile intervals use \suppBootstrap{} person-bootstrap draws. Within each paired comparison, draws are shared across methods, seeds, clip counts, and dimensions; multiplicities are normalized within each seed. Draws omitting an entire seed are discarded. Intervals are conditional on fitted attackers.

At 512 dimensions, ours leaks less than action-tuned compression and SPLAVU at every reported clip count. Pooling still increases leakage, which remains above chance. At 8 dimensions (Table~\ref{tab:supp-fixed-512}, bottom), the identification advantage depends on the filter setting. See Tables~\ref{tab:supp-fixed-512}--\ref{tab:supp-fixed-paired} for scores and paired differences, and Tables~\ref{tab:charades-controls} and~\ref{tab:charades-main-full} for utility.

\begin{table*}[tp]
\begin{suppEvidenceTable}
\centering\small\setlength{\tabcolsep}{6pt}
\captionof{table}{Fixed-cohort repeated observations with 512-d embeddings (top) and 8-d task embeddings (bottom): mean per-person recall with pointwise 95\% person-bootstrap intervals. The scored people stay fixed per seed and metric, and the attacker keeps all original candidate classes.}
\phantomsection\label{tab:supp-fixed-512}
\begin{tabular}{@{}lrrrr@{}}
\toprule
Method & 1 clip & 2 clips & 4 clips & 8 clips \\
\midrule
\multicolumn{5}{l}{\textit{Identification in an unseen room}} \\
Tempo$^{\star}$ & 0.529{\scriptsize [0.370, 0.682]} & 0.579{\scriptsize [0.397, 0.747]} & 0.613{\scriptsize [0.422, 0.791]} & \textemdash \\
Tempo$^{\star}$ + filter & 0.556{\scriptsize [0.395, 0.705]} & 0.604{\scriptsize [0.420, 0.774]} & 0.630{\scriptsize [0.431, 0.812]} & \textemdash \\
SPLAVU & 0.522{\scriptsize [0.359, 0.678]} & 0.554{\scriptsize [0.375, 0.720]} & 0.599{\scriptsize [0.403, 0.778]} & \textemdash \\
SPLAVU + filter & 0.552{\scriptsize [0.398, 0.705]} & 0.616{\scriptsize [0.433, 0.783]} & 0.650{\scriptsize [0.448, 0.831]} & \textemdash \\
\rowcolor{paperOurs}
Ours & 0.247{\scriptsize [0.138, 0.370]} & 0.298{\scriptsize [0.160, 0.455]} & 0.361{\scriptsize [0.194, 0.540]} & \textemdash \\
\rowcolor{paperFilter}
Ours + filter & 0.221{\scriptsize [0.114, 0.342]} & 0.275{\scriptsize [0.144, 0.429]} & 0.309{\scriptsize [0.158, 0.488]} & \textemdash \\
\midrule
\multicolumn{5}{l}{\textit{Re-identification across recordings}} \\
Tempo$^{\star}$ & 0.572{\scriptsize [0.395, 0.751]} & 0.667{\scriptsize [0.497, 0.834]} & 0.713{\scriptsize [0.539, 0.876]} & 0.731{\scriptsize [0.558, 0.890]} \\
Tempo$^{\star}$ + filter & 0.584{\scriptsize [0.433, 0.734]} & 0.673{\scriptsize [0.508, 0.825]} & 0.718{\scriptsize [0.539, 0.877]} & 0.754{\scriptsize [0.572, 0.903]} \\
SPLAVU & 0.559{\scriptsize [0.397, 0.721]} & 0.659{\scriptsize [0.487, 0.828]} & 0.689{\scriptsize [0.506, 0.859]} & 0.716{\scriptsize [0.525, 0.886]} \\
SPLAVU + filter & 0.561{\scriptsize [0.406, 0.718]} & 0.658{\scriptsize [0.484, 0.823]} & 0.713{\scriptsize [0.531, 0.876]} & 0.753{\scriptsize [0.573, 0.907]} \\
\rowcolor{paperOurs}
Ours & 0.289{\scriptsize [0.151, 0.437]} & 0.355{\scriptsize [0.188, 0.528]} & 0.413{\scriptsize [0.219, 0.611]} & 0.463{\scriptsize [0.245, 0.685]} \\
\rowcolor{paperFilter}
Ours + filter & 0.264{\scriptsize [0.136, 0.403]} & 0.326{\scriptsize [0.166, 0.499]} & 0.374{\scriptsize [0.188, 0.575]} & 0.413{\scriptsize [0.206, 0.631]} \\
\bottomrule
\end{tabular}
\par\smallskip
\begin{tabular}{@{}lrrrr@{}}
\toprule
Method & 1 clip & 2 clips & 4 clips & 8 clips \\
\midrule
\multicolumn{5}{l}{\textit{Identification in an unseen room}} \\
Tempo$^{\star}$ & 0.109{\scriptsize [0.053, 0.175]} & 0.121{\scriptsize [0.050, 0.203]} & 0.137{\scriptsize [0.047, 0.243]} & \textemdash \\
Tempo$^{\star}$ + filter & 0.130{\scriptsize [0.064, 0.209]} & 0.171{\scriptsize [0.081, 0.278]} & 0.195{\scriptsize [0.087, 0.324]} & \textemdash \\
SPLAVU & 0.098{\scriptsize [0.041, 0.166]} & 0.124{\scriptsize [0.045, 0.221]} & 0.141{\scriptsize [0.043, 0.269]} & \textemdash \\
SPLAVU + filter & 0.108{\scriptsize [0.052, 0.177]} & 0.126{\scriptsize [0.047, 0.225]} & 0.143{\scriptsize [0.041, 0.272]} & \textemdash \\
\rowcolor{paperOurs}
Ours & 0.094{\scriptsize [0.041, 0.160]} & 0.101{\scriptsize [0.035, 0.187]} & 0.110{\scriptsize [0.035, 0.211]} & \textemdash \\
\rowcolor{paperFilter}
Ours + filter & 0.115{\scriptsize [0.055, 0.183]} & 0.105{\scriptsize [0.043, 0.177]} & 0.115{\scriptsize [0.047, 0.194]} & \textemdash \\
\midrule
\multicolumn{5}{l}{\textit{Re-identification across recordings}} \\
Tempo$^{\star}$ & 0.180{\scriptsize [0.112, 0.257]} & 0.231{\scriptsize [0.128, 0.350]} & 0.262{\scriptsize [0.132, 0.415]} & 0.280{\scriptsize [0.135, 0.449]} \\
Tempo$^{\star}$ + filter & 0.147{\scriptsize [0.085, 0.222]} & 0.183{\scriptsize [0.088, 0.291]} & 0.208{\scriptsize [0.089, 0.350]} & 0.227{\scriptsize [0.089, 0.392]} \\
SPLAVU & 0.143{\scriptsize [0.074, 0.224]} & 0.169{\scriptsize [0.078, 0.279]} & 0.185{\scriptsize [0.080, 0.319]} & 0.208{\scriptsize [0.076, 0.374]} \\
SPLAVU + filter & 0.181{\scriptsize [0.105, 0.273]} & 0.207{\scriptsize [0.105, 0.331]} & 0.232{\scriptsize [0.109, 0.384]} & 0.255{\scriptsize [0.111, 0.423]} \\
\rowcolor{paperOurs}
Ours & 0.118{\scriptsize [0.061, 0.182]} & 0.121{\scriptsize [0.047, 0.205]} & 0.138{\scriptsize [0.048, 0.243]} & 0.144{\scriptsize [0.036, 0.276]} \\
\rowcolor{paperFilter}
Ours + filter & 0.112{\scriptsize [0.053, 0.179]} & 0.117{\scriptsize [0.046, 0.207]} & 0.123{\scriptsize [0.042, 0.223]} & 0.131{\scriptsize [0.031, 0.254]} \\
\bottomrule
\end{tabular}

\end{suppEvidenceTable}
\end{table*}

\begin{table*}[tp]
\begin{suppEvidenceTable}
\captionof{table}{Paired differences on fixed cohorts; negative values favor privacy. Each contrast shares bootstrap draws across methods and seeds.}
\phantomsection\label{tab:supp-fixed-paired}
\setlength{\tabcolsep}{4pt}\begin{tabular}{@{}llrr@{}}
\toprule
Target & Contrast & Clips & Difference [95\% interval] \\
\midrule
Identification & Ours $-$ Tempo$^{\star}$ & 1 & -0.283 [-0.379, -0.185] \\
Identification & Ours $-$ Tempo$^{\star}$ & 4 & -0.252 [-0.387, -0.118] \\
Identification & Ours $-$ SPLAVU & 1 & -0.275 [-0.369, -0.177] \\
Identification & Ours $-$ SPLAVU & 4 & -0.239 [-0.370, -0.108] \\
Identification & Ours + filter $-$ Tempo$^{\star}$ + filter & 1 & -0.335 [-0.434, -0.233] \\
Identification & Ours + filter $-$ Tempo$^{\star}$ + filter & 4 & -0.322 [-0.464, -0.175] \\
Re-identification & Ours $-$ Tempo$^{\star}$ & 1 & -0.283 [-0.350, -0.218] \\
Re-identification & Ours $-$ Tempo$^{\star}$ & 8 & -0.268 [-0.380, -0.166] \\
Re-identification & Ours $-$ SPLAVU & 1 & -0.269 [-0.329, -0.212] \\
Re-identification & Ours $-$ SPLAVU & 8 & -0.253 [-0.384, -0.135] \\
Re-identification & Ours + filter $-$ Tempo$^{\star}$ + filter & 1 & -0.321 [-0.371, -0.266] \\
Re-identification & Ours + filter $-$ Tempo$^{\star}$ + filter & 8 & -0.341 [-0.494, -0.186] \\
\bottomrule
\end{tabular}

\end{suppEvidenceTable}
\end{table*}

\subsection{Broader Charades supervision}
\label{sec:supp-broader-supervision}
We keep the original supervised actions and add the 20 most prevalent remaining labels among clips common to the three defender training splits. The four variants use the same clips and splits. Within each seed, they also share the same evaluation label sets. Each seed has its own broad-label Tempo$^{\star}$ warm start trained for three epochs, and our encoder follows the six-epoch privacy curriculum. The feature heads for unseen actions and objects compute mAP over classes with test positives in that seed. The unseen-action metric covers the vocabulary of 126 actions outside the broader supervised set.

In Table~\ref{tab:supp-broader-supervision}, broader supervision improves our mAP on the broader and unseen action sets and on objects, while mAP on the original subset drops. Room and cross-room identification leakage increase under broader supervision, while recording re-identification changes little. Within the broader vocabulary, our method reduces leakage relative to Tempo$^{\star}$ on all reported privacy metrics, with lower mAP on the action and object sets.\par\medskip

\begin{table*}[tp]
\begin{suppEvidenceTable}
\captionof{table}{Charades with broader supervision, without the filter. Bottom: mean paired differences in percentage points. Parentheses give the number of supervised labels.}
\phantomsection\label{tab:supp-broader-supervision}
\setlength{\tabcolsep}{4pt}\begin{tabular}{@{}lrrrr@{}}
\toprule
Metric & Tempo$^{\star}$ (11) & Ours (11) & Tempo$^{\star}$ (31) & Ours (31) \\
\midrule
31-action mAP & \paperstat{0.424}{0.004} & \paperstat{0.382}{0.010} & \paperstat{0.432}{0.003} & \paperstat{0.414}{0.023} \\
Original 11-action mAP & \paperstat{0.620}{0.004} & \paperstat{0.619}{0.004} & \paperstat{0.611}{0.005} & \paperstat{0.579}{0.019} \\
Unseen-action mAP & \paperstat{0.202}{0.010} & \paperstat{0.129}{0.016} & \paperstat{0.216}{0.001} & \paperstat{0.164}{0.021} \\
Object mAP & \paperstat{0.461}{0.003} & \paperstat{0.363}{0.008} & \paperstat{0.476}{0.007} & \paperstat{0.411}{0.031} \\
Room & \paperstat{0.392}{0.002} & \paperstat{0.238}{0.042} & \paperstat{0.374}{0.005} & \paperstat{0.267}{0.005} \\
Cross-room ID & \paperstat{0.434}{0.065} & \paperstat{0.105}{0.024} & \paperstat{0.401}{0.022} & \paperstat{0.134}{0.060} \\
Clip re-identification & \paperstat{0.506}{0.025} & \paperstat{0.227}{0.005} & \paperstat{0.448}{0.045} & \paperstat{0.219}{0.044} \\
Recording re-identification & \paperstat{0.589}{0.031} & \paperstat{0.260}{0.017} & \paperstat{0.479}{0.068} & \paperstat{0.249}{0.034} \\
\bottomrule
\end{tabular}
\par\smallskip\begin{tabular}{@{}lrr@{}}
\toprule
Metric & Ours, 31 minus 11 labels & 31 labels, Ours minus Tempo$^{\star}$ \\
\midrule
31-action mAP & +3.26 & -1.76 \\
Original 11-action mAP & -4.01 & -3.14 \\
Unseen-action mAP & +3.54 & -5.19 \\
Object mAP & +4.85 & -6.47 \\
Room & +2.83 & -10.80 \\
Cross-room ID & +2.92 & -26.69 \\
Clip re-identification & -0.84 & -22.90 \\
Recording re-identification & -1.13 & -22.96 \\
\bottomrule
\end{tabular}

\end{suppEvidenceTable}
\end{table*}

\subsection{LSL weight sensitivity and hinge diagnostics}
\label{sec:supp-lsl-sensitivity}
We vary the weight of LSL with decoder consistency fixed at 1.0 and use the same encoder initialization, mask, LoRA and training budget. The comparison includes the response of the validation-gated blur schedule. At weight 0.1, seed 0 ends at blur strength \suppLowWeightBlur{}. The other seeds at weight 0.1 and all seeds at weight 0.9 reach full blur.

Larger LSL weights yield lower balanced accuracy across the reported privacy attacks and lower action and object mAP in this sweep (Table~\ref{tab:supp-lsl-sensitivity}). The hinge is active when the symmetric pair loss falls below the equal-score reference at the current queue length. For both weights with per-pair diagnostics, fewer eligible pairs activate the hinge in the final epoch than in the first. 

\begin{table*}[tp]
\begin{minipage}[t]{.51\linewidth}\vspace{0pt}\centering\small\captionsetup{hypcap=false}
\captionof{table}{Charades LSL-weight sweep without the filter. Top: utility and privacy. Bottom: mean fraction of eligible pairs with an active hinge, for the weights with recorded diagnostics.}\phantomsection\label{tab:supp-lsl-sensitivity}
\setlength{\tabcolsep}{4pt}\begin{tabular}{@{}lrrr@{}}
\toprule
Metric & 0.1 & 0.3 & 0.9 \\
\midrule
Trained-action mAP & \paperstat{0.630}{0.012} & \paperstat{0.619}{0.004} & \paperstat{0.592}{0.019} \\
Unseen-action mAP & \paperstat{0.186}{0.019} & \paperstat{0.149}{0.013} & \paperstat{0.123}{0.001} \\
Object mAP & \paperstat{0.414}{0.023} & \paperstat{0.363}{0.008} & \paperstat{0.316}{0.013} \\
Room & \paperstat{0.305}{0.016} & \paperstat{0.248}{0.026} & \paperstat{0.233}{0.018} \\
Cross-room ID & \paperstat{0.211}{0.059} & \paperstat{0.129}{0.047} & \paperstat{0.069}{0.026} \\
Clip re-identification & \paperstat{0.283}{0.030} & \paperstat{0.229}{0.005} & \paperstat{0.182}{0.013} \\
Recording re-identification & \paperstat{0.316}{0.024} & \paperstat{0.294}{0.040} & \paperstat{0.205}{0.024} \\
\bottomrule
\end{tabular}
\par\smallskip
\begin{tabular}{@{}lrr@{}}
\toprule
LSL weight & Epoch 1 & Epoch 6 \\
\midrule
0.1 & 44.8\% & 25.2\% \\
0.9 & 31.3\% & 19.9\% \\
\bottomrule
\end{tabular}

\end{minipage}\hfill
\begin{minipage}[t]{.46\linewidth}\vspace{0pt}\centering\small\captionsetup{hypcap=false}
\captionof{table}{Toyota: ours versus No LSL, without (top) and with (bottom) the filter. The last column is No LSL minus ours, in percentage points.}\phantomsection\label{tab:supp-toyota-no-lsl}
\setlength{\tabcolsep}{3pt}\begin{tabular}{@{}lrrr@{}}
\toprule
Metric & Ours & No LSL & $\Delta$ (pp) \\
\midrule
Action & \paperstat{0.626}{0.028} & \paperstat{0.699}{0.008} & +7.29 \\
Camera & \paperstat{0.780}{0.002} & \paperstat{0.937}{0.010} & +15.74 \\
Cross-camera ID & \paperstat{0.088}{0.032} & \paperstat{0.117}{0.028} & +2.90 \\
Clip re-identification & \paperstat{0.310}{0.025} & \paperstat{0.629}{0.014} & +31.91 \\
Session re-identification & \paperstat{0.528}{0.056} & \paperstat{0.853}{0.060} & +32.54 \\
\bottomrule
\end{tabular}
\par\smallskip
\begin{tabular}{@{}lrrr@{}}
\toprule
Metric & Ours & No LSL & $\Delta$ (pp) \\
\midrule
Action & \paperstat{0.608}{0.023} & \paperstat{0.701}{0.009} & +9.23 \\
Camera & \paperstat{0.715}{0.013} & \paperstat{0.928}{0.016} & +21.37 \\
Cross-camera ID & \paperstat{0.132}{0.030} & \paperstat{0.168}{0.045} & +3.56 \\
Clip re-identification & \paperstat{0.317}{0.024} & \paperstat{0.624}{0.012} & +30.72 \\
Session re-identification & \paperstat{0.560}{0.041} & \paperstat{0.841}{0.042} & +28.17 \\
\bottomrule
\end{tabular}

\end{minipage}
\end{table*}

\subsection{Toyota without LSL}
\label{sec:supp-toyota-no-lsl}
No LSL disables the branch, including the second clip's forward pass. It shares the full method's training setup and checkpoint guard (Sec.~\ref{sec:toyota-guard}); comparisons use the full-method checkpoints reported in the main paper.

Disabling LSL improves action balanced accuracy and increases leakage, especially clip and session re-identification, with either filter setting. Session re-identification remains above $1/7$ chance for the full method (Table~\ref{tab:supp-toyota-no-lsl}). In each seed, the full method ends at weaker blur than No LSL and our pipeline with SPLAVU's loss, yet leaks less in these comparisons (Table~\ref{tab:supp-toyota-realized-blur}).\par\medskip

\end{document}